\documentclass{article}

\usepackage{microtype}
\usepackage{graphicx}
\usepackage{subcaption}
\usepackage{booktabs}
\usepackage{longtable}
\usepackage{multirow}

\usepackage{hyperref}
\usepackage{xurl}

\usepackage[preprint]{icml2027}
\hypersetup{pdfsubject={Preprint}}

\usepackage{amsmath}
\usepackage{amssymb}
\usepackage{mathtools}
\usepackage{amsthm}
\usepackage{enumitem}
\usepackage{listings}
\usepackage{tcolorbox}

\usepackage[capitalize,noabbrev]{cleveref}

\theoremstyle{plain}
\newtheorem{theorem}{Theorem}
\newtheorem{proposition}{Proposition}
\newtheorem{lemma}{Lemma}
\newtheorem{corollary}{Corollary}[theorem]
\theoremstyle{definition}

\theoremstyle{remark}

\DeclareMathOperator{\supp}{supp}
\DeclareMathOperator{\dom}{dom}
\DeclareMathOperator{\rk}{rk}
\DeclareMathOperator{\Var}{Var}
\DeclareMathOperator{\Bin}{Bin}
\DeclareMathOperator{\Unif}{Unif}
\DeclareMathOperator{\Rect}{Rect}
\DeclareMathOperator{\pr}{pr}
\DeclareMathOperator{\ri}{ri}
\newcommand{\Pass}{\mathrm{Pass}}
\newcommand{\DV}{\mathrm{DV}}
\newcommand{\cDV}{\mathrm{cDV}}
\newcommand{\KL}{D_{\mathrm{KL}}}
\newcommand{\ind}{\mathbf{1}}
\newcommand{\diff}{\mathrm{d}}

\definecolor{ndNavy}{HTML}{235284}
\definecolor{ndCoral}{HTML}{C85A3F}
\definecolor{ndPlum}{HTML}{802F7E}
\definecolor{ndTeal}{HTML}{217B73}
\definecolor{ndSlate}{HTML}{4E5B68}

\lstdefinestyle{casecode}{
  language=Python,
  basicstyle=\ttfamily\fontsize{6.0}{6.6}\selectfont,
  keywordstyle=\color{ndNavy}\bfseries,
  commentstyle=\color{ndSlate}\itshape,
  stringstyle=\color{ndTeal},
  showstringspaces=false,
  breaklines=true,
  breakatwhitespace=true,
  columns=flexible,
  aboveskip=0.5pt,
  belowskip=0.5pt,
  xleftmargin=0pt,
  framexleftmargin=0pt,
  keepspaces=true,
}

\newtcolorbox{casebox}[2][ndSlate]{
  colback=white,
  colframe=#1,
  colbacktitle=#1!10!white,
  coltitle=#1!90!black,
  fonttitle=\bfseries\footnotesize,
  title={#2},
  boxrule=0.65pt,
  arc=2pt,
  left=5pt,
  right=5pt,
  top=3pt,
  bottom=3pt,
  toptitle=2.2pt,
  bottomtitle=2.2pt,
  before skip=3pt,
  after skip=3pt,
}

\newtcolorbox{subpanel}[2][ndSlate]{
  colback=#1!4!white,
  colframe=#1!45!white,
  colbacktitle=#1!10!white,
  coltitle=#1!90!black,
  fonttitle=\bfseries\scriptsize,
  title={#2},
  boxrule=0.45pt,
  arc=1.5pt,
  left=4.5pt,
  right=4.5pt,
  top=2.5pt,
  bottom=2.5pt,
  toptitle=1.8pt,
  bottomtitle=1.8pt,
  before skip=1.5pt,
  after skip=1.5pt,
}

\icmltitlerunning{The Speed--Accuracy--Diversity Trilemma in Diffusion Language Models}

\begin{document}

\twocolumn[
  \icmltitle{The Speed--Accuracy--Diversity Trilemma in Diffusion Language Models}

  \icmlsetsymbol{equal}{*}

  \begin{icmlauthorlist}
    \icmlauthor{Rongyao Cai}{zju,ant}
    \icmlauthor{Tian Zhou}{ant}
    \icmlauthor{Linxiao Yang}{ant}
    \icmlauthor{Wenwei Wang}{ant}
    \icmlauthor{Bingqing Peng}{ant}
    \\
    \icmlauthor{Kexin Zhang}{zju}
    \icmlauthor{Hang Yu}{tencent}
    \icmlauthor{Liang Sun}{ant}
  \end{icmlauthorlist}

  \icmlaffiliation{zju}{Institute of Cyber-Systems and Control, Zhejiang University, Hangzhou, China}
  \icmlaffiliation{ant}{Ant Group, Hangzhou, China}
  \icmlaffiliation{tencent}{Tencent, Hangzhou, China}

  \icmlcorrespondingauthor{Rongyao Cai}{rycai@zju.edu.cn}
  \icmlcorrespondingauthor{Kexin Zhang}{zhangkexin@zju.edu.cn}
  \icmlcorrespondingauthor{Liang Sun}{ls.537724@antgroup.com}

  \icmlkeywords{Diffusion Language Models, Reinforcement Learning, Self-Distillation, Solution Coverage, Parallel Decoding}

  \vskip 0.3in
]

\printAffiliationsAndNotice{}

\begin{abstract}
Discrete diffusion language models (dLLMs) decode tokens in parallel, but lose accuracy under few-step generation.
Recent reinforcement learning (RL) and self-distillation recover strong parallel accuracy.
We uncover a sharp cross-decoding reversal: under sequential decoding, post-trained models lose distinct solutions and trail base models at large budgets.
We provide the first formal proof of a \textit{Speed--Accuracy--Diversity Trilemma} in factorized dLLMs.
Independent parallel sampling makes competing solutions collide, yielding a \textit{closed-form capacity inequality} linking speed, accuracy, diversity, and coordination.
This bound unifies diverse phenomena, explaining sequential reversal and why KL anchoring preserves diversity at the cost of collisions.
We introduce a \textit{pass-rate-free coverage metric} $\cDV@m$ and evaluate ten checkpoints plus controlled code and math runs.
Both unregularized RL and entropy-penalized self-distillation raise single-shot $\Pass@1$ by pruning diversity, cutting $\cDV@m$ by up to $57.5\%$.
To break this barrier without pruning, our bound yields \textit{two criteria}: architectural cross-token coordination, or establishing conditional independence before parallel unmasking.
To realize the latter on frozen bases, we propose training-free serial-early parallel-terminal (\texttt{SE-PT}) scheduling and online entropy-gated \texttt{H-Gated}.
With explicit boundaries across six code models, \texttt{SE-PT} recovers $76.5\%$--$92.1\%$ of the parallel--sequential gap.
In free generation on DiffuCoder-7B, \texttt{H-Gated} reaches near-sequential accuracy at $1.61\times$ speedup with $95\%$ base diversity.
\end{abstract}

\section{Introduction}
\label{sec:intro}

\begin{figure}[!t]
  \centering
  \includegraphics[width=\columnwidth]{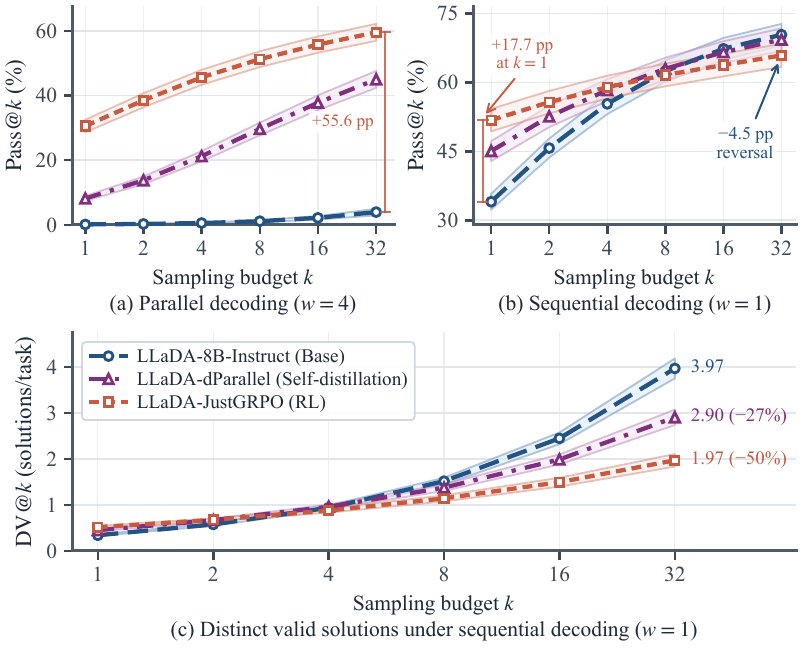}
  \caption{Cross-decoding reversal on MBPP+ ($\pm 1$ SE ribbons) across LLaDA-8B-Instruct (Base), LLaDA-dParallel (self-distillation), and LLaDA-JustGRPO (RL). Post-training improves parallel decoding, but reverses large-budget $\Pass@k$ and collapses distinct valid solutions ($\DV@k$) under sequential decoding.}
  \label{fig:intro_reversal}
  \vspace{-1.0ex}
\end{figure}

Discrete diffusion language models (dLLMs) unmask multiple tokens per forward pass, breaking the sequential latency bottleneck of autoregressive decoding \citep{austin2021structured,sahoo2024simple,nie2025large,ye2025dream}.
This parallel throughput makes dLLMs natural engines for test-time compute scaling via repeated candidate sampling \citep{brown2024large}.
Under few-step parallel decoding, however, pretrained dLLMs lose accuracy sharply.
Recent post-training therefore applies reinforcement learning (RL) or self-distillation to recover strong few-step accuracy.
Evaluated on single-shot $\Pass@1$ across step budgets \citep{gong2025diffucoder,chen2025dparallel,ni2026flexibility} or $\Pass@k$ at fixed parallel speeds \citep{zhang2026t3d,yu2026steprs}, post-trained models consistently match or surpass base models.
Decoding the same model sequentially token by token exposes a sharp reversal in Figure~\ref{fig:intro_reversal}: large-budget $\Pass@k$ falls behind the untrained base model, and distinct valid solutions across $k$ draws ($\DV@k$) collapse.
This loss of diversity undermines test-time scaling, which pays off only when candidates span distinct approaches rather than one template.
Code synthesis benefits from algorithms with different runtime and memory profiles, while proof search relies on alternative branches when a primary path stalls.
Why does post-training for parallel accuracy permanently erase multi-solution coverage?

Setting aside this puzzle, we first examine what any acceleration algorithm for test-time scaling aims to achieve: \emph{parallel speed} across multi-token steps, \emph{single-shot accuracy} on individual draws, and \emph{solution diversity} across distinct valid branches.
Given partially masked state $x_{t}$, a standard dLLM reveals a token block $I$ ($|I| \geq 2$) in one forward pass by sampling from the \textit{factorized product kernel}
\begin{equation*}
  R_{\theta}(x_{0, I} \mid x_{t})
  = \prod_{j \in I} p_{\theta}(x_{0, j} \mid x_{t}).
\end{equation*}
This factorization stems from additive token-wise cross-entropy pretraining \citep{sahoo2024simple,shi2024simplified}, which fits only site-wise marginals $p_{\theta}(x_{0, j} \mid x_{t})$ without cross-position coordination, enforcing conditional independence given $x_{t}$.

Consider a simple logical game on this uncoordinated product kernel: lock in any two of the three goals, and the third must give way.
Keeping both \emph{solution diversity} and \emph{single-shot accuracy} requires resolving multimodal marginals one token at a time ($|I| = 1$) via step-by-step re-conditioning, forfeiting \emph{parallel speed}.
Demanding \emph{parallel speed} ($|I| \geq 2$) alongside \emph{solution diversity} multiplies multimodal marginals independently and splices incompatible branches into invalid \emph{product collisions}, collapsing \emph{single-shot accuracy}.
Securing both \emph{parallel speed} and \emph{single-shot accuracy} under independent multiplication forces each marginal to concentrate on one shared branch so cross-branch mismatches vanish, erasing \emph{solution diversity}.

Returning to our opening challenge, existing studies examine only two-goal corners of this game.
Along the accuracy--diversity axis, autoregressive RL studies attribute $\Pass@k$ shrinkage to reward maximization \citep{yue2025does,yang2026when} and counter it with set-level or diversity-preserving objectives \citep{walder2025passk,li2026setpo,lochab2026ucpo}.
However, sequential chain-rule generation ($|I| = 1$) incurs no cross-position collision, so reward-centric analyses cannot explain why even non-RL self-distillation collapses diversity in parallel dLLMs.
Standard $\Pass@k$ also misses lost within-task solutions once one dominant branch survives, masking mode collapse behind scalar pass rates.
Along the speed--accuracy axis, concurrent unmasking ($|I| \geq 2$) triggers factorization errors, leading parallel-decoding studies to prioritize step reduction and single-shot accuracy.
Prior work audits or gates per-step error on frozen weights \citep{benhamu2025accelerated,kang2026parallelbench}, attaches coupled output layers \citep{li2026codd}, or casts few-step post-training as mode filtering \citep{chen2025dparallel,chen2025dultra,zhang2026t3d}.
Decoding and output-head studies target single-shot fidelity without tracking solution diversity, whereas few-step post-training evaluates only parallel regimes without testing whether optimization permanently alters multi-solution coverage.
Does factorized marginal parameterization impose a fundamental speed--accuracy--diversity limit, and how can models transcend it?

We answer the first part by proving a closed-form information-theoretic capacity inequality that formalizes the \emph{speed--accuracy--diversity trilemma} of factorized parallel generation.
To measure solution diversity without pass-rate confounding, we introduce validity-conditioned coverage $\cDV@m$, which counts expected distinct canonical solutions across $m$ passing draws via unbiased subsampling.
Both theory and $\cDV@m$ show that raising few-step accuracy atop a shared factorized head forces unregularized RL and entropy-sharpened self-distillation to permanently prune alternative valid solutions, while KL anchoring restrains drift.
Mode-pruned models thus outperform the base model when parallel collisions dominate, but reverse rankings once sequential decoding removes them.

The same capacity inequality reveals how to transcend this limit without pruning modes.
Escaping the trilemma requires either injecting cross-position coordination above an exact minimal information threshold, or establishing conditional independence across unmasked positions before parallel decoding.
On frozen base models, real code and math tasks concentrate key branching choices in early tokens, while later tokens mostly complete routine syntax or algebra.
Serializing those early branching tokens renders the remaining completion conditionally independent, which we instantiate as training-free serial-early parallel-terminal (\texttt{SE-PT}) scheduling and its online entropy-gated variant (\texttt{H-Gated}) at matched step budgets.
Experiments across ten public checkpoints, controlled runs, and matched-budget hybrid schedules corroborate this theory.

Our contributions are summarized as follows:
\begin{itemize}[leftmargin=1.5em,itemsep=0.25ex,topsep=0.3ex]
  \item \textbf{Cross-Decoding Reversal and Unbiased Coverage.} We uncover a sharp cross-decoding reversal in post-trained dLLMs and introduce the pass-rate-free coverage metric $\cDV@m$, documenting up to $57.5\%$ diversity loss across ten checkpoints under sequential decoding.
  \item \textbf{Formal Proof of the Speed--Accuracy--Diversity Trilemma.} Tracing parallel errors to independent-sampling collisions, we provide the first formal proof of a closed-form capacity inequality linking parallel speed, single-shot accuracy, solution diversity, and cross-token coordination, plus cross-decoding reversal criteria.
  \item \textbf{Unified Mechanism Across Post-Training.} We prove and verify on controlled runs that unregularized RL and entropy-penalized self-distillation raise single-shot $\Pass@1$ by pruning diversity, while strong KL anchoring preserves coverage at the cost of collisions.
  \item \textbf{Escape Criteria and \texttt{SE-PT} Scheduling.} Our bound yields two fundamental criteria: architectural cross-token coordination, or establishing conditional independence before parallel unmasking. Realizing the latter on frozen bases, our training-free \texttt{SE-PT} recovers $76.5\%$--$92.1\%$ of the accuracy gap across six code models, and online \texttt{H-Gated} retains $95\%$ base diversity at $1.61\times$ speedup on DiffuCoder-7B.
\end{itemize}

\section{Related Work}
\label{sec:related}

\subsection{Self-Distillation for Parallel Diffusion Decoding}
\label{sec:related-distill}

Self-distillation accelerates masked dLLMs by compressing many-step teacher rollouts into few-step parallel generators.
Early progressive distillation halves sampling steps iteratively across adjacent time intervals \citep{deschenaux2025beyond}, whereas rectified discrete flows re-pair endpoints to lower conditional total correlation \citep{yoo2025redi}.
Because masked diffusion starts from a deterministic fully masked prior, endpoint coupling alone leaves intermediate token factorization errors unresolved.
Subsequent methods therefore supervise intermediate states built via blockwise forward re-masking \citep{chen2025dparallel}, confidence-ordered pseudo-trajectories \citep{qian2026d3llm}, or recorded teacher trajectories \citep{zhang2026t3d}.
Observing that token confidence converges sequentially in pretrained models, dParallel \citep{chen2025dparallel} penalizes predictive entropy on matched masked tokens so confidence sharpens concurrently.
From a complementary divergence perspective, T3D \citep{zhang2026t3d} replaces forward-KL trajectory matching with mode-seeking discriminative optimization to concentrate probability mass onto dominant teacher modes.
These trajectory and mode-sharpening objectives substantially reduce per-step factorization error and recover strong few-step accuracy across reasoning and coding tasks.
Despite these parallel speedups, prior studies evaluate distilled models on single-shot accuracy or fixed-speed $\Pass@k$, leaving multi-solution coverage under sequential decoding unexamined.

Under an uncoordinated token-wise output head, pure forward-KL alignment with a multimodal teacher retains diffuse site-wise marginals.
Multiplying these multimodal marginals independently during concurrent unmasking inevitably assigns strictly positive probability mass to invalid cross-branch collisions.
Achieving high few-step accuracy therefore compels self-distillation objectives to add explicit entropy penalties or mode-seeking divergences that prune alternative valid solutions.
Within our capacity framework, we prove this forward-KL collision floor and sharpening mechanism, and verify on controlled trajectories why non-RL distillation permanently prunes coverage.

\subsection{Reinforcement Learning Post-Training and Solution Coverage}
\label{sec:related-rl}

Reinforcement learning and preference alignment adapt pretrained dLLMs toward stronger reasoning and coding accuracy.
Because iterative masked denoising lacks exact chain-rule likelihoods, dLLM RL methods construct policy-gradient surrogates via prompt-masked one-step estimates \citep{zhao2025d1} or coupled-mask variance reduction \citep{gong2025diffucoder}.
Other formulations align updates with multi-step trajectories \citep{wang2025tracerl}, sequence-level ELBO ratios \citep{ou2025espo}, or KL-anchored variance-reduced preference optimization (VRPO) \citep{zhu2025llada15}.
Linking RL to parallel decoding, recent studies adopt left-to-right Group Relative Policy Optimization (GRPO) after showing that adaptive order skips high-entropy forks \citep{ni2026flexibility}, or cast speedup as mode filtering while jointly training an unmasking planner \citep{chen2025dultra}.
Stepwise risk-sensitive schedules further reweight outcome advantages across denoising states to raise parallel $\Pass@k$ \citep{yu2026steprs}.
In sequential autoregressive RL, rare-mode loss under binary outcome rewards \citep{yue2025does,zhou2026when,yang2026when} motivates optimizing $\Pass@k$ gradients \citep{walder2025passk}, kernelized set diversity \citep{li2026setpo}, or uniform mass over valid solutions \citep{lochab2026ucpo}.
Together, these studies yield tractable optimization surrogates for dLLMs and diversity-preserving objectives for sequential generation.
Despite this progress, autoregressive analyses assume collision-free chain-rule decoding, whereas dLLM RL evaluations report single-shot $\Pass@1$ across step budgets or fixed-speed parallel $\Pass@k$ without auditing cross-decoding mode loss.

When a generator commits coupled tokens concurrently from factorized marginals, diversity collapse stems from cross-position product collisions rather than binary-reward indifference alone.
Under concurrent branching commitment, even diversity-regularized objectives cannot sustain full multi-solution coverage without either incurring product collisions or adding cross-position coordination.
We isolate conditional coverage via $\cDV@m$, prove how unregularized RL and KL anchoring diverge, and derive the coordination and scheduling conditions that preserve coverage.

\section{Theoretical Foundations}
\label{sec:theory}

Minimizing an additive token-wise denoising loss trains a dLLM to predict site-wise conditional marginals, turning concurrent multi-token commitment into an uncoordinated product measure across revealed slots.
We develop a multi-round commitment theory to determine what combinations of parallel speed, single-shot accuracy, and solution diversity such factorized generators can realize, how post-training navigates the resulting capacity boundary, and what resources transcend it.

\subsection{Problem Formulation and Preliminaries}
\label{sec:prelim}

We cast multi-round parallel generation as sequential block commitment toward valid semantic equivalence classes and link step budgets, single-shot validity, diversity loss, and cross-position coordination in one generative model.
Appendix~\ref{app:notation} summarizes all notation used throughout the paper.

Evaluating test-time scaling requires distinguishing whether a completion is valid and whether valid completions encode distinct algorithms or proofs.
On a finite vocabulary $\mathcal{V}$ of size $q = |\mathcal{V}| \geq 2$ and a canvas of length $n$, surface variations such as variable renaming or post-\texttt{EOS} padding map different token strings to the same underlying solution.
Each problem $i \in \{1, \ldots, Q\}$ therefore maps a candidate sequence $X_{i} \in \mathcal{V}^{n}$ through a deterministic canonicalizer onto valid semantic equivalence classes $\mathcal{Y}_{i}$:
\begin{equation*}
  g_{i} \colon \mathcal{V}^{n} \to \mathcal{Y}_{i} \cup \{\bot\},
  \qquad
  E_{i}
  \coloneqq g^{-1}_{i}(\mathcal{Y}_{i}),
\end{equation*}
where $\bot$ marks invalid outputs and $E_{i}$ collects all valid token sequences.
This formulation unifies variable-length outputs truncated at the first \texttt{EOS} token with fixed-length valid codebooks on which $g_{i}$ acts as the identity.
Landing in $E_{i}$ defines single-shot validity, while spreading probability mass across $\mathcal{Y}_{i}$ and $E_{i}$ defines solution diversity.

To generate candidates in $E_{i}$ without $n$ sequential steps, a dLLM fills all $n$ slots across $T$ decoding rounds of width at most $w$ with $T w \geq n$, so the budget $(T, w)$ governs parallel speed.
Because additive token-wise cross-entropy pretraining fits only single-slot marginals rather than joint block distributions, concurrent reveals lack cross-position coupling.
At round $s \in \{1, \ldots, T\}$ given revealed history $H_{s}$ with $H_{1} = \varnothing$, a standard dLLM in the uncoordinated parallel policy class $\mathcal{P}_{\mathrm{par}}$ deterministically selects an unmasked block $I_{s}$ of size at most $w$ obeying the completion bound (Appendix~\ref{app:contract-renyi}) and commits $X_{I_{s}}$ irrevocably from
\begin{equation}
  R_{s}(X_{I_{s}} \mid H_{s})
  = \bigotimes_{j \in I_{s}} R_{s, j}(X_{j} \mid H_{s}),
  \label{eq:uncoord-kernel}
\end{equation}
where $R_{s, j}(\cdot \mid H_{s})$ denotes the site-wise marginal predicted at slot $j$.

Combining multi-branch valid sets $E_{i}$ with the independent product kernel \eqref{eq:uncoord-kernel} exposes the core structural tension.
When $E_{i}$ contains multiple coupled branches and $|I_{s}| \geq 2$, sampling each slot independently splices tokens from incompatible branches into invalid sequences outside $E_{i}$.
Aligning concurrent slots onto a shared branch before independent token sampling requires broadcasting a cross-position coordination signal.
To measure uncoordinated and coupled generators on one scale (Appendix~\ref{app:contract-renyi}), let a general $T$-round policy draw a shared discrete latent variable $Z_{s}$ of support size at most $\ell_{s}$ at round $s$, select $I_{s}$ deterministically from $(H_{s}, Z_{s})$ within the completion bound, and commit $X_{I_{s}}$ from
\begin{gather*}
  R_{s}(X_{I_{s}} \mid H_{s}, Z_{s})
  = \bigotimes_{j \in I_{s}} R_{s, j}(X_{j} \mid H_{s}, Z_{s}),
  \\
  L
  \coloneqq \prod_{s = 1}^{T} \ell_{s},
\end{gather*}
where $L$ bounds total latent state combinations across all $T$ rounds.
Marginalizing $Z_{s}$ turns each step into a mixture of at most $\ell_{s}$ coordinated product kernels, and $L = 1$ with $\ell_{s} \equiv 1$ characterizes the uncoordinated class $\mathcal{P}_{\mathrm{par}}$.

Completing all $T$ rounds induces a sequence distribution $R$ over $\mathcal{V}^{n}$.
Suppressing the task index $i$ on a valid set $E \subseteq \mathcal{V}^{n}$, any policy with positive validity $R(E) > 0$ defines its single-shot validity $p$, valid conditional distribution $P^{+}$, valid-set entropy deficit $\Delta$, and cumulative coordination capacity $C_{+}$:
\begin{equation}
  \begin{gathered}
    p
    \coloneqq R(E),
    \qquad
    P^{+}(\cdot)
    \coloneqq R(\cdot \mid X \in E),
    \\
    \Delta
    \coloneqq \log |E| - H_{+}(X),
    \\
    C_{+}
    \coloneqq \sum_{s = 1}^{T} I_{+}(X; Z_{s} \mid H_{s})
    \leq \log L,
  \end{gathered}
  \label{eq:deficit-coord}
\end{equation}
where $H_{+}(X)$ and $I_{+}$ denote Shannon entropy and conditional mutual information under $P^{+}$.
In \eqref{eq:deficit-coord}, $p$ quantifies single-shot accuracy, while $\Delta \in [0, \log |E|]$ measures sequence-level concentration on $E$, equaling $0$ under uniform coverage over $E$ and reaching $\log |E|$ when mass collapses onto a single valid sequence.
The term $C_{+}$ counts the bits of cross-slot coordination expended across rounds and vanishes identically ($C_{+} = 0$) across $\mathcal{P}_{\mathrm{par}}$.
Together, the step budget $(T, w)$, validity $p$, entropy deficit $\Delta$, and coordination capacity $C_{+}$ bind parallel speed, single-shot accuracy, solution diversity, and cross-position coupling into one quantitative ledger.

\subsection{Three-Tier Coverage and Unbiased Rarefaction}
\label{sec:setup-coverage}

Because $\Delta$ requires intractable sequence likelihoods and unknown $|E_{i}|$, benchmarks evaluate diversity from samples over $\mathcal{Y}_{i}$.
We decompose sample evaluation into three coverage tiers and derive an unbiased estimator decoupling within-task diversity from pass rates.

With uniform task index $I \sim \Unif\{1, \ldots, Q\}$, draw $k \geq 1$ i.i.d.\ completions $X^{(1)}_{i}, \ldots, X^{(k)}_{i}$ on problem $i$ with validity $p_{i} = R(E_{i})$.
For each class $y \in \mathcal{Y}_{i}$, define the class count, valid hit count, and distinct valid class count:
\begin{gather*}
  c_{y}
  \coloneqq \sum_{\ell = 1}^{k} \ind\bigl\{ g_{i}\bigl( X^{(\ell)}_{i} \bigr) = y \bigr\},
  \\
  M_{i}
  \coloneqq \sum_{y \in \mathcal{Y}_{i}} c_{y},
  \qquad
  D_{i, k}
  \coloneqq \sum_{y \in \mathcal{Y}_{i}} \ind\{c_{y} \geq 1\}.
\end{gather*}

Task coverage is the probability of at least one valid hit:
\begin{equation*}
  \Pass_{i}@k
  \coloneqq \Pr(D_{i, k} \geq 1),
  \quad
  \Pass@k
  \coloneqq \mathbb{E}_{I}[\Pass_{I}@k].
\end{equation*}

Collapsing $D_{i, k} = 1$ and $D_{i, k} > 1$ into one event makes $\Pass_{i}@k$ blind to lost branches once one solution survives.
Unconditional solution coverage instead counts expected unique valid classes:
\begin{equation*}
  \DV_{i}@k
  \coloneqq \mathbb{E}[D_{i, k}],
  \qquad
  \DV@k
  \coloneqq \mathbb{E}_{I}[\DV_{I}@k].
\end{equation*}

At fixed budget $k$, however, the valid hit count $M_{i} \sim \Bin(k, p_{i})$ has mean $k p_{i}$, so post-training gains in $p_{i}$ mechanically inflate $\DV_{i}@k$ and confound pass rate with branch diversity.
Removing this confounding requires fixing the valid-hit budget $m \geq 1$ on tasks with $p_{i} > 0$.
The target validity-conditioned coverage $\cDV_{i}@m$ counts expected distinct classes across $m$ draws from the valid conditional law $u_{i}$.
Given $M_{i} \geq m$ hits, averaging unique counts over all $\binom{M_{i}}{m}$ subsets without replacement removes subsampling noise via the hypergeometric estimator $\hat{D}_{i, m}$:
\begin{equation}
  \begin{aligned}
    u_{i, y}
    &\coloneqq \Pr\bigl( g_{i}(X_{i}) = y \mid X_{i} \in E_{i} \bigr), \\
    \cDV_{i}@m
    &\coloneqq \sum_{y \in \mathcal{Y}_{i}} \left[ 1 - (1 - u_{i, y})^{m} \right], \\
    \hat{D}_{i, m}
    &\coloneqq \sum_{y \in \mathcal{Y}_{i}} \left[ 1 - \frac{\binom{M_{i} - c_{y}}{m}}{\binom{M_{i}}{m}} \right],
  \end{aligned}
  \label{eq:cdv-rare-def}
\end{equation}
where $\cDV_{i}@0 = 0$ and $\binom{a}{m} = 0$ whenever $a < m$.

\begin{proposition}[Three-Tier Coverage and Unbiased Rarefaction]
  \label{prop:three-tier}
  For any budget $k \geq 1$, dataset task coverage and per-task extra coverage satisfy
  \begin{equation}
    \begin{aligned}
      1 - \Pass@k
      &= \mathbb{E}_{I}\left[ (1 - p_{I})^{k} \right], \\
      \DV_{i}@k - \Pass_{i}@k
      &= \mathbb{E}\left[ (D_{i, k} - 1)_{+} \right],
    \end{aligned}
    \label{eq:prop1-pass-blind}
  \end{equation}
  where $(a)_{+} = \max\{a, 0\}$.
  Whenever $p_{i} > 0$ and $1 \leq m \leq k$, unconditional coverage mixes over valid hit counts and $\hat{D}_{i, m}$ is unbiased for $\cDV_{i}@m$:
  \begin{equation}
    \begin{gathered}
      \DV_{i}@k
      = \sum_{m = 0}^{k} \Pr(M_{i} = m) \, \cDV_{i}@m, \\
      \mathbb{E}\left[ \hat{D}_{i, m} \mid M_{i} \geq m \right]
      = \cDV_{i}@m.
    \end{gathered}
    \label{eq:prop1-rare-unbiased}
  \end{equation}
\end{proposition}

\begin{proof}
  See Appendix~\ref{app:prop1}.
\end{proof}

By Hausdorff moment uniqueness on $[0, 1]$, $\{\Pass@k\}_{k \geq 1}$ in \eqref{eq:prop1-pass-blind} identifies only the cross-task law of $p_{I}$ and is invariant to $u_{i}$ at fixed $p_{i}$.
In \eqref{eq:prop1-rare-unbiased}, $\DV_{i}@k$ mixes $\cDV_{i}@m$ over the hit count $M_{i}$ (Appendix~\ref{app:prop1-proof}, with distribution-free $C_{2}$ envelopes in Proposition~\ref{prop:app-c2-envelope}), whereas conditioning on $(c_{y})_{y \in \mathcal{Y}_{i}}$ makes $\hat{D}_{i, m}$ a Rao--Blackwellized unbiased estimator dominating the naive $m$-prefix count.

\subsection{Single-Step Mode Lock-In and Multi-Round Capacity Trilemma}
\label{sec:capacity}

To explain why uncoordinated parallel decoding ($C_{+} = 0$) trades solution diversity for accuracy, we first derive single-step mode lock-in on coupled blocks and then lift it to a $T$-round capacity trilemma.

Consider round $s$ of \eqref{eq:uncoord-kernel} at history $H_{s}$ and block $I_{s}$, and let $E(H_{s}) \subseteq E$ collect valid sequences compatible with $H_{s}$.
For any slot subset $J \subseteq I_{s}$, denote the extendable valid projections onto $I_{s}$ and $J$ by
\begin{equation*}
  E_{I_{s}}
  \coloneqq \pr_{I_{s}}\bigl( E(H_{s}) \bigr),
  \qquad
  E_{J}
  \coloneqq \pr_{J}\bigl( E(H_{s}) \bigr).
\end{equation*}

We call $J$ of size $|J| = \kappa \geq 2$ a coupled core when its minimum Hamming distance satisfies $d_{\min}(E_{J}) \geq 2$.
Altering any single token in $J$ then breaks syntactic or algebraic validity, so switching to another valid branch requires changing at least two slots together.
Sampling slots independently under \eqref{eq:uncoord-kernel} therefore puts high step validity in direct conflict with multimodal branch coverage.

\begin{theorem}[Single-Step Mode Lock-In]
  \label{thm:single-step}
  If $J \subseteq I_{s}$ satisfies $|J| = \kappa \geq 2$ and $d_{\min}(E_{J}) \geq 2$, and step validity under \eqref{eq:uncoord-kernel} obeys $R_{s}(E_{I_{s}} \mid H_{s}) \geq 1 - \delta > \frac{1}{2}$, then each slot $j \in J$ admits a unique strict-majority token $x^{\star}_{j}$ of marginal mass at least $1 - \delta$.
  Their concatenation $x^{\star}_{J} \in E_{J}$ forms the unique valid joint mode, and all remaining valid core modes obey the sharp bound
  \begin{equation}
    \begin{gathered}
      R_{s, J}\left( E_{J} \setminus \{ x^{\star}_{J} \} \mid H_{s} \right)
      \leq \Phi_{\kappa}(\delta)
      \leq \frac{\delta^{2}}{1 - \delta},
      \\
      \Phi_{\kappa}(\delta)
      \coloneqq (1 - \delta) - \left( \frac{1 + (1 - 2 \delta)^{1 / \kappa}}{2} \right)^{\kappa},
    \end{gathered}
    \label{eq:thm1-phi}
  \end{equation}
  where $R_{s, J}$ is the marginal of $R_{s}$ on $J$.
\end{theorem}

\begin{proof}
  See Appendix~\ref{app:thm1}.
\end{proof}

In \eqref{eq:thm1-phi}, driving the step error $\delta \downarrow 0$ suppresses every alternative valid branch quadratically as $\mathcal{O}(\delta^{2})$, collapsing the core onto $\delta_{x^{\star}_{J}}$.
Pointwise sharpness of $\Phi_{\kappa}(\delta)$ is attained on the $\kappa$-bit binary even-parity code.
For any $\delta \in (0, \frac{1}{2})$, $\Phi_{\kappa}(\delta)$ increases strictly with $\kappa$, while full-distance coupling $d_{\min}(E_{J}) = \kappa$ sharpens suppression exponentially to $\mathcal{O}(\delta^{\kappa})$ (Proposition~\ref{prop:app-full-dist}).

Theorem~\ref{thm:single-step} governs a single reveal step, leaving open whether an adaptive $T$-round policy can evade lock-in by ordering token reveals dynamically to decouple dependent slots.
On an arbitrary valid set $E \subseteq \mathcal{V}^{n}$, let $\Gamma_{\phi}(\varnothing, T)$ denote the maximum zero-error support under an uncoordinated schedule $\phi$ in $\mathcal{P}_{\mathrm{par}}$ (Appendix~\ref{app:thm2-part1}).
Alongside the general finite-error variational frontier (Proposition~\ref{prop:app-thm2-general}), optimizing over all schedules defines the zero-error capacity
\begin{equation*}
  \Gamma_{0}
  \coloneqq \max_{\phi} \Gamma_{\phi}(\varnothing, T)
  = \max_{R \in \mathcal{P}_{\mathrm{par}} : p = 1} |\supp R|.
\end{equation*}

To express how step budgets $(T, w)$ compress support in closed form, we identify a vocabulary $\mathcal{V}$ of prime-power size $q = |\mathcal{V}|$ with the finite field $\mathbb{F}_{q}$ and model fixed-length valid sets as $[n, r]_{q}$ linear constraint codes $E \subseteq \mathbb{F}^{n}_{q}$ with $1 \leq r \leq n$.
In generative terms, $r$ positions act as branching degrees of freedom spanning $|E| = q^{r}$ valid solutions, while the remaining $n - r$ positions enforce syntactic or algebraic consistency checks determined once those branches are fixed.
Under round budget $(T, w)$, matroid contraction (Appendix~\ref{app:thm2-part2}) assigns an effective branching loss $d_{\mathrm{eff}} \in \{0, \ldots, r\}$ satisfying $\Gamma_{0} = q^{r - d_{\mathrm{eff}}}$.
Generous budgets such as sequential decoding ($w = 1, T = n$) resolve all $r$ branching choices before closing checks, achieving $d_{\mathrm{eff}} = 0$ and lossless coverage at $C_{+} = 0$.
Tight budgets instead force at least one step to commit unresolved branches concurrently with consistency checks, inducing $d_{\mathrm{eff}} > 0$ under positive effective parallel check tightness $b_{\mathrm{eff}} > 0$ (Appendix~\ref{app:thm2-part2}).

Within this class, isotropic $[n, r]_{q}$ maximum distance separable (MDS) codes make every $r$ positions independent branches and every additional position a consistency check, so no reveal order can decouple branches from checks.
They form the worst-case benchmark across $[n, r]_{q}$ linear codes, parameterized at round $t$ by
\begin{equation}
  \begin{aligned}
    t
    &\coloneqq \lceil r / w \rceil, \\
    d
    &\coloneqq r - (t - 1) w \in \{1, \ldots, w\}, \\
    b
    &\coloneqq \bigl[ n - r - (T - t) w \bigr]_{+}.
  \end{aligned}
  \label{eq:mds-params}
\end{equation}

\begin{figure}[t]
  \centering
  \includegraphics[width=0.92\columnwidth]{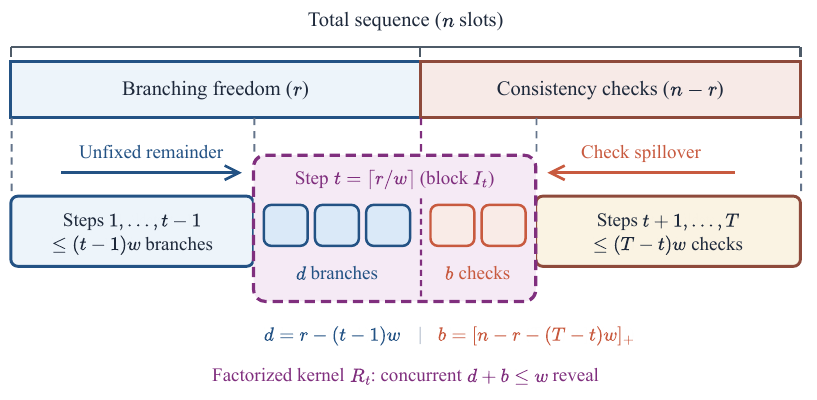}
  \caption{Schematic of the two-sided budget squeeze defining $(t, d, b)$ on an $[n, r]_{q}$ MDS code under round budget $(T, w)$, partitioning branches and consistency checks around round-$t$ block $I_{t}$.}
  \label{fig:mds_spillover}
\end{figure}

As illustrated in Figure~\ref{fig:mds_spillover}, resolving all $r$ branching degrees of freedom at width $w$ takes at least $t$ steps.
The first $t - 1$ pure branching steps fix at most $(t - 1) w$ free tokens, leaving at least $d$ branching tokens unfixed entering step $t$, while the final $T - t$ steps hold at most $(T - t) w$ of the $n - r$ consistency checks.
Thus $b$ counts how many consistency checks must spill into step $t$ alongside those unfixed branches, and $T w \geq n$ ensures $d + b \leq w$.

This spillover $b$ directly governs product collisions under the factorized kernel \eqref{eq:uncoord-kernel}, where slots revealed in step $t$ condition only on past history $H_{t}$ and cannot observe one another's concurrent draws.
When $b = 0$, step $t$ can commit only unconstrained branch tokens while deferring all $n - r$ checks to later rounds where the chosen branch is already recorded in history, leaving \eqref{eq:uncoord-kernel} collision-free.
When $b > 0$, even a minimal step-$t$ block of $d$ unfixed branch slots and $b$ check slots spans $q^{d + b}$ token combinations, of which only $q^{d}$ are valid because the $d$ branch tokens uniquely determine all $b$ checks.
Preserving uniform coverage across valid branches ($\Delta = 0$) forces both the $d$ branch marginals and the $b$ check marginals to stay diffuse across $\mathcal{V}$, so independent multiplication in \eqref{eq:uncoord-kernel} spreads mass across all $q^{d + b}$ combinations and caps single-shot validity at $p \leq q^{-b}$.
Conversely, driving $p \to 1$ under \eqref{eq:uncoord-kernel} requires concentrating all $d + b$ marginals onto a single valid tuple fixed in advance by $H_{t}$, collapsing those $q^{d}$ branches onto one solution and forfeiting $d \log q$ nats of diversity.

Theorem~\ref{thm:capacity} interpolates continuously between these two extremes across $(p, \Delta, C_{+})$, while applying Theorem~\ref{thm:single-step} across a unique coupled closure cut (where each of at most $M_{\mathrm{pre}}$ valid prefixes traverses one coupled block with unique suffix completion, Appendix~\ref{app:thm2-part3}) extends this contraction to finite-error $\cDV@m(P^{+})$, evaluated on the canonicalized pushforward of $P^{+}$.

\begin{theorem}[Multi-Round Speed--Accuracy--Diversity Capacity Trilemma]
  \label{thm:capacity}
  Over all $T$-round complete factorized strategies (Appendix~\ref{app:contract-renyi}) with $T w \geq n$:
  \begin{enumerate}[label=\textup{(\roman*)},leftmargin=1.9em,itemsep=0.25ex,topsep=0.3ex]
    \item \emph{Capacity Inequality and Extremal MDS Benchmark.} On any $[n, r]_{q}$ linear code, $d_{\mathrm{eff}} \leq d \, \ind\{b > 0\}$, and whenever $d_{\mathrm{eff}} > 0$, every policy with $p > 0$ obeys
    \begin{equation}
      \Delta + C_{+}
      \geq d_{\mathrm{eff}} \left[ \log q - \frac{\log(1 / p)}{b_{\mathrm{eff}}} \right]_{+}.
      \label{eq:thm2-linear}
    \end{equation}
    Isotropic $[n, r]_{q}$ MDS codes attain the tightest frontier across $[n, r]_{q}$ linear codes: when $b > 0$, $(d_{\mathrm{eff}}, b_{\mathrm{eff}}) = (d, b)$ and uncoordinated zero-error coverage obeys
    \begin{equation*}
      \sup_{R \in \mathcal{P}_{\mathrm{par}} : p = 1} \DV@k
      \leq q^{r - d} \left[ 1 - \left( 1 - q^{-(r - d)} \right)^{k} \right].
    \end{equation*}

    \item \emph{Finite-Error $\cDV@m$ Contraction.} For any uncoordinated strategy $R \in \mathcal{P}_{\mathrm{par}}$ traversing a unique coupled closure cut of at most $M_{\mathrm{pre}}$ prefixes, including every $[n, r]_{q}$ MDS code with $b \geq 1$ at $M_{\mathrm{pre}} = q^{r - d}$, all $p \in (\frac{1}{2}, 1]$ and $m \geq 1$ satisfy
    \begin{equation}
      \begin{aligned}
        \cDV@m(P^{+})
        &\leq M_{\mathrm{pre}} \left[ 1 - \left( 1 - \frac{2 - 1 / p}{M_{\mathrm{pre}}} \right)^{m} \right] \\
        &\quad + m \frac{1 - p}{p}.
      \end{aligned}
      \label{eq:thm2-cdv-bound}
    \end{equation}
  \end{enumerate}
\end{theorem}

\begin{proof}
  See Appendix~\ref{app:thm2}.
\end{proof}

Under uncoordinated commitment ($C_{+} = 0$), tight parallel closure ($b_{\mathrm{eff}} > 0$) establishes the \textit{Speed--Accuracy--Diversity Trilemma}: raising single-shot accuracy $p \to 1$ forces a proportional entropy deficit $\Delta$ in \eqref{eq:thm2-linear} and across a unique closure cut concentrates at least $2 - 1 / p$ of valid mass onto at most $M_{\mathrm{pre}}$ solutions, compressing $\cDV@m$ in \eqref{eq:thm2-cdv-bound} (Appendix~\ref{app:thm2-part3}).

\subsection{Cross-Decoding Reversal under Post-Training}
\label{sec:reversal}

Standard dLLM post-training maps a base parent $R^{(0)}$ to a post-trained child $R^{(1)}$ on a fixed factorized head ($C_{+} = 0$), reusing one width-agnostic set of model weights across all reveal widths $w$ under $T = \lceil n / w \rceil$.
Decoding checkpoint $R^{(\ell)}$ ($\ell \in \{0, 1\}$) at width $w$ induces an uncoordinated width-$w$ law in $\mathcal{P}_{\mathrm{par}}$ with task-$i$ validity $p^{(\ell)}_{i}(w)$ and benchmark coverage $\Pass@k(R^{(\ell)}; w)$ and $\DV@k(R^{(\ell)}; w)$.
At tight-parallel width $w > 1$ ($d_{\mathrm{eff}, i} > 0$, $b_{\mathrm{eff}, i} > 0$), cross-slot collisions penalize the multimodal parent $R^{(0)}$, whereas lifting $p^{(1)}_{i}(w)$ above $q^{-b_{\mathrm{eff}, i}}$ in \eqref{eq:thm2-linear} forces a positive width-$w$ entropy deficit $\Delta$ on $R^{(1)}$.
Because the same unconditioned marginal network generates token probabilities across reveal widths, post-training objectives that sharpen site-wise marginals to suppress parallel collisions (Section~\ref{sec:dynamics}) also contract the valid branch distribution under collision-free slow decoding ($w = 1$, $b_{\mathrm{eff}, i} = 0$).

By Proposition~\ref{prop:three-tier}, weight-level branch pruning surfaces at two distinct levels at $w = 1$.
First, on tasks solvable at $w = 1$ ($p^{(\ell)}_{i}(1) > 0$ with valid conditional class law $u^{(\ell)}_{i}$), let $C^{(0)}_{2, i}$ denote the parent pairwise class-collision rate,
\begin{equation*}
  C^{(0)}_{2, i}
  \coloneqq \sum_{y \in \mathcal{Y}_{i}} \left( u^{(0)}_{i, y} \right)^{2},
\end{equation*}
whose reciprocal $(C^{(0)}_{2, i})^{-1} \leq |\supp(u^{(0)}_{i})|$ lower-bounds the parent's effective solution count.
Pruning shrinks the surviving child support $|\supp(u^{(1)}_{i})|$ relative to $(C^{(0)}_{2, i})^{-1}$, depressing within-task diversity even when pass rates stay high.
Second, on hard boundary tasks where $R^{(0)}$ relies on low-probability valid paths, global sharpening can extinguish every valid branch altogether, partitioning task-level changes at $w = 1$ into the regressed set $\mathcal{L}_{0}$ and newly unlocked set $\mathcal{G}_{0}$:
\begin{gather*}
  \mathcal{L}_{0}
  \coloneqq \bigl\{ i : p^{(0)}_{i}(1) > 0 = p^{(1)}_{i}(1) \bigr\}, \\
  \mathcal{G}_{0}
  \coloneqq \bigl\{ i : p^{(0)}_{i}(1) = 0 < p^{(1)}_{i}(1) \bigr\}.
\end{gather*}

\begin{corollary}[Cross-Decoding Reversal Criterion]
  \label{cor:reversal}
  Comparing parent and child checkpoints $R^{(0)}, R^{(1)}$ ($C_{+} = 0$) across a $Q$-task benchmark:
  \begin{enumerate}[label=\textup{(\roman*)},leftmargin=1.9em,itemsep=0.25ex,topsep=0.3ex]
    \item \emph{Tight-Parallel Dominance ($w > 1$).} At tight-parallel width $w$ ($b_{\mathrm{eff}, i} > 0$), on coupled linear-code tasks with $d_{\mathrm{eff}, i} > 0$ and $p^{(0)}_{i}(w) > 0$ (setting $\bar{p}^{(0)}_{i} = 1$ on any remaining task), \eqref{eq:thm2-linear} caps parent validity at $p^{(0)}_{i}(w) \leq \bar{p}^{(0)}_{i}$ with
    \begin{equation}
      \bar{p}^{(0)}_{i}
      \coloneqq \exp\left( -b_{\mathrm{eff}, i} \left[ \log q - \frac{\Delta^{(0)}_{i}}{d_{\mathrm{eff}, i}} \right]_{+} \right),
      \label{eq:cor-parent-cap}
    \end{equation}
    where $\Delta^{(0)}_{i}$ is the parent entropy deficit at width $w$.
    Whenever $k \, \mathbb{E}_{I}[\bar{p}^{(0)}_{I}] < \mathbb{E}_{I}[p^{(1)}_{I}(w)]$, $R^{(1)}$ strictly outperforms $R^{(0)}$ in $\Pass@k$ and $\DV@k$ at width $w$.

    \item \emph{Slow-Decoding Reversal ($w = 1$).} Under collision-free slow decoding ($w = 1$), unconditional coverage satisfies $\DV@k(R^{(1)}; 1) < \DV@k(R^{(0)}; 1)$ for all sufficiently large $k$ whenever
    \begin{equation}
      \sum_{i : p^{(1)}_{i}(1) > 0} \left| \supp\left( u^{(1)}_{i} \right) \right|
      < \sum_{i : p^{(0)}_{i}(1) > 0} \left( C^{(0)}_{2, i} \right)^{-1},
      \label{eq:cor-dv-reversal}
    \end{equation}
    and task coverage reverses asymptotically if and only if extinguished tasks outnumber newly unlocked tasks:
    \begin{equation*}
      \begin{aligned}
        &\lim_{k \to \infty} \bigl[ \Pass@k(R^{(1)}; 1) - \Pass@k(R^{(0)}; 1) \bigr] < 0 \\
        &\qquad \iff |\mathcal{L}_{0}| > |\mathcal{G}_{0}|.
      \end{aligned}
    \end{equation*}
  \end{enumerate}
\end{corollary}

\begin{proof}
  See Appendix~\ref{app:cor-reversal}.
\end{proof}

Corollary~\ref{cor:reversal} pairs fast-decoding dominance under parent collisions with slow-decoding coverage reversal once shared-weight marginal sharpening contracts $u^{(1)}_{i}$, a joint signature we test directly in \textbf{RQ1}.

\subsection{Post-Training Objective Dynamics}
\label{sec:dynamics}

\begin{table*}[t]
  \caption{Taxonomy of dLLM post-training objectives on an uncoordinated factorized head ($C_{+} = 0$), grouped by supervision granularity and drift constraint.}
  \label{tab:taxonomy}
  \centering
  \scriptsize
  \setlength{\tabcolsep}{0.55em}
  \renewcommand{\arraystretch}{1.18}
  \begin{tabular}{@{}lllccll@{}}
    \toprule
    Granularity & Drift Constraint & Objective & $w > 1$ Acc. & $w = 1$ $\cDV@m$ & Mechanism & Methods \\
    \midrule
    \multirow{3}{*}{\begin{tabular}[c]{@{}l@{}}\textbf{Trajectory-Wise}\\(Prop.~\ref{prop:rl-kl})\end{tabular}}
    & \begin{tabular}[c]{@{}l@{}}Strong base KL\\($\beta_{\mathrm{KL}} > 0$)\end{tabular} & $\max R(E) - \beta_{\mathrm{KL}} \KL(R \parallel R^{(0)})$ & Low & Preserved & \begin{tabular}[c]{@{}l@{}}Base-anchored\\marginals \eqref{eq:thm3-kl-ball}\end{tabular} & VRPO (LLaDA-1.5) \\
    \addlinespace[0.35ex]
    & \begin{tabular}[c]{@{}l@{}}No / weak base KL\\($\beta_{\mathrm{KL}} \downarrow 0$)\end{tabular} & $\max R(E)$ & High & Pruned & \begin{tabular}[c]{@{}l@{}}Implicit marginal\\collapse \eqref{eq:prop2-dirac-spectrum}\end{tabular} & \begin{tabular}[c]{@{}l@{}}d1, cpGRPO,\\JustGRPO, dUltra\end{tabular} \\
    \midrule
    \multirow{3}{*}{\begin{tabular}[c]{@{}l@{}}\textbf{Token-Wise}\\(Thm.~\ref{thm:dynamics})\end{tabular}}
    & \begin{tabular}[c]{@{}l@{}}Teacher forward KL\\($\beta_{H} = 0$)\end{tabular} & $\min \sum_{j} \KL(P_{\mathrm{t}, j} \parallel \nu_{j})$ & Low & Preserved & \begin{tabular}[c]{@{}l@{}}Teacher-anchored\\marginals \eqref{eq:thm3-cfd-floor-main}\end{tabular} & \begin{tabular}[c]{@{}l@{}}Vanilla masked SFT /\\self-distillation\end{tabular} \\
    \addlinespace[0.35ex]
    & \begin{tabular}[c]{@{}l@{}}Forward KL + entropy\\($\beta_{H} > 0$)\end{tabular} & $\min \sum_{j} [\KL(P_{\mathrm{t}, j} \parallel \nu_{j}) + \beta_{H} H(\nu_{j})]$ & High & Pruned & \begin{tabular}[c]{@{}l@{}}Explicit marginal\\collapse \eqref{eq:thm3-cfd-cluster}\end{tabular} & dParallel \\
    \bottomrule
  \end{tabular}
  \vspace{-0.8ex}
\end{table*}

Corollary~\ref{cor:reversal} traces cross-decoding reversal to weight-level branch pruning, raising the question of how concrete post-training objectives steer a base policy $R^{(0)} \in \mathcal{P}_{\mathrm{par}}$ across the capacity frontier of Theorem~\ref{thm:capacity}.
As organized in Table~\ref{tab:taxonomy}, post-training objectives divide by supervision granularity into trajectory-wise (Traj-Wise) objectives that evaluate complete sequences jointly ($J_{\beta}$, Proposition~\ref{prop:rl-kl}) and token-wise (Token-Wise) objectives that decompose additively across masked slots ($\mathcal{L}_{\mathrm{tok}}$, Theorem~\ref{thm:dynamics}).

To separate trajectory-level reward concentration from product-kernel geometry, fix a full-support base reference $R^{(0)} \in \mathcal{P}_{\mathrm{par}}$ of validity $p^{(0)} = R^{(0)}(E) \in (0, 1)$ on $E \subsetneq \mathcal{V}^{n}$.
Also consider a local coupled block $F \subseteq \mathcal{V}^{J}$ ($|J| \geq 2$, $|F| \geq 2$, $d_{\min}(F) \geq 2$) with factorized policy $\nu = \bigotimes_{j \in J} \nu_{j}$ and full-support product reference $\nu^{(0)} = \bigotimes_{j \in J} \nu^{(0)}_{j}$.
For $\beta_{\mathrm{KL}} \geq 0$, define the sequence and block KL-regularized RL objectives:
\begin{gather*}
  J_{\beta}(R)
  \coloneqq R(E) - \beta_{\mathrm{KL}} \KL\bigl( R \parallel R^{(0)} \bigr), \\
  J_{\beta, F}(\nu)
  \coloneqq \nu(F) - \beta_{\mathrm{KL}} \KL\bigl( \nu \parallel \nu^{(0)} \bigr).
\end{gather*}

\begin{proposition}[Parallel RL Dilemma Across the $\beta_{\mathrm{KL}}$ Spectrum]
  \label{prop:rl-kl}
  Under unconstrained sequential decoding ($w = 1$, $T = n$, where $\mathcal{P}_{\mathrm{par}} = \Delta(\mathcal{V}^{n})$), maximizing $J_{\beta}(R)$ preserves the base valid conditional law $R^{\star}_{\beta}(\cdot \mid E) = R^{(0)}(\cdot \mid E)$ for every $\beta_{\mathrm{KL}} > 0$.
  Over the factorized parallel class $\mathcal{P}_{\mathrm{par}}$, any maximizer $R_{\beta}$ of $J_{\beta}(R)$ for $\beta_{\mathrm{KL}} > 0$ obeys
  \begin{equation}
    \KL\bigl( R_{\beta} \parallel R^{(0)} \bigr)
    \leq \frac{1 - p^{(0)}}{\beta_{\mathrm{KL}}},
    \label{eq:thm3-kl-ball}
  \end{equation}
  whereas on coupled block $F \subseteq \mathcal{V}^{J}$, product maximizers of $J_{\beta, F}(\nu)$ cluster as $\beta_{\mathrm{KL}} \downarrow 0$ in the prior-dominant Dirac set and match its non-concave $\beta_{\mathrm{KL}} = 0$ maximizers:
  \begin{equation}
    \begin{aligned}
      &\lim_{\beta_{\mathrm{KL}} \downarrow 0} \textup{cluster}\bigl( \arg\max_{\nu} J_{\beta, F}(\nu) \bigr) \\
      &\qquad \subseteq \bigl\{ \delta_{x^{\star}} : x^{\star} \in \arg\max_{x \in F} \nu^{(0)}(x) \bigr\}, \\
      &\arg\max_{\nu} J_{0, F}(\nu)
      = \bigl\{ \delta_{x^{\star}} : x^{\star} \in F \bigr\}.
    \end{aligned}
    \label{eq:prop2-dirac-spectrum}
  \end{equation}
\end{proposition}

\begin{proof}
  See Appendix~\ref{app:thm3-part1}.
\end{proof}

Across $\mathcal{P}_{\mathrm{par}}$, Proposition~\ref{prop:rl-kl} exposes a structural KL dilemma: large $\beta_{\mathrm{KL}}$ confines $R_{\beta}$ near $R^{(0)}$ via \eqref{eq:thm3-kl-ball} and freezes parent parallel collisions \eqref{eq:cor-parent-cap}, while relaxing $\beta_{\mathrm{KL}} \downarrow 0$ collapses coupled blocks onto prior-dominant Dirac modes in \eqref{eq:prop2-dirac-spectrum}.
Taking $R^{(0)} = \Unif(\mathcal{V}^{n})$ gives $\KL(R \parallel R^{(0)}) = n \log |\mathcal{V}| - H(R)$, so positive-entropy regularization $+ \beta_{\mathrm{KL}} H(R)$ in maximum-entropy RL reduces to $J_{\beta}(R)$ up to a constant and obeys the identical dilemma.
Even without block factorization, exact $\beta_{\mathrm{KL}} = 0$ removes the serial Gibbs anchor: continuous policy-gradient flow concentrates mass monotonically onto dominant modes, while finite-batch advantage updates such as unclipped on-policy Proximal Policy Optimization (PPO) and GRPO share the same mode-proportional expected drift and break symmetric ties with positive probability (Proposition~\ref{prop:app-pg-drift}, Appendix~\ref{app:thm3-drift}).

Trajectory-wise objectives collapse modes because joint sequence evaluation directly penalizes cross-slot collisions, raising the question of whether additive token-wise distillation from a multimodal teacher $P_{\mathrm{t}}$ supported on $F$ can preserve coverage.
Because $P_{\mathrm{t}}$ couples slots jointly while the student $\nu = \bigotimes_{j \in J} \nu_{j}$ predicts marginals independently, token-wise self-distillation minimizes additive per-slot cross-entropy with slot-entropy penalty $\beta_{H} \geq 0$, instantiating certainty-forcing distillation in dParallel \citep{chen2025dparallel} when $\beta_{H} > 0$:
\begin{gather}
  \mathcal{L}_{\mathrm{tok}}(\nu; P_{\mathrm{t}})
  \coloneqq \frac{1}{|J|} \sum_{j \in J} \bigl[ H(P_{\mathrm{t}, j}, \nu_{j}) + \beta_{H} H(\nu_{j}) \bigr],
  \label{eq:sec23-block-objs} \\
  \mathcal{M}_{\mathrm{t}}
  \coloneqq \prod_{j \in J} \arg\max_{v \in \mathcal{V}} P_{\mathrm{t}, j}(v),
  \nonumber
\end{gather}
where $P_{\mathrm{t}, j}$ is the slot-$j$ marginal of $P_{\mathrm{t}}$, $\mathcal{M}_{\mathrm{t}}$ collects its coordinatewise marginal-mode tuples, and $H(P_{\mathrm{t}, j}, \nu_{j}) = \KL(P_{\mathrm{t}, j} \parallel \nu_{j}) + H(P_{\mathrm{t}, j})$ equals per-slot forward KL up to a constant.

\begin{theorem}[Collision Floor and Sharpening in Multimodal Self-Distillation]
  \label{thm:dynamics}
  For any multimodal teacher $P_{\mathrm{t}}$ supported on $F$ with $|\supp(P_{\mathrm{t}})| \geq 2$, minimizing \eqref{eq:sec23-block-objs} over product laws $\nu$ at $\beta_{H} = 0$ yields $\nu^{\star}_{j} = P_{\mathrm{t}, j}$ and hits the strict collision floor
  \begin{equation}
    \log \frac{1}{\nu^{\star}(F)}
    \geq \max_{j \in J} H_{\infty}(P_{\mathrm{t}, j})
    > 0,
    \label{eq:thm3-cfd-floor-main}
  \end{equation}
  where $H_{\infty}(P_{\mathrm{t}, j}) = -\log \max_{v \in \mathcal{V}} P_{\mathrm{t}, j}(v)$ is the slot min-entropy.
  For $\beta_{H} > 0$, every non-uniform slot $j \in J$ with $P_{\mathrm{t}, j}(v_{1}) > P_{\mathrm{t}, j}(v_{2}) > 0$ obeys
  \begin{equation}
    H(\nu^{\star}_{j}) < H(P_{\mathrm{t}, j}),
    \qquad
    \frac{\nu^{\star}_{j}(v_{1})}{\nu^{\star}_{j}(v_{2})}
    > \frac{P_{\mathrm{t}, j}(v_{1})}{P_{\mathrm{t}, j}(v_{2})},
    \label{eq:thm3-cfd-amp}
  \end{equation}
  while sending $\beta_{H} \to \infty$ drives every slot entropy to zero and concentrates minimizers onto $\mathcal{M}_{\mathrm{t}}$:
  \begin{equation}
    \begin{gathered}
      \lim_{\beta_{H} \to \infty} H(\nu^{\star}_{j}) = 0
      \quad (\forall j \in J), \\
      \lim_{\beta_{H} \to \infty} \textup{cluster}\bigl( \arg\min_{\nu} \mathcal{L}_{\mathrm{tok}}(\nu; P_{\mathrm{t}}) \bigr)
      \subseteq \bigl\{ \delta_{x^{\star}} : x^{\star} \in \mathcal{M}_{\mathrm{t}} \bigr\}.
    \end{gathered}
    \label{eq:thm3-cfd-cluster}
  \end{equation}
\end{theorem}

\begin{proof}
  See Appendix~\ref{app:thm3-part3}.
\end{proof}

Theorem~\ref{thm:dynamics} shows that matching a coupled multimodal teacher's marginals ($\beta_{H} = 0$) stalls at the min-entropy collision floor \eqref{eq:thm3-cfd-floor-main}, while enabling $\beta_{H} > 0$ amplifies dominant token odds \eqref{eq:thm3-cfd-amp} and concentrates $\nu^{\star}$ onto the coordinatewise marginal-mode Diracs of $\mathcal{M}_{\mathrm{t}}$ in \eqref{eq:thm3-cfd-cluster}.
Under a coherent dominant branch $\mathcal{M}_{\mathrm{t}} = \{x^{\star}\} \subseteq F$, such as any strict-majority teacher mode $P_{\mathrm{t}}(x^{\star}) > \frac{1}{2}$, sharpening lifts block validity toward one by pruning conditional coverage onto $\delta_{x^{\star}}$ without reward gradients, and conflicting marginal modes ($\mathcal{M}_{\mathrm{t}} \cap F = \varnothing$) push mass off $F$ entirely.
Together, Proposition~\ref{prop:rl-kl} and Theorem~\ref{thm:dynamics} complete Table~\ref{tab:taxonomy}: trajectory-wise supervision collapses marginals implicitly unless anchored by $\beta_{\mathrm{KL}} > 0$, and token-wise supervision either stalls at colliding marginals or collapses onto $\mathcal{M}_{\mathrm{t}}$, leaving no loss reweighting at $C_{+} = 0$ able to reconcile parallel validity with multimodal coverage.

\subsection{Constructive Escape Conditions}
\label{sec:escape}

Proposition~\ref{prop:rl-kl} and Theorem~\ref{thm:dynamics} show that adjusting training losses on a fixed factorized head ($R \in \mathcal{P}_{\mathrm{par}}$) buys parallel validity only by pruning valid branches.
By the capacity frontier \eqref{eq:thm2-linear}, attaining zero-error full coverage $(p = 1, \Delta = 0)$ at fixed verifier semantics requires relaxing one of two structural premises: injecting cross-position latent coordination ($C_{+} > 0$) when $\Gamma_{0} < |E|$, or eliminating effective branching loss ($d_{\mathrm{eff}} = 0$) through commitment scheduling at $C_{+} = 0$.
Unlike isotropic MDS codes where every $r$-subset branches symmetrically, real code and reasoning tasks concentrate high-level algorithmic or deductive choices in an early branching set before deterministic syntactic or algebraic closure.
Formally, we say $E \subseteq \mathcal{V}^{n}$ admits a branching-closure partition of $\{1, \ldots, n\}$ into a branching slot set $S_{\mathrm{br}}$ of size $r_{\mathrm{br}}$ and a closure slot set $S_{\mathrm{cl}}$ satisfying
\begin{equation*}
  S_{\mathrm{br}} \sqcup S_{\mathrm{cl}}
  = \{1, \ldots, n\},
  \quad
  r_{\mathrm{br}}
  \coloneqq |S_{\mathrm{br}}| \geq 2,
  \quad
  S_{\mathrm{cl}} \neq \varnothing,
\end{equation*}
when every valid assignment on $S_{\mathrm{br}}$ uniquely determines $S_{\mathrm{cl}}$, while no zero-error multi-token product step touching unrevealed $S_{\mathrm{br}}$ from a proper subset of $S_{\mathrm{br}}$ covers all valid block continuations (Appendix~\ref{app:prop3-part2}).
We contrast prefix-before-suffix schedules that decode $S_{\mathrm{br}}$ before $S_{\mathrm{cl}}$: serial-early parallel-terminal (\texttt{SE-PT}) commits $S_{\mathrm{br}}$ serially before closing $S_{\mathrm{cl}}$ at width $w$, whereas parallel-early serial-terminal (\texttt{PE-ST}) reverses those widths.

\begin{proposition}[Constructive Escape Conditions]
  \label{prop:escape}
  Under complete $T$-round budget $(T, w)$ on valid set $E \subseteq \mathcal{V}^{n}$:
  \begin{enumerate}[label=\textup{(\roman*)},leftmargin=1.9em,itemsep=0.25ex,topsep=0.3ex]
    \item \emph{Minimal Latent Coordination ($C_{+} > 0$).} Every zero-error policy obeys $|\supp R| \leq L \, \Gamma_{0}$.
    Whenever $\Gamma_{0} < |E|$, this bound rules out $(p = 1, \Delta = 0)$ under post-hoc temperature rescaling for $R \in \mathcal{P}_{\mathrm{par}}$.
    On any $[n, r]_{q}$ linear code with $d_{\mathrm{eff}} > 0$, the minimal coordination resources achieving $(p = 1, \Delta = 0)$ at fixed $(T, w)$ are
    \begin{equation}
      \min_{\substack{R : p = 1 \\ \Delta = 0}} C_{+} = d_{\mathrm{eff}} \log q,
      \quad
      \min_{\substack{R : p = 1 \\ \Delta = 0}} L = q^{d_{\mathrm{eff}}}.
      \label{eq:prop3-latent-linear}
    \end{equation}

    \item \emph{Boundary-Aware Hybrid Scheduling ($C_{+} = 0$).} Within $\mathcal{P}_{\mathrm{par}}$, an $[n, r]_{q}$ MDS code admits $(p = 1, \Delta = 0)$ if and only if $T \geq \lceil r / w \rceil + \lceil (n - r) / w \rceil$, where $b = 0$.
    On any branching-closure partition $(S_{\mathrm{br}}, S_{\mathrm{cl}})$, \texttt{SE-PT} achieves $(p = 1, \Delta = 0)$ in
    \begin{equation}
      T
      = r_{\mathrm{br}} + \left\lceil \frac{|S_{\mathrm{cl}}|}{w} \right\rceil
      \label{eq:prop3-sept-rounds}
    \end{equation}
    rounds, minimal among prefix-before-suffix schedules in $\mathcal{P}_{\mathrm{par}}$, whereas \texttt{PE-ST} with $w \geq 2$ and every schedule $\phi$ taking a multi-token step touching unrevealed $S_{\mathrm{br}}$ from a proper branching prefix satisfy $\Gamma_{\phi}(\varnothing, T) < |E|$.
  \end{enumerate}
\end{proposition}

\begin{proof}
  See Appendix~\ref{app:prop3}.
\end{proof}

Proposition~\ref{prop:escape} translates our capacity diagnosis into two concrete design prescriptions.
First, under tight parallel decoding ($\Gamma_{0} < |E|$), Proposition~\ref{prop:escape}(i) shows that post-hoc temperature rescaling \citep{yue2025does,gong2025diffucoder} leaves latent coordination unchanged ($L = 1$), so preserving full multimodal coverage under uniform wide steps ($w > 1$) requires coupled output heads or shared discrete latents \citep{li2026codd} supplying at least $d_{\mathrm{eff}} \log q$ nats of coordination \eqref{eq:prop3-latent-linear}.
Even under sequential decoding ($w = 1$), heating collapsed weights scales token marginals isotropically without restoring pruned branches, pushing mass outside $E$ before erased modes re-emerge.

Second, on existing uncoordinated architectures ($C_{+} = 0$), Proposition~\ref{prop:escape}(ii) prescribes keeping multimodal base weights frozen rather than pruning branches via post-training, and reallocating a fixed number of function evaluations (NFE) asymmetrically across branching and closure phases \eqref{eq:prop3-sept-rounds}.
When a structural prefix boundary is explicit, such as after prefilling a function signature, static \texttt{SE-PT} commits the early control-flow prefix serially at width $1$ to resolve competing branches without collision before closing the remaining body in parallel at width $w > 1$, directly testable against matched-NFE \texttt{PE-ST}.
When the branching boundary is latent in free generation, entropy-bounded adaptive unmasking (EB-Sampler) \citep{benhamu2025accelerated} provides a natural online proxy for branching uncertainty.
We instantiate this criterion as an NFE-calibrated switch on candidate block entropy (\texttt{H-Gated}), serializing blocks above threshold $\gamma^{\star}$ at width $1$ and parallelizing low-entropy blocks at width $w$.
To isolate gate direction at matched NFE, we pair \texttt{H-Gated} with uniform decoding and polarity-inverted \texttt{Anti-H-Gated}, which parallelizes high-entropy blocks and serializes low-entropy ones.

\section{Experiments}
\label{sec:experiments}

\subsection{Experimental Setup}
\label{sec:exp-setup}

\begin{table*}[t]
  \caption{Public parent--child dLLM checkpoints and decoding regimes evaluated across our experiments. ``All~4'' denotes HumanEval+ (HE+), MBPP+, GSM8K, and MATH-500, and $n$/Win.\ denotes canvas length and block window.}
  \label{tab:setup}
  \centering
  \footnotesize
  \setlength{\tabcolsep}{2pt}
  \renewcommand{\arraystretch}{0.78}
  \begin{tabular*}{\textwidth}{@{\extracolsep{\fill}}lllcl@{}}
    \toprule
    \multicolumn{5}{@{}l}{\textit{(a) Public parent--child checkpoints across three dLLM families}} \\
    \midrule
    Family & Checkpoint & Granularity / Regime & $n$/Win. & Benchmarks \\
    \midrule
    \multirow{6}{*}{LLaDA-8B} & LLaDA-8B-Instruct \citep{nie2025large} & Base ($R^{(0)}$) & $256$/$32$ & All~4 \\
    & LLaDA-1.5 \citep{zhu2025llada15} & Traj-Wise ($\beta_{\mathrm{KL}} > 0$, VRPO) & $256$/$32$ & All~4 \\
    & LLaDA-dParallel \citep{chen2025dparallel} & Token-Wise ($\beta_{H} > 0$, dParallel) & $256$/$32$ & All~4 \\
    & LLaDA-JustGRPO-Code \citep{ni2026flexibility} & Traj-Wise ($\beta_{\mathrm{KL}} = 0$, GRPO) & $256$/$32$ & HE+, MBPP+ \\
    & LLaDA-JustGRPO-GSM8K \citep{ni2026flexibility} & Traj-Wise ($\beta_{\mathrm{KL}} = 0$, GRPO) & $256$/$32$ & GSM8K \\
    & LLaDA-JustGRPO-Math \citep{ni2026flexibility} & Traj-Wise ($\beta_{\mathrm{KL}} = 0$, GRPO) & $256$/$32$ & MATH-500 \\
    \addlinespace[0.3ex]
    \multirow{2}{*}{DiffuCoder-7B} & DiffuCoder-7B-Instruct \citep{gong2025diffucoder} & Base ($R^{(0)}$) & $512$/full & HE+, MBPP+ \\
    & DiffuCoder-7B-cpGRPO \citep{gong2025diffucoder} & Traj-Wise ($\beta_{\mathrm{KL}} \downarrow 0$, cpGRPO) & $512$/full & HE+, MBPP+ \\
    \addlinespace[0.3ex]
    \multirow{2}{*}{Dream-7B} & Dream-7B-Instruct \citep{ye2025dream} & Base ($R^{(0)}$) & $256$/$32$ & All~4 \\
    & Dream-dParallel \citep{chen2025dparallel} & Token-Wise ($\beta_{H} > 0$, dParallel) & $256$/$32$ & All~4 \\
    \bottomrule
  \end{tabular*}

  \vspace{0.35ex}

  \begin{tabular*}{\textwidth}{@{\extracolsep{\fill}}llll@{}}
    \toprule
    \multicolumn{4}{@{}l}{\textit{(b) Decoding speed regimes and step-budget controls}} \\
    \midrule
    Regime & Tightness & Unmasking Rule & Stopping / NFE Control \\
    \midrule
    Sequential ($w = 1$) & $b_{\mathrm{eff}} = 0$ & Left-to-right (LTR), $1$ tok./step & First-EOS ($\tau = 1.0$, $[0.5, 2.0]$) \\
    Static parallel ($w \in \{2, 4, 8\}$) & $b_{\mathrm{eff}} > 0$ & LTR, conf., max-prob., neg.-ent. & First-EOS or fixed-canvas trunc. \\
    Adaptive (EB-Sampler) & Variable & $\sum_{j} H(R_{s, j}) - \max_{j} H(R_{s, j}) \leq \gamma_{\mathrm{EB}}$ & $\gamma^{\star}_{\mathrm{EB}}$ to parent ($\gamma_{\mathrm{EB}} = 0.35$) \\
    Boundary-aware (\texttt{H-Gated}, \texttt{SE-PT}) & $\{1, w\}$ & Entropy gate / prefix-first & Matched to \texttt{Anti-H-Gated}, \texttt{PE-ST} \\
    \bottomrule
  \end{tabular*}
  \vspace{-1.0ex}
\end{table*}

\paragraph{Checkpoints and Decoding Regimes.}
Table~\ref{tab:setup} pairs each pretrained base model $R^{(0)}$ across three dLLM families with post-trained children spanning strong base-anchored Traj-Wise ($\beta_{\mathrm{KL}} > 0$), unanchored or weakly regularized Traj-Wise ($\beta_{\mathrm{KL}} \downarrow 0$), and Token-Wise ($\beta_{H} > 0$), evaluating all $18$ pairs at $w \in \{1, 4\}$ and code pairs across adaptive and boundary-aware schedules.
Here Traj-Wise ($\beta_{\mathrm{KL}} \downarrow 0$) groups $\beta_{\mathrm{KL}} = 0$ JustGRPO with cpGRPO, which uses $\beta_{\mathrm{KL}} = 0.01$ and resets its reference policy every $64$ steps without a fixed base anchor.
Comparing left-to-right (LTR) sequential ($b_{\mathrm{eff}} = 0$) with static parallel ($b_{\mathrm{eff}} > 0$), adaptive EB-Sampler, and boundary-aware schedules isolates weight pruning from collisions.

\paragraph{Benchmarks and Semantic Canonicalization.}
We evaluate sandboxed code synthesis on HumanEval+ ($Q = 164$) and MBPP+ ($Q = 378$) \citep{liu2023evalplus}, plus math reasoning on GSM8K ($Q = 1{,}319$) \citep{cobbe2021training} and MATH-500 ($Q = 500$) \citep{hendrycks2021math}.
Spanning near-ceiling arithmetic to non-saturated code and competition math, all four pair domain-matched checkpoints with deterministic verification.
Our canonicalizer $g_{i}$ (Section~\ref{sec:prelim}) maps passing code to $\alpha$-renamed ASTs (\texttt{alpha\_ast}) and delimiter-extracted math answers (\texttt{\#\#\#\#} or \texttt{\textbackslash boxed}) to normalized equation traces, with raw, unrenamed-AST, and skeleton checks in Appendix~\ref{app:exp-protocol}.

\begin{table*}[t]
  \caption{Fast parallel ($w = 4$) versus sequential ($w = 1$, LTR) evaluation across ten public checkpoints ($N = 32$, $\tau = 1.0$, \texttt{alpha\_ast}), where P@$k$ denotes $\Pass@k$, $H_{0}$ is round-$1$ entropy (nats), and LLaDA-JustGRPO in~(b) uses domain-matched GSM8K and MATH weights from Table~\ref{tab:setup}.}
  \label{tab:exp1_main}
  \centering
  \footnotesize
  \setlength{\tabcolsep}{1.25pt}
  \renewcommand{\arraystretch}{0.82}
  \begin{tabular*}{\textwidth}{@{\extracolsep{\fill}}lccccccccccccccc@{}}
    \toprule
    \multicolumn{16}{@{}l}{\textit{(a) Code synthesis (HumanEval+ $Q = 164$ and MBPP+ $Q = 378$, conditional diversity $\cDV@4$)}} \\
    \midrule
    & \multicolumn{7}{c}{\textbf{HumanEval+} ($Q = 164$)} & \hspace{0.9em} & \multicolumn{7}{c}{\textbf{MBPP+} ($Q = 378$)} \\
    \cmidrule(lr){2-8} \cmidrule(l){10-16}
    & \multicolumn{2}{c}{Fast ($w = 4$)} & \multicolumn{5}{c}{Sequential ($w = 1$)} & & \multicolumn{2}{c}{Fast ($w = 4$)} & \multicolumn{5}{c}{Sequential ($w = 1$)} \\
    \cmidrule(lr){2-3} \cmidrule(lr){4-8} \cmidrule(lr){10-11} \cmidrule(l){12-16}
    Checkpoint & P@$1$ & P@$32$ & P@$1$ & P@$32$ & DV@$32$ & cDV@$4$ & $H_{0}$ & & P@$1$ & P@$32$ & P@$1$ & P@$32$ & DV@$32$ & cDV@$4$ & $H_{0}$ \\
    \midrule
    LLaDA-8B-Instruct & 0.002 & 0.030 & 0.228 & 0.659 & 3.18 & 2.96 & 3.04 & & 0.001 & 0.040 & 0.340 & 0.704 & 3.97 & 2.68 & 2.41 \\
    LLaDA-1.5 & 0.006 & 0.061 & 0.249 & 0.634 & 3.40 & 2.94 & 2.82 & & 0.003 & 0.077 & 0.367 & 0.722 & 4.12 & 2.64 & 2.24 \\
    LLaDA-dParallel & 0.029 & 0.189 & 0.303 & 0.646 & 2.92 & 2.50 & 2.43 & & 0.082 & 0.450 & 0.451 & 0.693 & 2.90 & 2.13 & 1.63 \\
    LLaDA-JustGRPO-Code & 0.157 & 0.439 & 0.424 & 0.610 & 2.24 & 2.02 & 0.23 & & 0.306 & 0.595 & 0.518 & 0.659 & 1.97 & 1.72 & 0.31 \\
    \addlinespace[0.32ex]
    DiffuCoder-7B-Instruct & 0.002 & 0.043 & 0.297 & 0.835 & 6.01 & 3.45 & 2.50 & & 0.007 & 0.135 & 0.417 & 0.847 & 6.01 & 3.02 & 2.41 \\
    DiffuCoder-7B-cpGRPO & 0.131 & 0.555 & 0.630 & 0.811 & 3.37 & 2.03 & 0.02 & & 0.173 & 0.638 & 0.656 & 0.765 & 2.35 & 1.70 & 0.01 \\
    \addlinespace[0.32ex]
    Dream-7B-Instruct & 0.000 & 0.006 & 0.268 & 0.811 & 5.49 & 3.43 & 4.42 & & 0.001 & 0.026 & 0.351 & 0.810 & 5.07 & 2.95 & 4.58 \\
    Dream-dParallel & 0.007 & 0.152 & 0.423 & 0.841 & 6.21 & 3.07 & 3.38 & & 0.037 & 0.389 & 0.515 & 0.812 & 4.64 & 2.49 & 3.38 \\
    \bottomrule
  \end{tabular*}

  \vspace{0.5ex}

  \begin{tabular*}{\textwidth}{@{\extracolsep{\fill}}lccccccccccccccc@{}}
    \toprule
    \multicolumn{16}{@{}l}{\textit{(b) Mathematical reasoning (GSM8K $Q = 1{,}319$ and MATH-500 $Q = 500$, conditional diversity $\cDV@16$)}} \\
    \midrule
    & \multicolumn{7}{c}{\textbf{GSM8K} ($Q = 1{,}319$)} & \hspace{0.9em} & \multicolumn{7}{c}{\textbf{MATH-500} ($Q = 500$)} \\
    \cmidrule(lr){2-8} \cmidrule(l){10-16}
    & \multicolumn{2}{c}{Fast ($w = 4$)} & \multicolumn{5}{c}{Sequential ($w = 1$)} & & \multicolumn{2}{c}{Fast ($w = 4$)} & \multicolumn{5}{c}{Sequential ($w = 1$)} \\
    \cmidrule(lr){2-3} \cmidrule(lr){4-8} \cmidrule(lr){10-11} \cmidrule(l){12-16}
    Checkpoint & P@$1$ & P@$32$ & P@$1$ & P@$32$ & DV@$32$ & cDV@$16$ & $H_{0}$ & & P@$1$ & P@$32$ & P@$1$ & P@$32$ & DV@$32$ & cDV@$16$ & $H_{0}$ \\
    \midrule
    LLaDA-8B-Instruct & 0.014 & 0.294 & 0.522 & 0.973 & 12.58 & 12.29 & 3.15 & & 0.000 & 0.006 & 0.265 & 0.724 & 7.32 & 13.87 & 3.43 \\
    LLaDA-1.5 & 0.035 & 0.480 & 0.591 & 0.982 & 13.89 & 12.25 & 3.08 & & 0.001 & 0.038 & 0.294 & 0.732 & 7.87 & 13.54 & 3.36 \\
    LLaDA-dParallel & 0.111 & 0.798 & 0.704 & 0.960 & 8.71 & 7.28 & 1.70 & & 0.011 & 0.156 & 0.341 & 0.706 & 5.98 & 9.22 & 2.34 \\
    LLaDA-JustGRPO & 0.303 & 0.957 & 0.864 & 0.973 & 8.47 & 6.20 & 1.84 & & 0.082 & 0.468 & 0.422 & 0.748 & 8.08 & 10.26 & 2.48 \\
    \addlinespace[0.32ex]
    Dream-7B-Instruct & 0.001 & 0.029 & 0.308 & 0.970 & 8.20 & 12.10 & 4.34 & & 0.000 & 0.010 & 0.251 & 0.742 & 7.39 & 14.66 & 4.37 \\
    Dream-dParallel & 0.010 & 0.208 & 0.450 & 0.975 & 8.42 & 8.92 & 3.25 & & 0.002 & 0.042 & 0.356 & 0.768 & 8.92 & 12.86 & 3.26 \\
    \bottomrule
  \end{tabular*}
  \vspace{-1.0ex}
\end{table*}

\paragraph{Coverage Estimators and Paired Inference.}
We draw $N = 32$ rollouts per task ($N = 128$ on HumanEval+ for crossover analysis), reporting unbiased $\Pass@k$ and $\DV@k$ anchored on $\Pass@1$ plus Rao--Blackwellized $\hat{D}_{i, m}$ for $\cDV@m$ (Proposition~\ref{prop:three-tier}).
Setting $m = 4$ at $N = 32$ matches base valid-hit counts across regimes without filtering to trivial tasks, scaling to $m = 16$ on GSM8K and MATH-500 and $m = 64$ at $N = 128$ ($m \in \{2, 4, 8, 16\}$ sensitivity in Appendix~\ref{app:exp-protocol}).
Paired $\cDV@m$ tests require $M_{i} \geq m$ on $\geq 20$ tasks, $H_{0}$ averages round-$1$ entropy (nats) over the first $16$ masked slots, and inference uses $10{,}000$-draw bootstrap $95\%$ bands with Holm-adjusted exact McNemar tests.

We test three research questions:
\begin{itemize}[leftmargin=1.4em,itemsep=0pt,topsep=0.1ex,parsep=0pt]
  \item \textbf{RQ1 (Reversal, \S\ref{sec:exp-reversal}):} Do post-trained dLLMs prune support for parallel gains and reverse sequentially?
  \item \textbf{RQ2 (Dynamics, \S\ref{sec:exp-dynamics}):} How do KL regularization and entropy penalties steer accuracy--diversity trajectories?
  \item \textbf{RQ3 (Escape, \S\ref{sec:exp-escape}):} Can temperature rescaling restore modes, or boundary-aware schedules preserve them?
\end{itemize}

\subsection{Cross-Decoding Reversal and Collision Lock-In}
\label{sec:exp-reversal}

\begin{figure*}[!t]
  \centering
  \includegraphics[width=\textwidth]{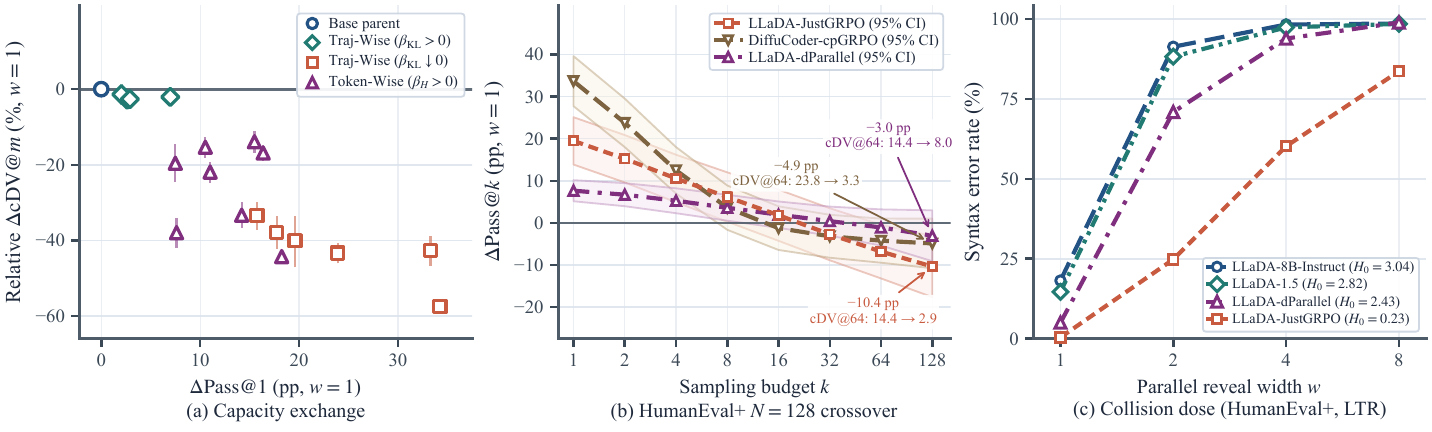}
  \caption{Cross-family diagnostics across the four benchmarks.
    Panels show (a) within-family accuracy--diversity shifts ($m = 4$ code, $m = 16$ math, paired $95\%$ CIs), (b) HumanEval+ $N = 128$ $\Delta\Pass@k$ curves (simultaneous $95\%$ bands), and (c) LLaDA-8B syntax errors across parallel reveal width $w$.}
  \label{fig:exp1_observational}
  \vspace{-1.0ex}
\end{figure*}

We first evaluate \textbf{RQ1} within each family block of Table~\ref{tab:exp1_main}, comparing every post-trained child $R^{(1)}$ strictly against its own parent $R^{(0)}$ across fast parallel ($w = 4$) and sequential ($w = 1$) decoding.
At $w = 4$, every base parent stalls at $\Pass@1 \leq 0.014$, whereas JustGRPO, cpGRPO, and dParallel substantially lift parallel $\Pass@1$ and $\Pass@32$ and sharply lower round-$1$ entropy $H_{0}$.
This joint shift shows that base models fail under cross-slot product collisions, and that Traj-Wise ($\beta_{\mathrm{KL}} \downarrow 0$) and Token-Wise ($\beta_{H} > 0$) recover parallel accuracy by concentrating token marginals.
Decoding those same weights at $w = 1$ raises child $\Pass@1$ over $R^{(0)}$, but contracts $\cDV@m$ across all $14$ pairs and already lowers sequential $\Pass@32$ across every pruned LLaDA-8B and DiffuCoder-7B code child, confirming that removing collisions exposes permanent weight-level branch pruning (Corollary~\ref{cor:reversal}).
Within LLaDA-8B, Traj-Wise ($\beta_{\mathrm{KL}} > 0$) checkpoint LLaDA-1.5 keeps $H_{0}$ near base levels and $\cDV@m$ within $3\%$ of LLaDA-8B-Instruct while remaining at $\Pass@1 \leq 0.035$ under $w = 4$, reflecting KL-ball confinement \eqref{eq:thm3-kl-ball} that preserves multimodal coverage at the cost of parent collisions.

In Table~\ref{tab:exp1_main}, unconditional $\DV@32$ rises despite lower $\cDV@m$ on MATH-500 and Dream-7B HumanEval+, and GSM8K $\Pass@32$ ties at $0.973$ even as LLaDA-JustGRPO loses $57.5\%$ of paired $\cDV@16$.
Both anomalies follow from Proposition~\ref{prop:three-tier}, as higher $\Pass@1$ inflates $\DV@32$ through larger hit counts $M_{i}$ and ceiling saturation hides intra-task mode loss in $\Pass@k$ (Appendix~\ref{app:case-math}).
Anchoring each family's base parent at $(0, 0)$ in Figure~\ref{fig:exp1_observational}(a) plots within-family shifts $(\Delta \Pass@1, \Delta \cDV@m / \cDV@m(R^{(0)}))$ across all $18$ pairs, separating $14$ lower-right Traj-Wise ($\beta_{\mathrm{KL}} \downarrow 0$) and Token-Wise ($\beta_{H} > 0$) pairs from four origin-clustered Traj-Wise ($\beta_{\mathrm{KL}} > 0$) pairs and confirming the objective bifurcation of Section~\ref{sec:dynamics} without hit-rate or cross-family confounding.
Matched-NFE adaptive EB-Sampler on HumanEval+ reproduces this $\cDV@4$ contraction across all four Traj-Wise ($\beta_{\mathrm{KL}} \downarrow 0$) and Token-Wise ($\beta_{H} > 0$) code pairs while preserving Traj-Wise ($\beta_{\mathrm{KL}} > 0$) LLaDA-1.5 ($2.74 \to 2.60$, $n = 60$, Holm simultaneous $p = 0.196$, Appendix~\ref{app:exp1-supp}), confirming that this bifurcation persists under adaptive unmasking orders.

Across all $22$ fixed-width pairs at $\tau \leq 1.0$, $85\%$--$100\%$ of child $w = 4$ unlocks were already solved by the same-family parent at $w = 1$.
When Figure~\ref{fig:exp1_observational}(b) scales sequential HumanEval+ sampling to $N = 128$, large $k = 1$ child leads erode monotonically and cross below zero by $k = 128$ for LLaDA-JustGRPO, DiffuCoder-cpGRPO, and LLaDA-dParallel, alongside over $80\%$ common $\cDV@64$ loss on both GRPO children.
This crossover occurs because post-training lifts small-$k$ accuracy by eliminating high-entropy syntax errors around existing base solutions rather than learning new algorithms, while extinguishing alternative valid branches needed at large $k$ (Corollary~\ref{cor:reversal}(ii)).
Specifically, parents suffer $18\%$--$33\%$ sequential syntax crashes whose transient failures on child-only tasks average out under repeated sampling.
On parent-only tasks, by contrast, pruned children lock onto one wrong branch and hit syntax-clean assertion deadlocks across $61\%$--$86\%$ of rollouts across all eight pruned code pairs (Appendix~\ref{app:exp1-supp} and Appendix~\ref{app:case-code}).
Dream-dParallel retains $+3.0$ percentage points at $k = 128$ despite a $43.4\%$ $\cDV@64$ drop for the same reason, as repairing Dream-7B-Instruct's $33.4\%$ syntax crash rate still outweighs its moderate pruning.

\begin{figure*}[!t]
  \centering
  \includegraphics[width=\textwidth]{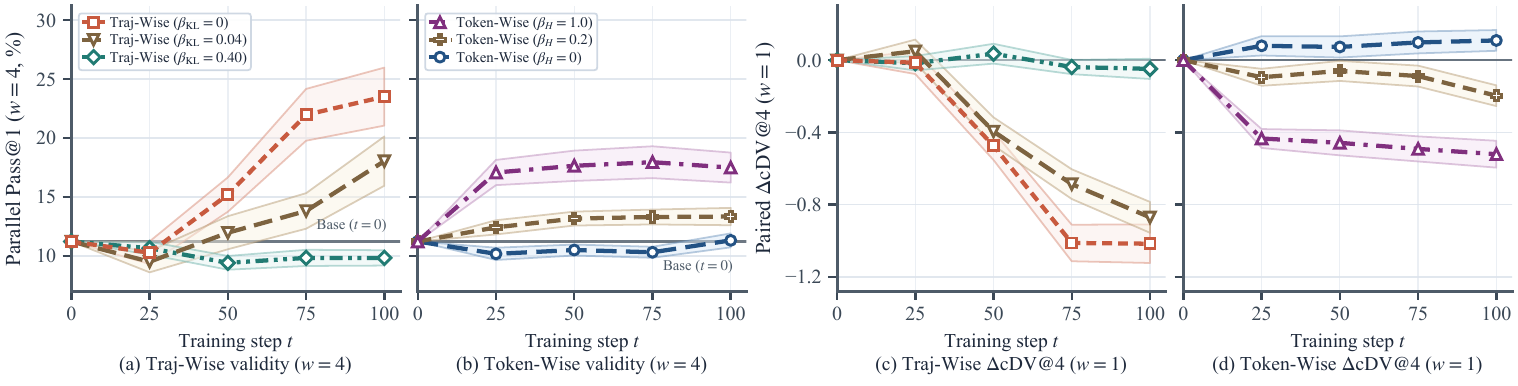}
  \caption{Controlled single-backbone post-training trajectories on HumanEval+ across six LLaDA-8B-Instruct LoRA branches ($\pm 1$ SE ribbons relative to shared $t = 0$).
    Panels compare parallel $\Pass@1$ ($w = 4$, low-confidence) in (a),~(b) and paired sequential $\Delta\cDV@4$ ($w = 1$, LTR) in (c),~(d).}
  \label{fig:exp2_dynamics}
  \vspace{-1.0ex}
\end{figure*}

Finally, Figure~\ref{fig:exp1_observational}(c) sweeps parallel reveal width $w \in \{1, 2, 4, 8\}$ across the LLaDA-8B family on HumanEval+.
Revealing just $w = 2$ concurrent tokens already sends syntax errors above $88\%$ on high-entropy LLaDA-8B-Instruct and LLaDA-1.5 and to $70.9\%$ on LLaDA-dParallel, while even low-entropy LLaDA-JustGRPO-Code climbs from $0.4\%$ at $w = 1$ and $24.8\%$ at $w = 2$ to $83.6\%$ at $w = 8$.
This dose response shows that sharpening an uncoordinated head only postpones product collisions to wider blocks rather than inducing cross-slot coordination.
Under diffuse marginals, paired delimiters and binary operators form coupled cores of size $\kappa = 2$ that collide immediately at $w = 2$ (Theorem~\ref{thm:single-step}), ordering syntax crash rates by $H_{0}$ within each family prior to $w = 8$ saturation (Appendix~\ref{app:exp1-supp}).
As $w$ grows further, each block spans residual uncollapsed branch and check slots, reintroducing collisions even on heavily pruned RL weights (Theorem~\ref{thm:capacity}).

\subsection{Controlled Post-Training Objective Dynamics}
\label{sec:exp-dynamics}

\begin{table*}[t]
  \caption{Controlled single-backbone endpoints ($t = 100$) versus shared LLaDA-8B-Instruct ($t = 0$) on HumanEval+ ($N = 32$, $\tau = 1.0$, \texttt{alpha\_ast}, on-policy GRPO for Traj-Wise), reporting fixed-canvas parallel ($w = 4$, low-confidence) and sequential ($w = 1$, LTR) metrics, syntax error rate (Syn.), and paired $\Delta \cDV@4$.}
  \label{tab:exp2_dynamics}
  \centering
  \footnotesize
  \setlength{\tabcolsep}{2.4pt}
  \renewcommand{\arraystretch}{0.83}
  \begin{tabular*}{\textwidth}{@{\extracolsep{\fill}}llccccccccccc@{}}
    \toprule
    & & \multicolumn{3}{c}{Fast ($w = 4$, low-conf.)} & \hspace{0.8em} & \multicolumn{7}{c}{Sequential ($w = 1$, LTR)} \\
    \cmidrule(lr){3-5} \cmidrule(l){7-13}
    Granularity & Control & P@$1$ & P@$32$ & Syn.\ (\%) & & P@$1$ & P@$32$ & DV@$32$ & cDV@$4$ & $\Delta$cDV@$4$ & Syn.\ (\%) & $H_{0}$ \\
    \midrule
    Base ($t = 0$) & Shared init.\ & 0.112 & 0.476 & 59.1 & & 0.228 & 0.659 & 3.18 & 2.96 & --- & 18.2 & 3.04 \\
    \midrule
    Traj-Wise & $\beta_{\mathrm{KL}} = 0$ & 0.235 & 0.482 & 26.8 & & 0.375 & 0.598 & 2.57 & 2.19 & $-1.02$ & 1.0 & 0.23 \\
    Traj-Wise & $\beta_{\mathrm{KL}} = 0.04$ & 0.180 & 0.402 & 30.6 & & 0.330 & 0.549 & 2.15 & 2.10 & $-0.87$ & 1.4 & 0.61 \\
    Traj-Wise & $\beta_{\mathrm{KL}} = 0.40$ & 0.098 & 0.421 & 64.4 & & 0.224 & 0.628 & 3.28 & 2.96 & $-0.05$ & 16.2 & 2.97 \\
    \midrule
    Token-Wise & $\beta_{H} = 0$ & 0.113 & 0.421 & 57.3 & & 0.191 & 0.604 & 2.75 & 2.94 & $+0.11$ & 26.7 & 3.11 \\
    Token-Wise & $\beta_{H} = 0.2$ & 0.133 & 0.457 & 47.9 & & 0.257 & 0.652 & 3.19 & 2.84 & $-0.20$ & 10.7 & 2.52 \\
    Token-Wise & $\beta_{H} = 1.0$ & 0.175 & 0.476 & 32.7 & & 0.304 & 0.640 & 3.00 & 2.52 & $-0.52$ & 4.0 & 1.71 \\
    \bottomrule
  \end{tabular*}
  \vspace{-1.0ex}
\end{table*}

Turning to \textbf{RQ2}, we train six single-factor LoRA branches from shared LLaDA-8B-Instruct weights ($t = 0$) on $19{,}374$ zero-overlap \texttt{AceCode-Hard} prompts, pairing sequential LTR ($w = 1$) with $w = 4$ low-confidence decoding across $t \in \{0, 25, 50, 75, 100\}$ (Appendix~\ref{app:exp2-exp3-supp}).
Macroscopically, Table~\ref{tab:exp2_dynamics} and Figure~\ref{fig:exp2_dynamics} show strictly opposite trajectories between parallel $\Pass@1$ and paired sequential $\Delta\cDV@4$ across both families.
Every rise in $w = 4$ $\Pass@1$ in Figure~\ref{fig:exp2_dynamics}(a),~(b) pairs with a drop in $w = 1$ $\Delta\cDV@4$ in Figure~\ref{fig:exp2_dynamics}(c),~(d), inverting the branch ordering across both $\beta_{\mathrm{KL}}$ and $\beta_{H}$.
Diversity-preserving branches stay flat at the $t = 0$ parallel baseline, confirming an inverse trade-off on a fixed uncoordinated head regardless of supervision granularity.

Across the Traj-Wise RL branches, KL regularization governs only the speed and radius of drift from $R^{(0)}$ rather than reconciling parallel accuracy with diversity (Proposition~\ref{prop:rl-kl}).
At $\beta_{\mathrm{KL}} = 0$, RL stays near the $t = 0$ baseline in both panels through $t = 25$ while early updates trim sequential syntax noise.
Pushing $w = 4$ $\Pass@1$ from $0.103$ to $0.235$ over $t \in [25, 100]$ then requires tie-breaking across valid branches, collapsing $H_{0}$ to $0.23$, cutting paired $\cDV@4$ by $-1.02$, and lowering sequential $\Pass@32$ from $0.659$ to $0.598$.
Strong anchoring ($\beta_{\mathrm{KL}} = 0.40$) confines weights within the KL ball \eqref{eq:thm3-kl-ball} to preserve $H_{0} = 2.97$ and $\cDV@4 = 2.96$, whereas retaining those diffuse marginals leaves $w = 4$ decoding trapped at $\Pass@1 = 0.098$ with $64.4\%$ syntax errors.
Weak anchoring ($\beta_{\mathrm{KL}} = 0.04$) merely delays this transition by roughly $25$ steps before graded rewards and finite-batch group advantages pull weights into the low-entropy basin \eqref{eq:prop2-dirac-spectrum} by $t = 100$, lifting $w = 4$ $\Pass@1$ to $0.180$ while losing $0.87$ paired $\cDV@4$ and dropping sequential $\Pass@32$ to $0.549$.

The offline Token-Wise branches reproduce this trade-off on a fixed pool of $512$ unit-tested $t = 0$ teacher completions without online RL updates, confirming that mode pruning stems from factorized marginal projection rather than policy-gradient reward optimization (Theorem~\ref{thm:dynamics}).
Pure marginal matching ($\beta_{H} = 0$) averages across incompatible teacher branches and stalls at the min-entropy collision floor \eqref{eq:thm3-cfd-floor-main}, leaving $w = 4$ $\Pass@1$ flat at $0.113$ with $57.3\%$ syntax errors while preserving $\cDV@4 = 2.94$.
Enabling slot-entropy penalties ($\beta_{H} \in \{0.2, 1.0\}$) on that identical offline pool escapes this floor by amplifying dominant token odds \eqref{eq:thm3-cfd-amp}, monotonically lowering $H_{0}$ from $3.11$ to $1.71$ as parallel $\Pass@1$ rises and sequential $\cDV@4$ contracts.
At $\beta_{H} = 1.0$, sharpening alone lifts $w = 4$ $\Pass@1$ to $0.175$ and cuts syntax errors to $32.7\%$, recovering half of GRPO's parallel gain and over $80\%$ of its syntax cleanup while already losing $0.52$ paired $\cDV@4$ (Appendix~\ref{app:case-dynamics}).

\subsection{Temperature Limits and Boundary-Aware Scheduling}
\label{sec:exp-escape}

\begin{figure*}[!t]
  \centering
  \includegraphics[width=\textwidth]{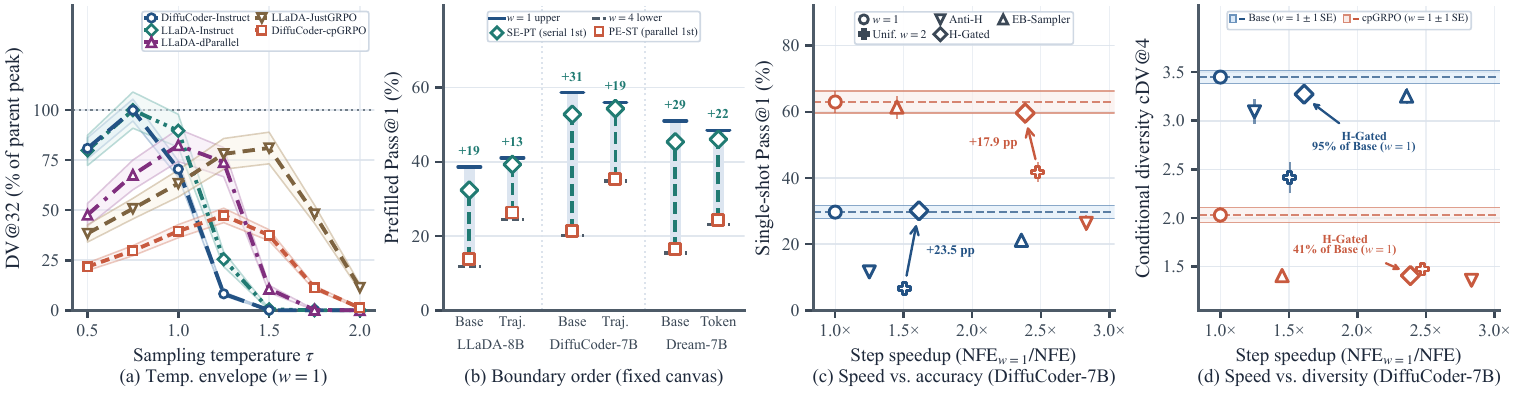}
  \caption{Temperature limits and boundary-aware scheduling on HumanEval+ ($\pm 1$ SE ribbons and error bars).
    Panels show (a) normalized temperature sweeps, (b) matched-NFE prefilled \texttt{SE-PT} and \texttt{PE-ST} between $w = 4$ and $w = 1$ bounds, and (c),~(d) online schedules against $w = 1$ LTR bands.}
  \label{fig:exp3_escape}
  \vspace{-1.0ex}
\end{figure*}

\begin{table*}[!t]
  \caption{Boundary-aware scheduling across six code checkpoints ($N = 32$, $\tau = 1.0$, \texttt{alpha\_ast}).
    Panel~(a) evaluates prefilled \texttt{SE-PT} and \texttt{PE-ST} ($S = P = 64$, $w = 4$) between $w = 4$ and $w = 1$, with $\Delta\text{P@}1 = \texttt{SE-PT} - \texttt{PE-ST}$ (pp) and $\text{Rec.} = (\texttt{SE-PT} - w{=}4) / (w{=}1 - w{=}4)$ (\%).
    Panel~(b) compares \texttt{H-Gated} ($\gamma^{\star}$ in nats) with uniform $w = 2$ and \texttt{Anti-H-Gated}.}
  \label{tab:exp3_escape}
  \centering
  \footnotesize
  \setlength{\tabcolsep}{1.05pt}
  \renewcommand{\arraystretch}{0.83}
  \begin{tabular*}{\textwidth}{@{\extracolsep{\fill}}lccccccccccccc@{}}
    \toprule
    \multicolumn{14}{@{}l}{\textit{(a) Signature-prefilled static boundary scheduling on HumanEval+ (fixed-canvas $w = 4$, \texttt{SE-PT}, \texttt{PE-ST}, and $w = 1$)}} \\
    \midrule
    & Canvas & $w\!=\!4$ & \multicolumn{4}{c}{\texttt{SE-PT}} & \multicolumn{4}{c}{\texttt{PE-ST}} & $w\!=\!1$ & & \\
    \cmidrule(lr){4-7} \cmidrule(lr){8-11}
    Checkpoint & NFE & P@$1$ & P@$1$ & P@$32$ & cDV@$4$ & Syn.\ (\%) & P@$1$ & P@$32$ & cDV@$4$ & Syn.\ (\%) & P@$1$ & $\Delta$P@$1$ & Rec.\ (\%) \\
    \midrule
    LLaDA-8B-Instruct & 112 & 0.119 & 0.324 & 0.585 & 2.11 & 21.1 & 0.139 & 0.567 & 2.38 & 52.9 & 0.387 & $+18.5$ & 76.5 \\
    LLaDA-JustGRPO-Code & 112 & 0.244 & 0.393 & 0.500 & 1.45 & 5.8 & 0.263 & 0.524 & 1.89 & 22.4 & 0.411 & $+13.0$ & 89.1 \\
    \addlinespace[0.3ex]
    DiffuCoder-7B-Instruct & 176 & 0.202 & 0.528 & 0.780 & 2.08 & 10.9 & 0.214 & 0.671 & 2.23 & 48.5 & 0.587 & $+31.4$ & 84.7 \\
    DiffuCoder-7B-cpGRPO & 176 & 0.349 & 0.543 & 0.652 & 1.21 & 3.4 & 0.353 & 0.598 & 1.36 & 22.5 & 0.560 & $+19.0$ & 92.1 \\
    \addlinespace[0.3ex]
    Dream-7B-Instruct & 112 & 0.154 & 0.454 & 0.762 & 2.19 & 13.3 & 0.165 & 0.634 & 2.26 & 59.1 & 0.511 & $+28.9$ & 84.1 \\
    Dream-dParallel & 112 & 0.232 & 0.461 & 0.707 & 1.63 & 8.3 & 0.244 & 0.622 & 1.79 & 37.9 & 0.485 & $+21.6$ & 90.4 \\
    \bottomrule
  \end{tabular*}

  \vspace{0.5ex}

  \begin{tabular*}{\textwidth}{@{\extracolsep{\fill}}lccccccccccccccc@{}}
    \toprule
    \multicolumn{16}{@{}l}{\textit{(b) Online entropy-gated switching (\texttt{H-Gated}) versus matched-NFE uniform $w = 2$ and \texttt{Anti-H-Gated}}} \\
    \midrule
    & \multicolumn{7}{c}{\textbf{HumanEval+} ($Q = 164$)} & \hspace{0.85em} & \multicolumn{7}{c}{\textbf{MBPP+} ($Q = 378$)} \\
    \cmidrule(lr){2-8} \cmidrule(l){10-16}
    & \multicolumn{4}{c}{\texttt{H-Gated}} & $w\!=\!2$ & Anti & & & \multicolumn{4}{c}{\texttt{H-Gated}} & $w\!=\!2$ & Anti & \\
    \cmidrule(lr){2-5} \cmidrule(lr){10-13}
    Checkpoint & P@$1$ & P@$32$ & cDV@$4$ & NFE & P@$1$ & P@$1$ & $\gamma^{\star}$ & & P@$1$ & P@$32$ & cDV@$4$ & NFE & P@$1$ & P@$1$ & $\gamma^{\star}$ \\
    \midrule
    LLaDA-8B-Instruct & 0.090 & 0.476 & 2.40 & 127.1 & 0.059 & 0.029 & 1.57 & & 0.010 & 0.188 & 1.56 & 107.9 & 0.086 & 0.093 & 8.72 \\
    LLaDA-JustGRPO-Code & 0.419 & 0.537 & 1.47 & 81.6 & 0.372 & 0.292 & $8.9\mathrm{e}{-5}$ & & 0.495 & 0.590 & 1.32 & 39.5 & 0.447 & 0.359 & $8.9\mathrm{e}{-4}$ \\
    \addlinespace[0.3ex]
    DiffuCoder-7B-Instruct & 0.301 & 0.829 & 3.27 & 148.1 & 0.066 & 0.116 & 0.15 & & 0.433 & 0.841 & 2.83 & 104.1 & 0.120 & 0.123 & 0.05 \\
    DiffuCoder-7B-cpGRPO & 0.596 & 0.750 & 1.41 & 45.5 & 0.418 & 0.263 & $6.7\mathrm{e}{-3}$ & & 0.658 & 0.743 & 1.33 & 29.3 & 0.528 & 0.339 & 0.05 \\
    \addlinespace[0.3ex]
    Dream-7B-Instruct & 0.001 & 0.037 & --- & 94.6 & 0.028 & 0.118 & 19.0 & & 0.003 & 0.082 & --- & 76.0 & 0.055 & 0.227 & 19.5 \\
    Dream-dParallel & 0.421 & 0.817 & 2.74 & 97.5 & 0.151 & 0.103 & 0.08 & & 0.354 & 0.780 & 2.20 & 62.3 & 0.244 & 0.239 & 1.04 \\
    \bottomrule
  \end{tabular*}
  \vspace{-1.0ex}
\end{table*}

For \textbf{RQ3}, Figure~\ref{fig:exp3_escape}(a) evaluates sequential diversity at $w = 1$ across the uniform grid $\tau \in \{0.50, 0.75, \ldots, 2.00\}$, normalized to each family's base peak $\DV@32$.
Both base parents peak at $\tau = 0.75$, while post-trained children shift their peaks rightward to $\tau \in \{1.00, 1.25, 1.50\}$ and cap strictly at $47.4\%$ of parent peak for DiffuCoder-cpGRPO and $81.1\%$--$82.4\%$ for LLaDA-JustGRPO and LLaDA-dParallel, before collapsing near zero at $\tau = 2.00$ under $85\%$--$100\%$ syntax errors.
Even without parallel collisions ($w = 1$), isotropic temperature rescaling ($L = 1$, Proposition~\ref{prop:escape}(i)) flattens deterministic syntax checks alongside pruned semantic branches, triggering syntax collapse before weight-erased modes can re-emerge (Appendix~\ref{app:exp2-exp3-supp}).

Testing explicit boundary scheduling at $C_{+} = 0$, Table~\ref{tab:exp3_escape}(a) and Figure~\ref{fig:exp3_escape}(b) place signature-prefilled \texttt{SE-PT} and \texttt{PE-ST} directly between matched fixed-canvas $w = 1$ and $w = 4$ bounds.
Every checkpoint obeys the strict monotonic order $w = 1 > \texttt{SE-PT} \gg \texttt{PE-ST} > w = 4$ in $\Pass@1$ and its reverse in syntax errors.
Spending $+48$ serial NFE upfront under \texttt{SE-PT} yields $2.29\times$--$2.91\times$ canvas speedup over $w = 1$, beats matched-NFE \texttt{PE-ST} by $+13.0$ to $+31.4$ percentage points ($p = 0.0006$), and recovers $76.5\%$--$92.1\%$ of the $w = 4$ to $w = 1$ gap, compared with only $2.3\%$--$11.3\%$ for \texttt{PE-ST}.
On both GRPO children, \texttt{SE-PT} lands within $1.7$--$1.8$ percentage points of serial $w = 1$ ($p \geq 0.074$), while on frozen bases it matches paired $w = 1$ $\cDV@4$ within $0.04$ and lifts $\Pass@32$ over \texttt{PE-ST} across all three families, reaching $+11.0$ and $+12.8$ percentage points on DiffuCoder-7B and Dream-7B ($p < 0.01$).
This sharp front-vs-back asymmetry directly reflects $(S_{\mathrm{br}}, S_{\mathrm{cl}})$ in Proposition~\ref{prop:escape}(ii).
Parallelizing early post-signature tokens under \texttt{PE-ST} injects spillover $b_{\mathrm{eff}} > 0$ into $S_{\mathrm{br}}$ and locks in irreversible cross-branch collisions, whereas serializing the prefix at $w = 1$ under \texttt{SE-PT} commits one coherent algorithmic skeleton at $b_{\mathrm{eff}} = 0$ so downstream closure $S_{\mathrm{cl}}$ parallelizes safely at $w = 4$.

Without signature prefilling, online \texttt{H-Gated} in Figure~\ref{fig:exp3_escape}(c),~(d) and Table~\ref{tab:exp3_escape}(b) calibrates a block-entropy threshold $\gamma^{\star}$ to match uniform $w = 2$ NFE under low-entropy-first unmasking, serializing blocks above $\gamma^{\star}$ at $w = 1$ and parallelizing blocks below $\gamma^{\star}$ at $w = 4$.
In Figure~\ref{fig:exp3_escape}(c), \texttt{H-Gated} recovers near-$w = 1$ parallel $\Pass@1$ on both DiffuCoder-7B checkpoints, gaining $+23.5$ percentage points over uniform $w = 2$ at $1.61\times$ speedup on frozen base and $+17.9$ percentage points at $2.39\times$ on cpGRPO.
In Figure~\ref{fig:exp3_escape}(d), frozen base preserves $95\%$ of its sequential $\cDV@4$ at $3.27$ under \texttt{H-Gated} and $94\%$ under $2.36\times$ EB-Sampler, while cpGRPO drops across all four accelerated schedules to $1.36$--$1.47$, falling to $41\%$ of base and well below its own $w = 1$ LTR baseline of $2.03$.
Inference-time scheduling cannot restore branches already pruned from RL weights.
Moreover, unmasking low-entropy slots first commits the confident body of RL's dominant solution early, locking out the few prefix alternatives that survive under LTR decoding.
Across all $9/12$ cells in Table~\ref{tab:exp3_escape}(b) where a modest threshold $\gamma^{\star} \leq 1.57$ nats cleanly separates $S_{\mathrm{br}}$ from $S_{\mathrm{cl}}$, \texttt{H-Gated} beats matched-NFE uniform $w = 2$ ($p \leq 0.025$) and \texttt{Anti-H-Gated} (Holm $p = 0.0012$), including $1.36\times$ speedup with $94\%$ $\cDV@4$ retention on DiffuCoder-7B MBPP+.
In the remaining three diffuse-base cells, high formatting entropy inside $S_{\mathrm{cl}}$ blurs this separation and forces NFE matching up to $\gamma^{\star} \geq 8.72$ nats, triggering $w = 4$ syntax collapse.
Bounding the threshold at $\gamma_{\mathrm{EB}} = 0.35$ or supplying an explicit prefix boundary via \texttt{SE-PT} immediately restores Dream-7B-Instruct validity, confirming $(S_{\mathrm{br}}, S_{\mathrm{cl}})$ scheduling once branching uncertainty is disentangled from surface entropy, with verbatim rollouts across all regimes in Appendix~\ref{app:case-studies}.

\section{Conclusion}
\label{sec:conclusion}

Through the capacity inequality \eqref{eq:thm2-linear}, this paper provides the first formal proof of the speed--accuracy--diversity trilemma in factorized diffusion language models.
Independent parallel sampling forces competing solutions to collide, explaining the cross-decoding reversal across post-training regimes.
Using our coverage metric $\cDV@m$ across ten checkpoints and controlled runs, we confirm that unregularized RL and entropy-penalized self-distillation raise single-shot $\Pass@1$ by pruning diversity.
Strong KL anchoring preserves sequential coverage at the cost of collisions, so evaluating dLLM post-training requires sequential large-budget sampling and coverage metrics alongside parallel $\Pass@1$.
To break this barrier without pruning, the bound \eqref{eq:thm2-linear} yields two fundamental criteria: architectural cross-token coordination, or establishing conditional independence before parallel unmasking.
To realize the latter on frozen bases, we propose training-free serial-early parallel-terminal (\texttt{SE-PT}) scheduling and online entropy-gated \texttt{H-Gated}, recovering parallel accuracy and base diversity at matched budgets.
Two directions remain open: adaptive semantic branch detectors robust to formatting uncertainty for dynamic \texttt{SE-PT} scheduling, and scalable architectures with cross-token coordination.

\section*{Acknowledgements}

This work was supported by Ant Group Research \mbox{Intern Program.}

\section*{Impact Statement}

This paper presents work whose goal is to advance the field of machine learning by clarifying the theoretical and empirical trade-offs governing parallel decoding and solution diversity in diffusion language models.
There are many potential societal consequences of our work, none of which we feel must be specifically highlighted here.

\bibliography{reference}
\bibliographystyle{icml2027}

%%%%%%%%%%%%%%%%%%%%%%%%%%%%%%%%%%%%%%%%%%%%%%%%%%%%%%%%%%%%%%%%%%%%%%%%%%%%%%%
%%%%%%%%%%%%%%%%%%%%%%%%%%%%%%%%%%%%%%%%%%%%%%%%%%%%%%%%%%%%%%%%%%%%%%%%%%%%%%%
% APPENDIX
%%%%%%%%%%%%%%%%%%%%%%%%%%%%%%%%%%%%%%%%%%%%%%%%%%%%%%%%%%%%%%%%%%%%%%%%%%%%%%%
%%%%%%%%%%%%%%%%%%%%%%%%%%%%%%%%%%%%%%%%%%%%%%%%%%%%%%%%%%%%%%%%%%%%%%%%%%%%%%%
\newpage
\appendix
\onecolumn
\numberwithin{equation}{section}
\numberwithin{proposition}{section}
\numberwithin{lemma}{section}
\numberwithin{corollary}{section}
\numberwithin{table}{section}
\renewcommand{\theHequation}{\thesection.\arabic{equation}}
\renewcommand{\theHproposition}{\thesection.\arabic{proposition}}
\renewcommand{\theHlemma}{\thesection.\arabic{lemma}}
\renewcommand{\theHcorollary}{\thesection.\arabic{corollary}}
\renewcommand{\theHtable}{\thesection.\arabic{table}}

\section{Summary of Notation}
\label{app:notation}

Table~\ref{tab:notation} collects all symbols used across the main text and proofs, grouped by section in order of appearance.
All logarithms are natural unless base $q$ is written explicitly.

{\small
\setlength{\tabcolsep}{6pt}
\renewcommand{\arraystretch}{1.16}
\begin{longtable}{@{}p{0.27\textwidth}p{0.70\textwidth}@{}}
  \caption{Summary of notation used across the main text and appendices.}
  \label{tab:notation} \\
  \toprule
  \textbf{Symbol} & \textbf{Description} \\
  \midrule
  \endfirsthead
  \multicolumn{2}{@{}l}{\textit{Table~\ref{tab:notation} (continued)}} \\
  \toprule
  \textbf{Symbol} & \textbf{Description} \\
  \midrule
  \endhead
  \midrule
  \multicolumn{2}{r@{}}{\textit{Continued on next page}} \\
  \endfoot
  \bottomrule
  \endlastfoot

  \multicolumn{2}{@{}l}{\textit{Tasks, Vocabulary, and Canonical Equivalence (Section~\ref{sec:prelim})}} \\*
  $\mathcal{V},\ q = |\mathcal{V}|$ & Finite token vocabulary and cardinality $q \geq 2$, identified with $\mathbb{F}_{q}$ for prime-power $q$ on linear codes \\
  $n,\ [n],\ A \sqcup B$ & Generation canvas length $n \in \mathbb{Z}_{+}$, slot index set $[n] \coloneqq \{1, \ldots, n\}$, and disjoint set union \\
  $Q,\ i,\ I$ & Benchmark problem count $Q \in \mathbb{Z}_{+}$, problem index $i \in \{1, \ldots, Q\}$, and uniform random task index $I \sim \Unif\{1, \ldots, Q\}$ \\
  $X_{i}$ (or $X$) $\in \mathcal{V}^{n}$ & Generated candidate token sequence, suppressing task subscript $i$ on a fixed problem \\
  $\mathcal{Y}_{i},\ \bot,\ g_{i}$ & Valid semantic equivalence classes, invalid output marker, and deterministic canonicalizer $g_{i} \colon \mathcal{V}^{n} \to \mathcal{Y}_{i} \cup \{\bot\}$ \\
  $E_{i}$ (or $E$) $\subseteq \mathcal{V}^{n}$ & Valid token-sequence preimage $E_{i} \coloneqq g^{-1}_{i}(\mathcal{Y}_{i}) = \{x \in \mathcal{V}^{n} : g_{i}(x) \neq \bot\}$ \\
  $\Delta(\mathcal{S}),\ \supp(\cdot),\ \ind\{\cdot\}$ & Probability simplex on finite set $\mathcal{S}$, support of a measure, and $\{0, 1\}$ indicator function \\
  \midrule

  \multicolumn{2}{@{}l}{\textit{Multi-Round Parallel Commitment and Coordination Ledger (Section~\ref{sec:prelim} and Appendix~\ref{app:contract-renyi})}} \\*
  $T,\ w,\ s$ & Decoding round budget $T$, per-round block width cap $w$ with $T w \geq n$, and round index $s \in \{1, \ldots, T\}$ \\
  $H_{s},\ \bar{x}(H_{s}),\ O_{s},\ U(H_{s})$ & Revealed trajectory history entering round $s$ with $H_{1} = \varnothing$, induced partial assignment on $O_{s} \coloneqq \dom(\bar{x}(H_{s}))$, and unrevealed slots $U(H_{s}) \coloneqq [n] \setminus O_{s}$ \\
  $I_{s}$ (or $I$), $\mathcal{I}(\bar{x}, t')$ & Unmasked slot block committed at round $s$ with $I_{s} \subseteq U(H_{s})$ and $|I_{s}| \leq w$ (or generic unmasked block $I \subseteq U(\bar{x})$), and feasible complete-schedule blocks with $t'$ rounds remaining \\
  $Z_{s},\ \ell_{s},\ L$ & Shared discrete round-$s$ latent coordination variable, per-round support cap $\ell_{s} \in \mathbb{Z}_{+}$, and total $T$-round latent state cap $L \coloneqq \prod_{s = 1}^{T} \ell_{s}$ \\
  $R_{s},\ R_{s, j},\ R$ & Conditionally factorized round-$s$ commitment kernel $R_{s}(X_{I_{s}} \mid H_{s}, Z_{s}) = \bigotimes_{j \in I_{s}} R_{s, j}(X_{j} \mid H_{s}, Z_{s})$, slot-$j$ marginal kernel, and induced sequence distribution on $\mathcal{V}^{n}$ \\
  $\mathcal{P}_{\mathrm{par}},\ \Phi,\ \Pi$ & Uncoordinated parallel policy class with $\ell_{s} \equiv 1$, $L = 1$, and $C_{+} = 0$, deterministic value-adaptive complete schedules $\phi \in \Phi$, and index-only reveal paths $\pi \in \Pi$ \\
  $p$ (or $p_{i}$), $P^{+}$ & Single-shot validity $p \coloneqq R(E)$ and valid conditional sequence distribution $P^{+}(\cdot) \coloneqq R(\cdot \mid X \in E)$ \\
  $H_{+}(X),\ \Delta$ & Valid conditional Shannon entropy $H(P^{+})$ and valid-set entropy deficit $\Delta \coloneqq \log |E| - H_{+}(X) \in [0, \log |E|]$ \\
  $I_{+}(X; Z_{s} \mid H_{s}),\ C_{+}$ & Valid conditional mutual information at round $s$ and cumulative cross-slot latent coordination capacity $C_{+} \coloneqq \sum_{s = 1}^{T} I_{+}(X; Z_{s} \mid H_{s}) \leq \log L$ \\
  $H(\cdot),\ H(P, Q),\ \KL(P \parallel Q)$ & Shannon entropy, cross-entropy, and Kullback--Leibler divergence \\
  $\mathcal{B}(Q),\ H_{\alpha},\ N_{\alpha}(P^{+})$ & Block total correlation $\sum_{j} H(Q_{j}) - H(Q)$, order-$\alpha$ R\'enyi entropy (with min-entropy $H_{\infty}$), and R\'enyi effective support $\exp(H_{\alpha}(P^{+}))$ \\
  \midrule

  \multicolumn{2}{@{}l}{\textit{Three-Tier Sample Coverage and Hypergeometric Rarefaction (Section~\ref{sec:setup-coverage} and Appendix~\ref{app:prop1})}} \\*
  $k,\ m,\ X^{(1)}_{i}, \ldots, X^{(k)}_{i}$ & Total i.i.d.\ sampling budget $k \geq 1$, target valid-hit budget $1 \leq m \leq k$, and candidate draws on problem $i$ \\
  $c_{y},\ M_{i},\ D_{i, k}$ & Sample count in class $y \in \mathcal{Y}_{i}$, valid hit count $M_{i} \coloneqq \sum_{y \in \mathcal{Y}_{i}} c_{y} \sim \Bin(k, p_{i})$, and distinct valid class count $D_{i, k} \coloneqq \sum_{y \in \mathcal{Y}_{i}} \ind\{c_{y} \geq 1\}$ \\
  $r_{i, y},\ u_{i, y}$ & Unconditional class hit probability $\Pr(g_{i}(X_{i}) = y)$ and valid conditional class law $u_{i, y} \coloneqq r_{i, y} / p_{i}$ for $p_{i} > 0$ \\
  $\Pass_{i}@k,\ \Pass@k$ & Per-problem and benchmark-averaged task coverage $\Pr(D_{i, k} \geq 1)$ and $\mathbb{E}_{I}[\Pass_{I}@k]$ \\
  $\DV_{i}@k,\ \DV@k$ & Per-problem and benchmark-averaged unconditional solution coverage $\mathbb{E}[D_{i, k}]$ and $\mathbb{E}_{I}[\DV_{I}@k]$ \\
  $\cDV_{i}@m,\ \hat{D}_{i, m}$ & Validity-conditioned solution coverage at $m$ valid hits and Rao--Blackwellized unbiased hypergeometric rarefaction estimator for $M_{i} \geq m$ \\
  $K,\ C_{2, i}$ (or $C_{2}$), $\hat{C}_{2}$ & Equivalence-class count $K \coloneqq |\mathcal{Y}|$, valid conditional pairwise class collision rate $\sum_{y \in \mathcal{Y}_{i}} u^{2}_{i, y}$, and its unbiased U-statistic estimator \\
  \midrule

  \multicolumn{2}{@{}l}{\textit{Coupled Cores, Multi-Round Capacity, and Cross-Decoding Reversal (Sections~\ref{sec:capacity}--\ref{sec:reversal} and Appendices~\ref{app:thm1}--\ref{app:thm2})}} \\*
  $E(H_{s}),\ \pr_{S},\ E_{I_{s}},\ F(\bar{x}, I)$ & History-compatible valid sequences $E(H_{s}) \subseteq E$, projection onto slot set $S$, and extendable block projection $E_{I_{s}} \coloneqq \pr_{I_{s}}(E(H_{s}))$, written $F(\bar{x}, I)$ at partial assignment $\bar{x}$ \\
  $J,\ \kappa,\ d_{\min}(E_{J})$ & Coupled sub-block $J \subseteq I_{s}$ of size $\kappa = |J| \geq 2$ and minimum Hamming distance $d_{\min}(E_{J}) \geq 2$ \\
  $1 - \delta,\ \Phi_{\kappa}(\delta),\ \rho$ & Step block-validity floor with $\delta \in [0, \frac{1}{2})$, sharp non-modal core mass envelope $\Phi_{\kappa}(\delta)$, and full-distance root of $(1 - \rho)^{\kappa} + \rho^{\kappa} = 1 - \delta$ \\
  $\Gamma_{\phi}(\varnothing, T),\ \Gamma_{0},\ \Rect(\cdot)$ & Schedule-specific and optimal uncoordinated zero-error support capacities with $\Gamma_{0} \coloneqq \max_{\phi \in \Phi} \Gamma_{\phi}(\varnothing, T)$, and maximum contained combinatorial rectangle cardinality \\
  $G_{\lambda}(\varnothing, T),\ F_{\alpha}(\bar{x}, t')$ & Bellman Fenchel variational value at dual multiplier $\lambda \geq 0$ and order-$\alpha$ R\'enyi dynamic-programming power sum \\
  $[n, r]_{q},\ \mathbb{F}_{q},\ \rk,\ \rk_{\mid O_{s}}$ & Dimension-$r$ linear code in $\mathbb{F}^{n}_{q}$ with $r$ branching degrees of freedom and $n - r$ parity checks, projection rank, and contracted rank given $O_{s}$ \\
  $I^{0}_{s},\ I^{\mathrm{f}}_{s},\ J_{s},\ f_{s},\ d_{s},\ \check{b}_{s}$ & Contracted matroid partition of $I_{s}$ into frozen loops, free coloops of size $f_{s}$, and coupled core of rank $d_{s}$, with dual closure degree $\check{b}_{s}$ \\
  $d_{\mathrm{eff}},\ b_{\mathrm{eff}}$ & Effective branching degrees of freedom lost under $(T, w)$ with $\Gamma_{0} = q^{r - d_{\mathrm{eff}}}$, and effective parallel check tightness \\
  $t,\ d,\ b,\ \alpha_{\star}$ & Isotropic $[n, r]_{q}$ MDS minimum branching step count $t \coloneqq \lceil r / w \rceil$, residual branching tokens $d \coloneqq r - (t - 1) w$ at step $t$, check overflow $b \coloneqq [n - r - (T - t) w]_{+}$ into step $t$, and critical R\'enyi order $\alpha_{\star} \coloneqq d / (d + b)$ \\
  $M_{\mathrm{pre}},\ S_{\eta}(P^{+})$ & Maximum valid prefix count at a unique coupled closure cut (with $M_{\mathrm{pre}} = q^{r - d}$ on MDS codes when $b \geq 1$), and minimal $\eta$-mass valid support cardinality \\
  $R^{(0)},\ R^{(1)},\ p^{(\ell)}_{i}(w)$ & Base parent ($\ell = 0$) and post-trained child ($\ell = 1$) checkpoints in $\mathcal{P}_{\mathrm{par}}$, and task-$i$ validity at reveal width $w$ under $T = \lceil n / w \rceil$ (tight-parallel $w > 1$ vs.\ slow $w = 1$) \\
  $\Delta^{(0)}_{i},\ \bar{p}^{(0)}_{i},\ \mathcal{L}_{0},\ \mathcal{G}_{0}$ & Parent width-$w$ entropy deficit and tight-parallel validity cap on problem $i$, slow-decoding completely regressed task set, and slow-decoding newly unlocked task set \\
  \midrule

  \multicolumn{2}{@{}l}{\textit{Post-Training Dynamics, Escapes, and Empirical Protocol (Sections~\ref{sec:dynamics}--\ref{sec:experiments} and Appendices~\ref{app:thm3}--\ref{app:prop3})}} \\*
  $R^{(0)},\ p^{(0)},\ \pi_{\theta},\ p_{\theta},\ u_{x},\ C^{\mathrm{seq}}_{2}$ & Full-support base reference policy $R^{(0)} \in \mathcal{P}_{\mathrm{par}}$ with $p^{(0)} = R^{(0)}(E)$, sequence softmax surrogate $\pi_{\theta}(x) \propto e^{\theta_{x}}$, validity $p_{\theta} = \pi_{\theta}(E)$, conditional weights $u_{x}$, and sequence collision index $\sum_{x \in E} u^{2}_{x}$ \\
  $G,\ \gamma,\ r_{j},\ v_{0},\ \hat{A}_{j}$ & Rollout batch or group size $G$, local policy-gradient step size $\gamma > 0$ (with continuous flow time $t \geq 0$ in Proposition~\ref{prop:app-pg-drift}), binary reward $r_{j} \in \{0, 1\}$, prompt-level critic baseline $v_{0} < 1$, and rollout advantage $\hat{A}_{j}$ \\
  $J,\ F,\ \nu,\ \nu^{(0)},\ P_{\mathrm{t}},\ \mathcal{M}_{\mathrm{t}}$ & Local coupled slot set $J$ ($|J| \geq 2$), coupled block $F \subseteq \mathcal{V}^{J}$ with $|F| \geq 2$ and $d_{\min}(F) \geq 2$, product student $\nu = \bigotimes_{j \in J} \nu_{j}$, product reference $\nu^{(0)}$, multimodal teacher $P_{\mathrm{t}}$ supported on $F$, and coordinatewise marginal-mode set $\prod_{j \in J} \arg\max_{v \in \mathcal{V}} P_{\mathrm{t}, j}(v)$ \\
  $\beta_{\mathrm{KL}},\ \beta_{H},\ J_{\beta},\ J_{\beta, F},\ \mathcal{L}_{\mathrm{tok}}$ & Trajectory-wise anti-collapse KL anchoring weight, token-wise pro-collapse entropy penalty weight, sequence and coupled-block KL-regularized RL objectives, and additive token-wise self-distillation loss \\
  $S_{\mathrm{br}},\ S_{\mathrm{cl}},\ r_{\mathrm{br}}$ & Disjoint branching-closure slot partition $(S_{\mathrm{br}}, S_{\mathrm{cl}})$ of $\{1, \ldots, n\}$ into coupled branching slots of size $r_{\mathrm{br}} = |S_{\mathrm{br}}| \geq 2$ and deterministic closure slots $S_{\mathrm{cl}} \neq \varnothing$ \\
  $N,\ \tau,\ \gamma_{\mathrm{EB}},\ \gamma^{\star},\ H_{0}$ & Empirical rollout pool size ($N \in \{32, 128\}$), sampling temperature $\tau > 0$, EB-Sampler and \texttt{H-Gated} entropy thresholds in nats (calibrated $\gamma^{\star}_{\mathrm{EB}}$ and $\gamma^{\star}$, with post-training step $t$ in Section~\ref{sec:exp-dynamics}), and mean round-$1$ slotwise entropy (nats) over the first $16$ masked positions \\
\end{longtable}
}

\section{Proof of Proposition~\ref{prop:three-tier} and Distribution-Free Collision Envelopes}
\label{app:prop1}

\subsection{Proof of Proposition~\ref{prop:three-tier}}
\label{app:prop1-proof}

This subsection establishes the three-tier coverage identities and unbiased hypergeometric rarefaction estimator of Proposition~\ref{prop:three-tier} by conditioning on the multinomial class multiplicity vector.

\begin{proof}[Proof of Proposition~\ref{prop:three-tier}]
  Fix a problem index $i \in \{1, \ldots, Q\}$ with deterministic canonicalizer $g_{i} \colon \mathcal{V}^{n} \to \mathcal{Y}_{i} \cup \{\bot\}$ and valid preimage set $E_{i} = g^{-1}_{i}(\mathcal{Y}_{i})$ from Section~\ref{sec:prelim}, satisfying $g_{i}(x) = \bot \iff x \notin E_{i}$.
  Recall the class hit probability, single-shot validity, and valid conditional distribution
  \begin{equation}
    r_{i, y} \coloneqq \Pr\bigl( g_{i}(X_{i}) = y \bigr),
    \qquad
    p_{i} \coloneqq \sum_{y \in \mathcal{Y}_{i}} r_{i, y},
    \qquad
    u_{i, y} \coloneqq \frac{r_{i, y}}{p_{i}},
    \label{eq:problem-probs}
  \end{equation}
  where $u_{i, y}$ is defined for $p_{i} > 0$ (when $p_{i} = 0$, every $r_{i, y} = 0$, $\Pass_{i}@k = \DV_{i}@k = 0$, and $u_{i}$ is undefined).

  Across $k \geq 1$ i.i.d.\ draws, the event $\{D_{i, k} \geq 1\}$ coincides with $\{M_{i} \geq 1\}$, which yields
  \begin{equation}
    \Pass_{i}@k
    = \Pr(D_{i, k} \geq 1)
    = \mathbb{E}\left[ \min\{D_{i, k}, 1\} \right]
    = 1 - (1 - p_{i})^{k}.
    \label{eq:app-prop1-passi}
  \end{equation}

  Taking expectation of \eqref{eq:app-prop1-passi} over $I \sim \Unif\{1, \ldots, Q\}$ gives $1 - \Pass@k = \mathbb{E}_{I}[(1 - p_{I})^{k}]$, and taking expectation of the sample-wise identity $D_{i, k} - \min\{D_{i, k}, 1\} = (D_{i, k} - 1)_{+}$ establishes $\DV_{i}@k - \Pass_{i}@k = \mathbb{E}[(D_{i, k} - 1)_{+}]$.
  Because each class $y \in \mathcal{Y}_{i}$ appears at least once in $k$ independent draws with probability $1 - (1 - r_{i, y})^{k}$, linearity of expectation gives $\DV_{i}@k = \sum_{y \in \mathcal{Y}_{i}} [1 - (1 - r_{i, y})^{k}]$.
  When $p_{i} > 0$, conditioning on the valid count $M_{i} = m$ makes the $m$ retained valid equivalence classes i.i.d.\ draws from $u_{i, y} = r_{i, y} / p_{i}$, so
  \begin{equation}
    \mathbb{E}\left[ D_{i, k} \mid M_{i} = m \right]
    = \sum_{y \in \mathcal{Y}_{i}} \left[ 1 - (1 - u_{i, y})^{m} \right]
    = \cDV_{i}@m.
    \label{eq:app-prop1-cond-m}
  \end{equation}

  Applying the law of total expectation with $M_{i} \sim \Bin(k, p_{i})$ proves the mixture identity in \eqref{eq:prop1-rare-unbiased}.

  Next, assume $p_{i} > 0$ and $1 \leq m \leq k$, so $\Pr(M_{i} \geq m) > 0$.
  Condition on any fixed total hit count $M_{i} = M \geq m$, and let $Y^{(1)}, \ldots, Y^{(M)} \stackrel{\mathrm{i.i.d.}}{\sim} u_{i}$ denote the valid canonical classes ordered by arrival.
  Draw an independent uniform $m$-subset $S \subseteq \{1, \ldots, M\}$ without replacement, so the marginal joint law of $(Y^{(j)})_{j \in S}$ equals $u^{\otimes m}_{i}$ and its distinct-class count $D_{S}$ satisfies $\mathbb{E}[D_{S} \mid M_{i} = M] = \cDV_{i}@m$.
  Given the multinomial count vector $c = (c_{y})_{y \in \mathcal{Y}_{i}}$ ($\sum_{y} c_{y} = M$), a uniformly chosen $m$-subset misses class $y$ in exactly $\binom{M - c_{y}}{m}$ out of $\binom{M}{m}$ draws, so Rao--Blackwellization over $S$ gives
  \begin{equation}
    \mathbb{E}\left[ D_{S} \mid M_{i} = M,\ c \right]
    = \sum_{y \in \mathcal{Y}_{i}} \left[ 1 - \frac{\binom{M - c_{y}}{m}}{\binom{M}{m}} \right]
    = \hat{D}_{i, m}.
    \label{eq:app-prop1-rb}
  \end{equation}

  By the tower property, $\mathbb{E}[\hat{D}_{i, m} \mid M_{i} = M] = \mathbb{E}[D_{S} \mid M_{i} = M] = \cDV_{i}@m$ for every $M \geq m$ (with conditional variance no larger than the naive prefix estimator $D_{\{1, \ldots, m\}}$).
  Averaging \eqref{eq:app-prop1-rb} over $M_{i}$ restricted to $\{M_{i} \geq m\}$ establishes the second identity in \eqref{eq:prop1-rare-unbiased}.
\end{proof}

\subsection{Distribution-Free Two-Sided Collision Coverage Envelopes}
\label{app:prop-c2}

We next derive distribution-free two-sided coverage envelopes in terms of the pairwise collision rate $C_{2}$, requiring no algebraic structure on the valid set.

\begin{proposition}[Distribution-Free Two-Sided $C_{2}$ Coverage Envelopes]
  \label{prop:app-c2-envelope}
  Without assuming any code or algebraic structure, consider a problem with valid equivalence-class count $K$, valid conditional law $u$, single-shot validity $p \in (0, 1]$, and pairwise collision rate $C_{2} \in [1 / K, 1]$ defined by
  \begin{equation*}
    K
    \coloneqq |\mathcal{Y}| \geq 1,
    \qquad
    u_{y}
    \coloneqq \Pr\bigl( g(X) = y \mid X \in E \bigr),
    \qquad
    C_{2}
    \coloneqq \sum_{y \in \mathcal{Y}} u^{2}_{y}.
  \end{equation*}
  Then for every sampling budget $k \geq 1$, normalized unconditional coverage satisfies
  \begin{equation}
    \frac{1}{C_{2} K} \left[ 1 - (1 - p C_{2})^{k} \right]
    \leq \frac{\DV@k}{K}
    \leq 1 - \left( 1 - \frac{p}{K} \right)^{k}.
    \label{eq:app-c2-envelope}
  \end{equation}

  Both bounds coincide when $u$ is uniform over all $K$ classes ($C_{2} = 1 / K$), $K = 1$, or $k = 1$, while the lower bound is exact whenever $u$ is uniform over any $S \in \{1, \ldots, K\}$ modes ($C_{2} = 1 / S$) or $k = 2$.
  Empirically, for total valid count $M \coloneqq \sum_{y \in \mathcal{Y}} c_{y} \geq 2$, $C_{2}$ is estimated without bias by the U-statistic
  \begin{equation*}
    \hat{C}_{2}
    \coloneqq \frac{\sum_{y \in \mathcal{Y}} c_{y} (c_{y} - 1)}{M (M - 1)}.
  \end{equation*}
\end{proposition}

\begin{proof}
  Applying Jensen's inequality to the concave map $x \mapsto 1 - (1 - p x)^{k}$ evaluated at the average $\frac{1}{K} \sum_{y \in \mathcal{Y}} u_{y} = \frac{1}{K}$ directly yields the upper bound in \eqref{eq:app-c2-envelope}.
  For the lower bound, define on $[0, 1]$ the continuous convex function
  \begin{equation}
    \phi_{p, k}(x)
    \coloneqq p \sum_{j = 0}^{k - 1} (1 - p x)^{j},
    \label{eq:app-phi-pn}
  \end{equation}
  which satisfies $\phi_{p, k}(x) = \frac{1 - (1 - p x)^{k}}{x}$ for $x > 0$ and $\phi_{p, k}(0) = k p$, and is convex as a non-negative sum of convex terms $(1 - p x)^{j}$.
  Applying Jensen's inequality under weights $u_{y}$ over $\supp(u) \coloneqq \{y \in \mathcal{Y} : u_{y} > 0\}$ gives
  \begin{equation}
    \DV@k
    = \sum_{y \in \supp(u)} u_{y} \, \phi_{p, k}(u_{y})
    = \mathbb{E}_{Y \sim u}\left[ \phi_{p, k}(u_{Y}) \right]
    \geq \phi_{p, k}\left( \mathbb{E}_{Y \sim u}\left[ u_{Y} \right] \right)
    = \frac{1 - (1 - p C_{2})^{k}}{C_{2}}.
    \label{eq:app-c2-jensen}
  \end{equation}

  Dividing both sides by $K$ establishes \eqref{eq:app-c2-envelope}.
  When $u$ is uniform on $S$ modes, $u_{Y} \equiv 1 / S$ is constant, whereas when $k = 2$, $\phi_{p, 2}(x) = p (2 - p x)$ is affine.
  In both cases Jensen's inequality in \eqref{eq:app-c2-jensen} holds with equality.
\end{proof}

\section{Proof of Theorem~\ref{thm:single-step} and Full-Distance Refinement}
\label{app:thm1}

\subsection{Proof of Theorem~\ref{thm:single-step}}
\label{app:thm1-proof}

We prove the single-step mode lock-in theorem in three steps: coordinate-wise strict majority via one-dimensional fibers, induction across disjoint coordinate slices, and even-parity sharpness via log-convexity.

\begin{proof}[Proof of Theorem~\ref{thm:single-step}]
  Adopt the convention $d_{\min} \coloneqq +\infty$ on singletons.
  From $R_{s}(E_{I_{s}} \mid H_{s}) \geq 1 - \delta > \frac{1}{2}$, the projection $E_{J} = \pr_{J}(E(H_{s}))$ is non-empty, and by hypothesis $|J| = \kappa \geq 2$ and $d_{\min}(E_{J}) \geq 2$.

  We first show that each coordinate $j \in J$ admits a unique strict majority.
  Because $E_{I_{s}} \subseteq \pr^{-1}_{J}(E_{J})$ on $I_{s}$, the core projection satisfies $R_{s, J}(E_{J} \mid H_{s}) \geq R_{s}(E_{I_{s}} \mid H_{s}) \geq 1 - \delta > \frac{1}{2}$.
  Fix any slot $j \in J$ and write $x_{-j} \in \mathcal{V}^{J \setminus \{j\}}$ for the remaining core assignments.
  By $d_{\min}(E_{J}) \geq 2$, each one-dimensional fiber $\{v \in \mathcal{V} : (v, x_{-j}) \in E_{J}\}$ contains at most one token.
  Letting $a_{j} \coloneqq \max_{v \in \mathcal{V}} R_{s, j}(\{v\} \mid H_{s})$ denote the largest marginal atom at $j$, expanding the product measure gives
  \begin{equation}
    \begin{aligned}
      R_{s, J}(E_{J} \mid H_{s})
      &= \sum_{x_{-j} \in \mathcal{V}^{J \setminus \{j\}}} \left( \prod_{\ell \in J \setminus \{j\}} R_{s, \ell}(\{x_{\ell}\} \mid H_{s}) \right) \sum_{v : (v, x_{-j}) \in E_{J}} R_{s, j}(\{v\} \mid H_{s}) \\
      &\leq \sum_{x_{-j} \in \mathcal{V}^{J \setminus \{j\}}} \left( \prod_{\ell \in J \setminus \{j\}} R_{s, \ell}(\{x_{\ell}\} \mid H_{s}) \right) a_{j}
      = a_{j}.
    \end{aligned}
    \label{eq:app-thm1-step1}
  \end{equation}

  Consequently $a_{j} \geq 1 - \delta > \frac{1}{2}$, so the maximizing token $x^{\star}_{j}$ is unique at every $j \in J$.

  Next, index $J = \{1, \ldots, \kappa\}$, and define the strict-majority biases and cumulative products
  \begin{equation}
    u_{j} \coloneqq 2 a_{j} - 1 \in (0, 1],
    \qquad
    \pi_{k} \coloneqq \prod_{j = 1}^{k} u_{j} > 0
    \qquad
    (1 \leq k \leq \kappa).
    \label{eq:app-thm1-u-pi}
  \end{equation}

  We prove by induction on $k \in \{1, \ldots, \kappa\}$ that every subset $A \subseteq \mathcal{V}^{k}$ whose one-dimensional coordinate fibers have cardinality at most $1$ satisfies two bounds: $R_{s, 1 : k}(A \mid H_{s}) \leq \frac{1 - \pi_{k}}{2} < \frac{1}{2}$ whenever $x^{\star}_{1 : k} \notin A$, and $R_{s, 1 : k}(A \mid H_{s}) \leq \frac{1 + \pi_{k}}{2}$ in general.
  The base case $k = 1$ has $|A| \leq 1$, which satisfies both claims directly.
  For the inductive step from $k - 1$ to $k$, partition $A$ across the $k$-th coordinate via slices $A_{v} \coloneqq \{y \in \mathcal{V}^{k - 1} : (y, v) \in A\}$ ($v \in \mathcal{V}$).
  Each $A_{v}$ inherits unit-bounded one-dimensional fibers in $\mathcal{V}^{k - 1}$, while unit-boundedness along coordinate $k$ ensures that $\{A_{v}\}_{v \in \mathcal{V}}$ are pairwise disjoint, so $\alpha_{v} \coloneqq R_{s, 1 : k - 1}(A_{v} \mid H_{s})$ obeys $\sum_{v \in \mathcal{V}} \alpha_{v} \leq 1$.
  Since $R_{s, k}(\{v\} \mid H_{s}) \leq 1 - a_{k}$ whenever $v \neq x^{\star}_{k}$, decomposing along coordinate $k$ gives
  \begin{equation}
    R_{s, 1 : k}(A \mid H_{s})
    = a_{k} \alpha_{x^{\star}_{k}} + \sum_{v \neq x^{\star}_{k}} R_{s, k}(\{v\} \mid H_{s}) \alpha_{v}
    \leq a_{k} \alpha_{x^{\star}_{k}} + (1 - a_{k}) \left( 1 - \alpha_{x^{\star}_{k}} \right)
    = (1 - a_{k}) + u_{k} \alpha_{x^{\star}_{k}}.
    \label{eq:app-thm1-induct}
  \end{equation}

  Because $u_{k} > 0$, if $x^{\star}_{1 : k} \notin A$ then $x^{\star}_{1 : k - 1} \notin A_{x^{\star}_{k}}$, so inserting $\alpha_{x^{\star}_{k}} \leq \frac{1 - \pi_{k - 1}}{2}$ into \eqref{eq:app-thm1-induct} yields $\frac{1 - \pi_{k}}{2}$, whereas inserting $\alpha_{x^{\star}_{k}} \leq \frac{1 + \pi_{k - 1}}{2}$ in general yields $\frac{1 + \pi_{k}}{2}$.
  Setting $k = \kappa$ and $A = E_{J}$, the hypothesis $R_{s, J}(E_{J} \mid H_{s}) \geq 1 - \delta > \frac{1}{2}$ rules out $x^{\star}_{J} \notin E_{J}$, proving $x^{\star}_{J} \in E_{J}$ together with $\pi_{\kappa} \geq 2 R_{s, J}(E_{J} \mid H_{s}) - 1 \geq 1 - 2 \delta > 0$.

  Finally, to prove the non-modal bound in \eqref{eq:thm1-phi}, apply Jensen's inequality to the strictly convex map $z \mapsto \log(1 + e^{z})$ at $z_{j} = \log u_{j}$:
  \begin{equation}
    \prod_{j = 1}^{\kappa} a_{j}
    = \prod_{j = 1}^{\kappa} \frac{1 + u_{j}}{2}
    \geq \left( \frac{1 + \pi^{1 / \kappa}_{\kappa}}{2} \right)^{\kappa}.
    \label{eq:app-thm1-jensen-prod}
  \end{equation}

  Subtracting \eqref{eq:app-thm1-jensen-prod} from $R_{s, J}(E_{J} \mid H_{s}) \leq \frac{1 + \pi_{\kappa}}{2}$ yields
  \begin{equation}
    R_{s, J}\left( E_{J} \setminus \{ x^{\star}_{J} \} \mid H_{s} \right)
    = R_{s, J}(E_{J} \mid H_{s}) - \prod_{j = 1}^{\kappa} a_{j}
    \leq \frac{1 + \pi_{\kappa}}{2} - \left( \frac{1 + \pi^{1 / \kappa}_{\kappa}}{2} \right)^{\kappa}
    \eqqcolon \psi_{\kappa}(\pi_{\kappa}).
    \label{eq:app-thm1-psi}
  \end{equation}

  Differentiating \eqref{eq:app-thm1-psi} for $z \in (0, 1)$ gives
  \begin{equation}
    \psi'_{\kappa}(z)
    = \frac{1}{2} \left[ 1 - \left( \frac{1 + z^{-1 / \kappa}}{2} \right)^{\kappa - 1} \right]
    < 0,
    \label{eq:app-thm1-psi-deriv}
  \end{equation}
  because $z^{-1 / \kappa} > 1$ and $\kappa \geq 2$, so $\psi_{\kappa}$ attains its unique maximum at $z = 1 - 2 \delta$, where $\psi_{\kappa}(1 - 2 \delta) = \Phi_{\kappa}(\delta)$.
  At $\delta = 0$, $\Phi_{\kappa}(0) = 0$ forces $R_{s, J}(\cdot \mid H_{s}) = \delta_{x^{\star}_{J}}$.
  For $\delta \in (0, \frac{1}{2})$ and $u \coloneqq 1 - 2 \delta \in (0, 1)$, strict monotonicity of the generalized power mean $t \mapsto \left( \frac{1 + u^{t}}{2} \right)^{1 / t}$ for $t > 0$ implies that $\Phi_{\kappa}(\delta)$ increases strictly in $\kappa \geq 2$ and converges upward to
  \begin{equation}
    \lim_{\kappa \to \infty} \Phi_{\kappa}(\delta)
    = (1 - \delta) - \sqrt{1 - 2 \delta}
    = \frac{\delta^{2}}{(1 - \delta) + \sqrt{1 - 2 \delta}}
    \leq \frac{\delta^{2}}{1 - \delta}.
    \label{eq:app-thm1-limit}
  \end{equation}

  On the $\kappa$-bit binary even-parity code $\{x \in \{0, 1\}^{\kappa} : \sum_{j = 1}^{\kappa} x_{j} \equiv 0 \pmod{2}\}$, taking i.i.d.\ marginals $R_{s, j}(\{0\} \mid H_{s}) = \frac{1 + (1 - 2 \delta)^{1 / \kappa}}{2}$ yields $R_{s, J}(E_{J} \mid H_{s}) = 1 - \delta$ and achieves equality in \eqref{eq:thm1-phi} pointwise.
\end{proof}

\subsection{Strengthened Bound under Full Hamming Distance}
\label{app:thm1-full-dist}

We state and prove the exponential sharpening of Theorem~\ref{thm:single-step} when every non-modal core completion differs from the mode on all $\kappa$ coupled positions simultaneously.

\begin{proposition}[Strengthened Lock-In under Full Hamming Coupling]
  \label{prop:app-full-dist}
  Under the hypotheses of Theorem~\ref{thm:single-step}, suppose further that $d_{\min}(E_{J}) = \kappa$, and let $\rho \in [0, \frac{1}{2})$ denote the unique root of
  \begin{equation*}
    h(\rho)
    \coloneqq (1 - \rho)^{\kappa} + \rho^{\kappa}
    = 1 - \delta.
  \end{equation*}
  Then the non-modal core mass obeys
  \begin{equation}
    R_{s, J}\left( E_{J} \setminus \{ x^{\star}_{J} \} \mid H_{s} \right)
    \leq \rho^{\kappa}
    \leq \min\left\{ \Phi_{\kappa}(\delta),\ \delta^{\kappa} \right\},
    \label{eq:app-thm1-rho}
  \end{equation}
  with equality attained on the binary repetition code $\{0^{\kappa}, 1^{\kappa}\}$ under marginals $R_{s, j}(\{0\} \mid H_{s}) = 1 - \rho$.
\end{proposition}

\begin{proof}
  By $d_{\min}(E_{J}) = \kappa$, every $x_{J} \in E_{J} \setminus \{x^{\star}_{J}\}$ differs from $x^{\star}_{J}$ in all $\kappa$ coordinates simultaneously.
  Define the coordinate error masses and their geometric mean:
  \begin{equation*}
    e_{j}
    \coloneqq 1 - a_{j} \in [0, \delta],
    \qquad
    e
    \coloneqq \left( \prod_{j = 1}^{\kappa} e_{j} \right)^{1 / \kappa}.
  \end{equation*}
  Disjointness along any single coordinate gives
  \begin{equation}
    R_{s, J}\left( E_{J} \setminus \{ x^{\star}_{J} \} \mid H_{s} \right)
    \leq \prod_{j = 1}^{\kappa} e_{j}
    = e^{\kappa}
    \leq \delta^{\kappa}.
    \label{eq:app-thm1-full-mass}
  \end{equation}

  If any $e_{j} = 0$, then $e = 0 \leq \rho$ and \eqref{eq:app-thm1-rho} follows immediately from \eqref{eq:app-thm1-full-mass}.
  Otherwise $e_{j} \in (0, \delta]$ for all $j$, so applying strict concavity of $t \mapsto \log(1 - e^{t})$ at $t_{j} = \log e_{j}$ together with Theorem~\ref{thm:single-step} gives
  \begin{equation}
    1 - \delta
    \leq \prod_{j = 1}^{\kappa} (1 - e_{j}) + e^{\kappa}
    \leq (1 - e)^{\kappa} + e^{\kappa}
    = h(e).
    \label{eq:app-thm1-he}
  \end{equation}

  Because $h$ is strictly decreasing on $[0, \frac{1}{2})$, \eqref{eq:app-thm1-he} implies $e \leq \rho$, which combined with \eqref{eq:app-thm1-full-mass} and the binary repetition code realization establishes \eqref{eq:app-thm1-rho}.
\end{proof}

\section{Complete Schedule Lemma and Proofs of Theorem~\ref{thm:capacity} and Corollary~\ref{cor:reversal}}
\label{app:thm2}

\subsection{Complete Policy Contract, R\'enyi Dynamic Program, and Canonical Reduction}
\label{app:contract-renyi}

We first formalize the measure-theoretic policy contract, the multi-round KL and entropy ledger, and the Bellman R\'enyi dynamic program that govern arbitrary constraint sets and canonicalizers.

Fix positive integers $n, T, w$ with $T w \geq n$ and a non-empty valid set $E \subseteq \mathcal{V}^{n}$.
Entering round $s \in \{1, \ldots, T\}$, the history $H_{s} = (Z_{1}, I_{1}, X_{I_{1}}, \ldots, Z_{s - 1}, I_{s - 1}, X_{I_{s - 1}})$ ($H_{1} = \varnothing$) induces a partial sequence assignment $\bar{x}(H_{s})$ on revealed slots, leaving $U(H_{s}) \coloneqq \{1, \ldots, n\} \setminus \dom(\bar{x}(H_{s}))$ unrevealed.
When $U(H_{s}) = \varnothing$, the policy executes a deterministic no-op ($Z_{s} = \bot$, $I_{s} = \varnothing$, $X_{I_{s}} = \varnothing$).
When $U(H_{s}) \neq \varnothing$, it samples $Z_{s} \sim R(\cdot \mid H_{s})$ with $|\supp R(Z_{s} \mid H_{s})| \leq \ell_{s} \in \mathbb{Z}_{+}$ on every positive-probability history ($L \coloneqq \prod_{s = 1}^{T} \ell_{s}$), deterministically picks $I_{s} = \phi_{s}(H_{s}, Z_{s}) \subseteq U(H_{s})$ obeying completeness,
\begin{equation}
  \max\bigl\{ 1,\ |U(H_{s})| - (T - s) w \bigr\}
  \leq |I_{s}|
  \leq \min\bigl\{ w,\ |U(H_{s})| \bigr\},
  \label{eq:completeness}
\end{equation}
and samples $X_{I_{s}} \sim \bigotimes_{j \in I_{s}} R_{s, j}(\cdot \mid H_{s}, Z_{s})$, extending zero-probability branches arbitrarily within \eqref{eq:completeness}.
Denote by $\mathcal{I}(\bar{x}, t')$ the collection of blocks obeying \eqref{eq:completeness} at unrevealed set $U(\bar{x})$ with $t'$ remaining rounds.
When $\ell_{s} \equiv 1$ ($L = 1$), deterministic value-adaptive complete block policies form $\Phi$ and index-only paths form $\Pi$.
For any valid set $E \subseteq \mathcal{V}^{n}$ and dual multiplier $\lambda \geq 0$, define block total correlation and the Bellman Fenchel variational value
\begin{gather}
  \mathcal{B}(Q)
  \coloneqq \sum_{j} H(Q_{j}) - H(Q),
  \qquad
  \mathcal{B}(P_{I_{s}} \mid H_{s})
  \coloneqq \mathcal{B}\bigl( P_{X_{I_{s}} \mid H_{s}} \bigr),
  \nonumber \\
  G_{\lambda}(\varnothing, T)
  \coloneqq \sup_{\phi \in \Phi,\ P \in \Delta(E)}
  \left\{ H(P) - \lambda \sum_{s = 1}^{T} \mathbb{E}_{P}\left[ \mathcal{B}(P_{I_{s}} \mid H_{s}) \right] \right\},
  \label{eq:g-lambda}
\end{gather}
where $P_{X_{I_{s}} \mid H_{s}}$ denotes the conditional block law on $I_{s} = \phi_{s}(H_{s})$ given $H_{s}$.

For any R\'enyi order $\alpha \in (0, 1)$, reachable partial assignment $\bar{x}$, and remaining rounds $t' \in \{0, \ldots, T\}$ with $|U(\bar{x})| \leq t' w$, define the $L = 1$ Bellman power-sum value $F_{\alpha}(\bar{x}, t')$ by $F_{\alpha}(\bar{x}, t') \coloneqq \ind\{\bar{x} \in E\}$ if $U(\bar{x}) = \varnothing$, and for $U(\bar{x}) \neq \varnothing$, $t' \geq 1$,
\begin{equation}
  F_{\alpha}(\bar{x}, t')
  \coloneqq \max_{I \in \mathcal{I}(\bar{x}, t')}
  \max_{\nu_{j} \in \Delta(\mathcal{V}),\ \forall j \in I}
  \sum_{x_{I} \in \mathcal{V}^{I}} \left( \prod_{j \in I} \nu_{j}(x_{j}) \right)^{\alpha} F_{\alpha}\left( \bar{x} \cup (I, x_{I}),\ t' - 1 \right).
  \label{eq:app-f-alpha-dp}
\end{equation}

\begin{lemma}[Multi-Round Information Ledger, Fiber Entropy Bound, and R\'enyi Duality]
  \label{lem:app-ledger-renyi}
  For any complete parallel strategy with $p = R(E) > 0$:
  \begin{enumerate}[label=\textup{(\arabic*)},leftmargin=1.9em,itemsep=0.25ex,topsep=0.3ex]
    \item \emph{Information Ledger and Nonlinear Fiber Bound.} For conditional block total correlation and slot marginals under $P^{+}$, set
    \begin{equation*}
      \mathcal{B}^{+}_{s}(h, z)
      \coloneqq \mathcal{B}\bigl( P^{+}_{X_{I_{s}} \mid H_{s} = h,\ Z_{s} = z} \bigr),
      \qquad
      P^{+}_{s, j}(\cdot \mid h, z)
      \coloneqq P^{+}_{X_{j} \mid H_{s} = h,\ Z_{s} = z}.
    \end{equation*}
    Then
    \begin{align}
      \log \frac{1}{p}
      &= \sum_{s = 1}^{T} \mathbb{E}_{P^{+}}\left[ \KL\left( P^{+}_{Z_{s} \mid H_{s}} \parallel R_{Z_{s} \mid H_{s}} \right) + \mathcal{B}^{+}_{s}(H_{s}, Z_{s}) + \sum_{j \in I_{s}} \KL\left( P^{+}_{s, j}(\cdot \mid H_{s}, Z_{s}) \parallel R_{s, j}(\cdot \mid H_{s}, Z_{s}) \right) \right],
      \label{eq:app-kl-ledger} \\
      H_{+}(X)
      &= C_{+} + \sum_{s = 1}^{T} H_{+}\left( X_{I_{s}} \mid H_{s}, Z_{s} \right).
      \label{eq:app-ent-ledger}
    \end{align}

    Moreover, at any positive-probability valid node $(h, z)$ with block size $w_{s} = |I_{s}| \geq 2$, if every projection of $F_{h, z} \coloneqq F(\bar{x}(h), I_{s})$ onto a $u$-element subset ($1 \leq u < w_{s}$) has fiber cardinality at most $L_{h, z} \geq 1$, then
    \begin{equation}
      H_{+}\left( X_{I_{s}} \mid H_{s} = h,\ Z_{s} = z \right)
      \leq \min\left\{ \log |F_{h, z}|,\ \frac{u \mathcal{B}^{+}_{s}(h, z) + w_{s} \log L_{h, z}}{w_{s} - u} \right\}.
      \label{eq:app-fiber-bound}
    \end{equation}

    \item \emph{R\'enyi Power-Sum, Gibbs Duality, and Coverage Envelope.} For every $\alpha \in (0, 1)$,
    \begin{equation*}
      \sum_{x \in E} R(x)^{\alpha}
      = p^{\alpha} \exp\bigl( (1 - \alpha) H_{\alpha}(P^{+}) \bigr)
      \leq L^{1 - \alpha} F_{\alpha}(\varnothing, T),
    \end{equation*}
    where $F_{\alpha}(\varnothing, T)$ is attained by some $L = 1$ complete strategy, links to \eqref{eq:g-lambda} via $\alpha = \frac{\lambda}{1 + \lambda}$ and $G_{\lambda}(\varnothing, T) = (1 + \lambda) \log F_{\lambda / (1 + \lambda)}(\varnothing, T)$, and satisfies
    \begin{equation}
      \log F_{\alpha}(\varnothing, T)
      = \sup_{\phi \in \Phi,\ P \in \Delta(E)} \left\{ (1 - \alpha) H(P) - \alpha \sum_{s = 1}^{T} \mathbb{E}_{P}\left[ \mathcal{B}(P_{I_{s}} \mid H_{s}) \right] \right\}.
      \label{eq:app-gibbs-dual}
    \end{equation}
    Consequently, every sampling budget $k \geq 1$ obeys
    \begin{equation*}
      \DV@k
      \leq \min\left\{ |E| \left[ 1 - \left( 1 - \frac{p}{|E|} \right)^{k} \right],\ \inf_{\alpha \in (0, 1)} k^{\alpha} L^{1 - \alpha} F_{\alpha}(\varnothing, T) \right\}
      \leq \min\bigl\{ |E|,\ k p \bigr\}.
    \end{equation*}
  \end{enumerate}
\end{lemma}

\begin{corollary}[Initial Pre-Planning Mixtures and Canonical Map Reduction]
  \label{cor:app-canonical-reduction}
  The power-sum and coverage envelopes extend cleanly as follows:
  \begin{enumerate}[label=\textup{(\arabic*)},leftmargin=1.9em,itemsep=0.25ex,topsep=0.3ex]
    \item If a policy draws a global plan $Z_{0} \in \{1, \ldots, L_{0}\}$ prior to round $1$ and follows an $L = 1$ complete policy given $Z_{0}$, then $\sum_{x \in E} R(x)^{\alpha} \leq L^{1 - \alpha}_{0} F_{\alpha}(\varnothing, T)$.
    \item Under canonicalizer $g \colon \mathcal{V}^{n} \to \mathcal{Y} \cup \{\bot\}$ with preimage $E_{g} = \{x \in \mathcal{V}^{n} : g(x) \neq \bot\}$ and validity $p_{g} = R(E_{g}) = \sum_{y \in \mathcal{Y}} r_{y}$, every $\alpha \in (0, 1)$ and $k \geq 1$ obey
    \begin{equation}
      \begin{aligned}
        \sum_{y \in \mathcal{Y}} r^{\alpha}_{y}
        &\leq \sum_{x \in E_{g}} R(x)^{\alpha}
        \leq L^{1 - \alpha} F_{\alpha, E_{g}}(\varnothing, T), \\
        \DV@k
        &\leq \min\left\{ |\mathcal{Y}| \left[ 1 - \left( 1 - \frac{p_{g}}{|\mathcal{Y}|} \right)^{k} \right],\ \inf_{\alpha \in (0, 1)} k^{\alpha} L^{1 - \alpha} F_{\alpha, E_{g}}(\varnothing, T) \right\}.
      \end{aligned}
      \label{eq:app-canonical-reduction}
    \end{equation}
  \end{enumerate}
\end{corollary}

\begin{proof}[Proof of Lemma~\ref{lem:app-ledger-renyi} and Corollary~\ref{cor:app-canonical-reduction}]
  We prove the information ledger, backward R\'enyi induction, and Gibbs duality sequentially.
  Write the execution trajectory $\omega = (Z_{1}, I_{1}, X_{I_{1}}, \ldots, Z_{T}, I_{T}, X_{I_{T}})$ with indexed step commits $Y_{s} \coloneqq (I_{s}, X_{I_{s}})$.
  From $P^{+}(\omega) = R(\omega) / p$ on valid trajectories, one has $\KL(P^{+} \parallel R) = \log(1 / p)$.
  Expanding the KL chain rule over rounds $s = 1, \ldots, T$ (noting that no-op rounds and deterministic block selections contribute zero conditional KL) and decomposing each conditional token KL into block total correlation $\mathcal{B}^{+}_{s}$ plus coordinate marginal KLs establishes \eqref{eq:app-kl-ledger}.
  Because $H_{T + 1}$ uniquely determines $X$, $(H_{s}, Z_{s})$ uniquely determines $I_{s}$, and $(X, H_{s}, Z_{s})$ uniquely determines $Y_{s}$, the mutual-information chain rule yields
  \begin{equation}
    H_{+}(X)
    = I_{+}(X; H_{T + 1})
    = \sum_{s = 1}^{T} I_{+}(X; Z_{s}, Y_{s} \mid H_{s})
    = \sum_{s = 1}^{T} I_{+}(X; Z_{s} \mid H_{s}) + \sum_{s = 1}^{T} H_{+}\left( X_{I_{s}} \mid H_{s}, Z_{s} \right),
    \label{eq:app-ent-chain}
  \end{equation}
  proving \eqref{eq:app-ent-ledger}.
  For $w_{s} = |I_{s}| \geq 2$ and any $u$-subset $A \subseteq I_{s}$, writing $H^{+}_{s}$ for conditional entropy given $(H_{s} = h, Z_{s} = z)$, the fiber cap $L_{h, z}$ yields
  \begin{equation}
    H^{+}_{s}(X_{I_{s}})
    \leq H^{+}_{s}(X_{A}) + \log L_{h, z}
    \leq \sum_{j \in A} H^{+}_{s}(X_{j}) + \log L_{h, z}.
    \label{eq:app-fiber-subset}
  \end{equation}

  Averaging \eqref{eq:app-fiber-subset} uniformly over all $\binom{w_{s}}{u}$ subsets $A \subseteq I_{s}$ gives
  \begin{equation}
    H^{+}_{s}(X_{I_{s}})
    \leq \frac{u}{w_{s}} \left[ H^{+}_{s}(X_{I_{s}}) + \mathcal{B}^{+}_{s}(h, z) \right] + \log L_{h, z},
    \label{eq:app-fiber-avg}
  \end{equation}
  and rearranging together with $H^{+}_{s}(X_{I_{s}}) \leq \log |F_{h, z}|$ proves \eqref{eq:app-fiber-bound}.

  To establish part~(2), we prove by backward induction on $t' = 0, \ldots, T$ that at round $s = T - t' + 1$ and any positive-probability history $h$ with $\bar{x} = \bar{x}(h)$ and $|U(\bar{x})| \leq t' w$,
  \begin{equation}
    \sum_{x \in E(\bar{x})} R(X = x \mid H_{s} = h)^{\alpha}
    \leq \left( \prod_{s' = s}^{T} \ell_{s'} \right)^{1 - \alpha} F_{\alpha}(\bar{x}, t').
    \label{eq:app-renyi-ind}
  \end{equation}

  The boundary $U(\bar{x}) = \varnothing$ or $t' = 0$ holds immediately.
  For $U(\bar{x}) \neq \varnothing$ and $t' \geq 1$, denote successor histories by $h'_{z, x_{I(z)}}$ and set
  \begin{equation*}
    \begin{aligned}
      \mathcal{Z}_{h}
      &\coloneqq \supp R(Z_{s} \mid H_{s} = h),
      \qquad
      \pi(z \mid h)
      \coloneqq R(Z_{s} = z \mid H_{s} = h), \\
      \mathcal{X}^{+}_{z}
      &\coloneqq \left\{ x_{I(z)} : \prod_{j \in I(z)} \nu^{(z)}_{j}(x_{j}) > 0 \right\}.
    \end{aligned}
  \end{equation*}
  Applying subadditivity $(\sum_{z} a_{z})^{\alpha} \leq \sum_{z} a^{\alpha}_{z}$ for $\alpha \in (0, 1)$, the inductive hypothesis \eqref{eq:app-renyi-ind}, definition \eqref{eq:app-f-alpha-dp}, and H\"older's inequality $\sum_{z \in \mathcal{Z}_{h}} \pi(z \mid h)^{\alpha} \leq \ell^{1 - \alpha}_{s}$ gives
  \begin{align}
    \sum_{x \in E(\bar{x})} R(X = x \mid H_{s} = h)^{\alpha}
    &\leq \sum_{z \in \mathcal{Z}_{h}} \pi(z \mid h)^{\alpha} \sum_{x_{I(z)} \in \mathcal{X}^{+}_{z}} \left( \prod_{j \in I(z)} \nu^{(z)}_{j}(x_{j}) \right)^{\alpha} \nonumber \\
    &\qquad {} \times \sum_{x \in E(\bar{x} \cup (I(z), x_{I(z)}))} R\left( X = x \mid H_{s + 1} = h'_{z, x_{I(z)}} \right)^{\alpha} \nonumber \\
    &\leq \sum_{z \in \mathcal{Z}_{h}} \pi(z \mid h)^{\alpha} \left( \prod_{s' = s + 1}^{T} \ell_{s'} \right)^{1 - \alpha} F_{\alpha}(\bar{x}, t')
    \leq \left( \prod_{s' = s}^{T} \ell_{s'} \right)^{1 - \alpha} F_{\alpha}(\bar{x}, t').
    \label{eq:app-renyi-step}
  \end{align}

  Evaluating \eqref{eq:app-renyi-step} at $s = 1$, $h = \varnothing$, $t' = T$ yields $\sum_{x \in E} R(x)^{\alpha} \leq L^{1 - \alpha} F_{\alpha}(\varnothing, T)$, and the maximum in \eqref{eq:app-f-alpha-dp} is attained by an $L = 1$ complete strategy because $\mathcal{I}$ is finite and the simplex objective is continuous.

  Finally, we establish the Gibbs dual \eqref{eq:app-gibbs-dual} and canonical reduction \eqref{eq:app-canonical-reduction}.
  Fix any $\phi \in \Phi$, under which each $x \in E$ induces a unique commitment path.
  Under the convention $0 \log 0 = 0$ and $\log 0 = -\infty$, the Gibbs variational identity on $\Delta(E)$ yields
  \begin{equation}
    \log \sum_{x \in E} Q_{\phi, \nu}(x)^{\alpha}
    = \sup_{P \in \Delta(E)} \left\{ H(P) + \alpha \, \mathbb{E}_{P}\left[ \log Q_{\phi, \nu}(X) \right] \right\}.
    \label{eq:app-gibbs-id}
  \end{equation}

  Exchanging $\sup_{\phi} \sup_{\nu} \sup_{P} = \sup_{\phi} \sup_{P} \sup_{\nu}$ in \eqref{eq:app-gibbs-id}, cross-entropy minimization at fixed $(\phi, P)$ sets $\nu^{\star}_{s, j}(\cdot \mid h) = P_{X_{j} \mid H_{s} = h}$ on every positive-probability history $h$ with $I_{s} = \phi_{s}(h)$, yielding
  \begin{equation}
    \sup_{\nu} \mathbb{E}_{P}\left[ \log Q_{\phi, \nu}(X) \right]
    = -\sum_{s = 1}^{T} \mathbb{E}_{P}\left[ \sum_{j \in I_{s}} H\bigl( P_{X_{j} \mid H_{s}} \bigr) \right].
    \label{eq:app-ce-min}
  \end{equation}

  Combining \eqref{eq:app-ce-min} with the complete-schedule entropy chain rule
  \begin{equation*}
    H(P)
    = \sum_{s = 1}^{T} \mathbb{E}_{P}\left[ H\bigl( P_{X_{I_{s}} \mid H_{s}} \bigr) \right]
  \end{equation*}
  establishes \eqref{eq:app-gibbs-dual}.
  The coverage envelope follows from concavity of $u \mapsto 1 - (1 - u)^{k}$ and $1 - (1 - u)^{k} \leq \min\{1, k u\} \leq (k u)^{\alpha}$.
  Corollary~\ref{cor:app-canonical-reduction} then follows from power subadditivity $(\sum_{x \in g^{-1}(y)} R(x))^{\alpha} \leq \sum_{x \in g^{-1}(y)} R(x)^{\alpha}$ over disjoint fibers $\{g^{-1}(y)\}_{y \in \mathcal{Y}}$ and \eqref{eq:app-renyi-ind} at round~$1$.
\end{proof}

\subsection{Universal Nonlinear Variational Frontier and Zero-Error Support}
\label{app:thm2-part1}

This subsection formalizes the zero-coupling rectangle-tree support capacity $\Gamma_{0}$ and proves the universal variational frontier on arbitrary nonlinear constraint sets via a causal randomized action-table reduction to deterministic $L = 1$ policies.

For an arbitrary non-empty valid set $E \subseteq \mathcal{V}^{n}$, let $\bar{x}$ be a partial valid assignment on $O \coloneqq \dom(\bar{x})$, with unrevealed set $U(\bar{x}) \coloneqq \{1, \ldots, n\} \setminus O$ and valid block projection $F(\bar{x}, I) \coloneqq \pr_{I}(E(\bar{x}))$ on $I \subseteq U(\bar{x})$.
Define the zero-coupling rectangle-tree support capacity $\Gamma(\bar{x}, t')$ inductively for remaining rounds $t' \geq 0$ by setting $\Gamma(\bar{x}, t') \coloneqq \ind\{\bar{x} \in E\}$ whenever $U(\bar{x}) = \varnothing$, and for $U(\bar{x}) \neq \varnothing$ and $t' \geq 1$,
\begin{equation}
  \Gamma(\bar{x}, t')
  \coloneqq \max_{I \in \mathcal{I}(\bar{x}, t')}
  \max_{\prod_{j \in I} A_{j} \subseteq F(\bar{x}, I)}
  \sum_{x_{I} \in \prod_{j \in I} A_{j}} \Gamma\left( \bar{x} \cup (I, x_{I}),\ t' - 1 \right),
  \qquad
  \Gamma_{0}
  \coloneqq \Gamma(\varnothing, T),
  \label{eq:gamma-dp}
\end{equation}
writing $\Gamma_{\phi}(\varnothing, T)$ when fixing schedule $\phi \in \Phi$.

\begin{proposition}[Universal Variational Frontier on Arbitrary Constraints]
  \label{prop:app-thm2-general}
  For any non-empty $E \subseteq \mathcal{V}^{n}$ and $T$-round complete factorized strategy ($T w \geq n$) with $p = R(E) > 0$,
  \begin{equation}
    \Delta + C_{+}
    \geq \sup_{\lambda \geq 0} \left\{ \left( \log |E| - G_{\lambda}(\varnothing, T) \right) - \lambda \log \frac{1}{p} \right\},
    \qquad
    \max_{R : p = 1,\ L = 1} |\supp R|
    = \Gamma_{0}.
    \label{eq:thm2-general}
  \end{equation}
  Moreover, for every sampling budget $k \geq 1$,
  \begin{equation*}
    \sup_{R : p = 1,\ L = 1} \DV@k
    \leq \Gamma_{0} \left[ 1 - \left( 1 - \Gamma^{-1}_{0} \right)^{k} \right].
  \end{equation*}
\end{proposition}

\begin{proof}
  At $\lambda = 0$, $G_{0}(\varnothing, T) = \log |E|$, so $C_{+} \geq 0$ and $H_{+}(X) \leq \log |E|$ give the lower bound in \eqref{eq:thm2-general} trivially.
  For $\lambda > 0$, non-negativity of KL divergence in Lemma~\ref{lem:app-ledger-renyi}(1) yields
  \begin{equation}
    H_{+}(X) - C_{+}
    = \sum_{s = 1}^{T} \mathbb{E}_{P^{+}}\left[ H\left( P^{+}_{X_{I_{s}} \mid H_{s}, Z_{s}} \right) \right],
    \qquad
    \log \frac{1}{p}
    \geq \sum_{s = 1}^{T} \mathbb{E}_{P^{+}}\left[ \mathcal{B}\left( P^{+}_{X_{I_{s}} \mid H_{s}, Z_{s}} \right) \right].
    \label{eq:app-thm2-ledger-drop}
  \end{equation}

  Construct a causal randomized action table $\xi \coloneqq \{Z^{(h)}_{s}\}_{s, h}$ by drawing $Z^{(h)}_{s} \sim P^{+}(Z_{s} \mid H_{s} = h)$ independently across all rounds $s$ and histories $h$ satisfying $P^{+}(H_{s} = h) > 0$.
  Every fixed realization $\xi$ defines a deterministic schedule and auxiliary valid joint law $(\phi_{\xi}, P_{\xi}) \in \Phi \times \Delta(E)$ executing latent choice $Z^{(h)}_{s}$, block $I_{s} = \phi_{s}(h, Z^{(h)}_{s})$, and joint conditional token kernel $P^{+}(X_{I_{s}} \in \cdot \mid H_{s} = h,\, Z_{s} = Z^{(h)}_{s})$ at node $(s, h)$, remaining inside extendable valid assignments because $\supp P^{+} \subseteq E$.
  Because reaching $H_{s} = h$ depends only on table entries at strictly earlier rounds $1, \ldots, s - 1$, $Z^{(h)}_{s}$ is independent of $\{H_{s} = h\}$ under $(\phi_{\xi}, P_{\xi})$, so averaging over $\xi$ reproduces
  \begin{equation}
    \mathbb{E}_{\xi}\left[ P_{\xi}(H_{s} = h) \, \ind\left\{ Z^{(h)}_{s} = z \right\} \right]
    = P^{+}(H_{s} = h,\ Z_{s} = z).
    \label{eq:app-thm2-action-marginal}
  \end{equation}

  Combining \eqref{eq:app-thm2-ledger-drop} and \eqref{eq:app-thm2-action-marginal} across rounds yields
  \begin{align}
    H_{+}(X) - C_{+} - \lambda \log \frac{1}{p}
    &\leq \sum_{s = 1}^{T} \mathbb{E}_{P^{+}}\left[ H\left( P^{+}_{X_{I_{s}} \mid H_{s}, Z_{s}} \right) - \lambda \mathcal{B}\left( P^{+}_{X_{I_{s}} \mid H_{s}, Z_{s}} \right) \right] \nonumber \\
    &= \mathbb{E}_{\xi}\left[ H(P_{\xi}) - \lambda \sum_{s = 1}^{T} \mathbb{E}_{P_{\xi}}\left[ \mathcal{B}(P_{\xi, I_{s}} \mid H_{s}) \right] \right]
    \leq G_{\lambda}(\varnothing, T),
    \label{eq:app-thm2-action-table}
  \end{align}
  and substituting $\Delta = \log |E| - H_{+}(X)$ followed by taking $\sup_{\lambda \geq 0}$ yields \eqref{eq:thm2-general}.

  To establish $\max_{R : p = 1,\ L = 1} |\supp R| = \Gamma_{0}$, we induct backward on remaining rounds $t' = 0, \ldots, T$.
  At any partially revealed assignment $\bar{x}$ with $U(\bar{x}) = \varnothing$, zero-error support cardinality equals $\ind\{\bar{x} \in E\} = \Gamma(\bar{x}, t')$.
  When $U(\bar{x}) \neq \varnothing$ and $t' \geq 1$, any $L = 1$ zero-error continuation $R_{\mid \bar{x}}$ picks $I \in \mathcal{I}(\bar{x}, t')$ and places positive product mass on a rectangle $\prod_{j \in I} A_{j} \subseteq F(\bar{x}, I)$ while keeping every successor $x_{I}$ at zero error, so the inductive hypothesis yields
  \begin{equation}
    \left| \supp R_{\mid \bar{x}} \right|
    \leq \sum_{x_{I} \in \prod_{j \in I} A_{j}} \Gamma\left( \bar{x} \cup (I, x_{I}),\ t' - 1 \right)
    \leq \Gamma(\bar{x}, t').
    \label{eq:app-gamma-induct}
  \end{equation}

  Conversely, selecting the maximizing block and rectangle in \eqref{eq:gamma-dp} at every node with uniform marginals realizes $p = 1$, $L = 1$, and $|\supp R| = \Gamma_{0}$.
  Finally, canonicalization satisfies $|\supp u| \leq |\supp R| \leq \Gamma_{0}$, so Jensen's inequality on $u \mapsto 1 - (1 - u)^{k}$ yields $\sup_{R : p = 1,\ L = 1} \DV@k \leq \Gamma_{0} [1 - (1 - \Gamma^{-1}_{0})^{k}]$.
\end{proof}

\subsection{Proof of Theorem~\ref{thm:capacity}(i): Linear Codes and Extremal MDS Benchmark}
\label{app:thm2-part2}

This subsection specializes Proposition~\ref{prop:app-thm2-general} to arbitrary $[n, r]_{q}$ linear codes via contracted matroid decomposition and Edmonds' fractional covering theorem, then proves MDS extremality and the closed-form bounds of Theorem~\ref{thm:capacity}(i).

On an $[n, r]_{q}$ linear code $E \subseteq \mathbb{F}^{n}_{q}$ ($1 \leq r \leq n$), define the projection rank and contracted rank by
\begin{equation*}
  \rk(S)
  \coloneqq \log_{q} \bigl| \pr_{S}(E) \bigr|,
  \qquad
  \rk_{\mid O_{s}}(S)
  \coloneqq \rk(O_{s} \cup S) - \rk(O_{s}).
\end{equation*}
Any index path $\pi = (I_{1}, \ldots, I_{T}) \in \Pi$ partitions $I_{s} = I^{0}_{s} \sqcup I^{\mathrm{f}}_{s} \sqcup J_{s}$ into frozen slots, coloop free slots, and an irreducible coupled core:
\begin{gather}
  I^{0}_{s}
  \coloneqq \bigl\{ j \in I_{s} : \rk_{\mid O_{s}}(\{j\}) = 0 \bigr\},
  \quad
  I^{\mathrm{f}}_{s}
  \coloneqq \bigl\{ j \in I_{s} : \rk_{\mid O_{s}}(I_{s}) - \rk_{\mid O_{s}}(I_{s} \setminus \{j\}) = 1 \bigr\},
  \quad
  J_{s}
  \coloneqq I_{s} \setminus \bigl( I^{0}_{s} \cup I^{\mathrm{f}}_{s} \bigr),
  \label{eq:matroid-partition} \\
  \sum_{s = 1}^{T} \left[ f_{s}(\pi) + d_{s}(\pi) \right] = r,
  \label{eq:matroid-rank-sum}
\end{gather}
where $f_{s}(\pi) \coloneqq |I^{\mathrm{f}}_{s}|$ and $d_{s}(\pi) \coloneqq \rk_{\mid O_{s}}(J_{s})$.
With positive dual closure degree $\check{b}_{s}(\pi)$ from \eqref{eq:app-edmonds-theta} below ($\check{b}_{s}(\pi) \coloneqq 0$ if $J_{s} = \varnothing$), define
\begin{equation}
  d_{\mathrm{eff}}(E, T, w)
  \coloneqq r - \max_{\pi \in \Pi} \sum_{s = 1}^{T} f_{s}(\pi)
  \in \{0, 1, \ldots, r\},
  \label{eq:deff-def}
\end{equation}
and whenever $d_{\mathrm{eff}}(E, T, w) > 0$, define $\lambda^{\star} \in (0, \infty)$ and $b_{\mathrm{eff}}(E, T, w) > 0$ by
\begin{equation}
  \lambda^{\star}
  \coloneqq \max_{\pi \in \Pi} \min\Bigl\{ \lambda > 0 : \sum_{s = 1}^{T} \min\bigl\{ d_{s}(\pi),\ \lambda \check{b}_{s}(\pi) \bigr\} \geq d_{\mathrm{eff}}(E, T, w) \Bigr\},
  \qquad
  b_{\mathrm{eff}}(E, T, w)
  \coloneqq \frac{d_{\mathrm{eff}}(E, T, w)}{\lambda^{\star}}.
  \label{eq:beff-def}
\end{equation}
We also establish the full MDS extremality bounds alongside Theorem~\ref{thm:capacity}(i) (with \eqref{eq:thm2-mds} applying when $b > 0$):
\begin{gather}
  d_{\mathrm{eff}}(E, T, w)
  \leq d \, \ind\{b > 0\},
  \qquad
  G_{\lambda}(E; \varnothing, T)
  \geq G_{\lambda}(\mathrm{MDS}_{n, r}; \varnothing, T)
  = \max\{r - \lambda b,\ r - d\} \log q,
  \label{eq:thm2-mds-extremal} \\
  \Delta + C_{+}
  \geq d \left[ \log q - \frac{\log(1 / p)}{b} \right]_{+},
  \qquad
  \sup_{R : p = 1,\ L = 1} \DV@k
  \leq q^{r - d} \left[ 1 - \left( 1 - q^{-(r - d)} \right)^{k} \right].
  \label{eq:thm2-mds}
\end{gather}

\begin{proof}[Proof of Theorem~\ref{thm:capacity}(i)]
  Let $E \subseteq \mathbb{F}^{n}_{q}$ be an $[n, r]_{q}$ linear code ($1 \leq r \leq n$).
  For any partial valid assignment $\bar{x}$ on $O_{s}$, the extendable subspace $E(\bar{x})$ is an affine coset of $E(0_{O_{s}})$, so $\log_{q} |\pr_{S}(F(\bar{x}, I_{s}))| = \rk_{\mid O_{s}}(S)$ holds uniformly regardless of the revealed token values.
  Under the contracted matroid $\mathcal{M}_{I_{s}} \coloneqq \mathcal{M}_{\mid O_{s}}|_{I_{s}}$ partitioned as in \eqref{eq:matroid-partition}, any non-coloop slot $j \in I_{s} \setminus I^{\mathrm{f}}_{s}$ satisfies $\rk_{\mid O_{s}}(I_{s} \setminus \{j\}) = \rk_{\mid O_{s}}(I_{s})$ and is therefore uniquely affine-determined by $(O_{s}, I_{s} \setminus \{j\})$, which forces $|A_{j}| \leq 1$ inside any rectangle $\prod_{i \in I_{s}} A_{i} \subseteq F(\bar{x}, I_{s})$.
  Hence $\Rect(F_{s}) = q^{f_{s}(\pi)}$ independently of values, and the recursion \eqref{eq:gamma-dp} simplifies to
  \begin{equation}
    \Gamma_{0}
    = \max_{\pi \in \Pi} q^{\sum_{s = 1}^{T} f_{s}(\pi)}
    = q^{r - d_{\mathrm{eff}}(E, T, w)}.
    \label{eq:app-linear-gamma0}
  \end{equation}

  When $d_{\mathrm{eff}}(E, T, w) = 0$, \eqref{eq:app-linear-gamma0} yields $\Gamma_{0} = q^{r} = |E|$ and an $L = 1$ strategy covering $E$ uniformly at $(p = 1, \Delta = 0)$.

  When $J_{s} \neq \varnothing$, removing loops $I^{0}_{s}$ and coloops $I^{\mathrm{f}}_{s}$ leaves a loopless and coloopless matroid $\mathcal{M}_{J_{s}} \coloneqq \mathcal{M}_{\mid O_{s}}|_{J_{s}}$ ($1 \leq d_{s} < |J_{s}|$).
  Its dual matroid $\mathcal{M}^{\star}_{J_{s}}$ is loopless with dual rank
  \begin{equation}
    \rk^{\star}_{s}(S)
    \coloneqq |S| - \left[ d_{s} - \rk_{\mid O_{s}}(J_{s} \setminus S) \right],
    \label{eq:app-dual-rk}
  \end{equation}
  giving a strictly positive dual covering ratio and positive dual closure degree:
  \begin{equation}
    1 - \theta_{s}
    \coloneqq \min_{\varnothing \neq S \subseteq J_{s}} \frac{\rk^{\star}_{s}(S)}{|S|}
    \in (0, 1),
    \qquad
    \check{b}_{s}(\pi)
    \coloneqq d_{s}(\pi) \frac{1 - \theta_{s}}{\theta_{s}} > 0.
    \label{eq:app-edmonds-theta}
  \end{equation}

  By Edmonds' matroid polyhedral covering theorem applied to \eqref{eq:app-dual-rk}--\eqref{eq:app-edmonds-theta}, there exists a probability distribution $\{\mu_{A}\}_{A \in \Omega_{s}}$ over bases $\Omega_{s}$ of $\mathcal{M}_{J_{s}}$ ($|A| = d_{s}$ with $J_{s} \setminus A$ a basis of $\mathcal{M}^{\star}_{J_{s}}$) such that $\sum_{A \ni j} \mu_{A} \leq \theta_{s}$ for every $j \in J_{s}$.
  For any distribution $Q \coloneqq P_{X_{I_{s}} \mid H_{s} = h}$ supported on $F_{s}$ and any basis $A \in \Omega_{s}$, $X_{J_{s}}$ is an affine function of $X_{A}$, so $H(Q_{J_{s}}) = H(Q_{A}) \leq \sum_{j \in A} H(Q_{j})$.
  Averaging over $A \sim \mu$ gives
  \begin{equation}
    H(Q_{J_{s}})
    \leq \sum_{j \in J_{s}} \left( \sum_{A \ni j} \mu_{A} \right) H(Q_{j})
    \leq \theta_{s} \sum_{j \in J_{s}} H(Q_{j})
    = \theta_{s} \left( H(Q_{J_{s}}) + \mathcal{B}(Q_{J_{s}}) \right),
    \label{eq:app-edmonds-entropy}
  \end{equation}
  whence $\mathcal{B}(Q_{J_{s}}) \geq \frac{1 - \theta_{s}}{\theta_{s}} H(Q_{J_{s}})$.
  Combining data-processing monotonicity $\mathcal{B}(Q) \geq \mathcal{B}(Q_{J_{s}})$ with $H(Q) \leq f_{s} \log q + H(Q_{J_{s}})$ ($0 \leq H(Q_{J_{s}}) \leq d_{s} \log q$) yields, for every $\lambda \geq 0$,
  \begin{equation}
    H(Q) - \lambda \mathcal{B}(Q)
    \leq f_{s} \log q + H(Q_{J_{s}}) \left( 1 - \lambda \frac{1 - \theta_{s}}{\theta_{s}} \right)
    \leq \left( f_{s} + \left[ d_{s} - \lambda \check{b}_{s} \right]_{+} \right) \log q.
    \label{eq:app-linear-step-bound}
  \end{equation}

  Summing \eqref{eq:app-linear-step-bound} along any valid adaptive path (whose nodewise supremum is bounded by the maximum over $\Pi$) and using \eqref{eq:matroid-rank-sum} with $a - [a - c]_{+} = \min\{a, c\}$ ($a, c \geq 0$) produces
  \begin{equation}
    r \log q - G_{\lambda}(E; \varnothing, T)
    \geq \left( \min_{\pi \in \Pi} \sum_{s = 1}^{T} \min\left\{ d_{s}(\pi),\ \lambda \check{b}_{s}(\pi) \right\} \right) \log q.
    \label{eq:app-linear-glambda}
  \end{equation}

  When $d_{\mathrm{eff}}(E, T, w) > 0$, every path $\pi \in \Pi$ satisfies $\sum_{s = 1}^{T} d_{s}(\pi) \geq d_{\mathrm{eff}} > 0$ with $\check{b}_{s}(\pi) > 0$ wherever $d_{s}(\pi) > 0$, so the non-decreasing piecewise-linear function $\lambda \mapsto \sum_{s = 1}^{T} \min\{d_{s}(\pi), \lambda \check{b}_{s}(\pi)\}$ reaches $d_{\mathrm{eff}}$ at a finite positive multiplier, ensuring $\min_{\pi \in \Pi} \sum_{s = 1}^{T} \min\{d_{s}(\pi), \lambda^{\star} \check{b}_{s}(\pi)\} \geq d_{\mathrm{eff}}$ at $\lambda^{\star} = d_{\mathrm{eff}} / b_{\mathrm{eff}} \in (0, \infty)$ in \eqref{eq:beff-def}.
  Evaluating \eqref{eq:thm2-general} via \eqref{eq:app-linear-glambda} at $\lambda = 0$ and $\lambda = \lambda^{\star}$ gives \eqref{eq:thm2-linear}.

  To establish extremality of the isotropic MDS benchmark across all $[n, r]_{q}$ linear codes $E$, choose an information set (matroid basis) $B \subseteq \{1, \ldots, n\}$ ($|B| = r$) and construct an index schedule $\pi_{B} \in \Pi$ across three phases.
  Rounds $1, \ldots, t - 1$ each commit $w$ distinct slots from $B$ (totaling $(t - 1) w = r - d$), round $t$ commits the remaining $d$ slots of $B$ together with any $b = [n - r - (T - t) w]_{+}$ slots from $[n] \setminus B$ (which satisfies \eqref{eq:completeness} in both $b = 0$ and $b > 0$ cases), and rounds $t + 1, \ldots, T$ drain the remaining $n - r - b \leq (T - t) w$ non-basis coordinates.
  Under $\pi_{B}$, if $b = 0$ then the first $t$ rounds fall inside $B$, giving $\sum_{s = 1}^{t} f_{s}(\pi_{B}) = r$ and $d_{\mathrm{eff}} = 0$, whereas if $b > 0$ then the first $t - 1$ rounds give $\sum_{s = 1}^{t - 1} f_{s}(\pi_{B}) = r - d$ and $d_{\mathrm{eff}} \leq d$.
  Testing $G_{\lambda}(E; \varnothing, T)$ along $\pi_{B}$ with two distributions, namely $P_{1} = \Unif(E)$ (which has $H(P_{1}) = r \log q$, $\mathcal{B} = 0$ outside round $t$, and $\mathcal{B}(P_{1, I_{t}} \mid H_{t}) \leq b \log q$ since $d$ coordinates determine $I_{t}$) and $P_{2}$ uniform on the subcode clamping the $d$ round-$t$ basis slots to $0$ (which has $H(P_{2}) = (r - d) \log q$ and $\mathcal{B} = 0$ everywhere), yields
  \begin{equation}
    G_{\lambda}(E; \varnothing, T)
    \geq \max\left\{ r - \lambda b,\ r - d \right\} \log q
    \qquad
    (\forall \lambda \geq 0).
    \label{eq:app-mds-extremal}
  \end{equation}

  Specializing now to an $[n, r]_{q}$ MDS code, when $b = 0$ the bounds above yield $d_{\mathrm{eff}} = 0$ and $G_{\lambda} = r \log q$.
  When $b > 0$, on any path $\pi \in \Pi$ let $u \leq (t - 1) w = r - d$ be the count of revealed coordinates entering round $t$, so remaining rank is $d_{h} \coloneqq r - u \geq d \geq 1$ while \eqref{eq:completeness} forces $|I_{t}| \geq n - (T - t) w - u = d_{h} + b > d_{h}$.
  Because every $r$-subset of an MDS code is independent, all slots prior to round $t$ are free ($\sum_{s < t} f_{s}(\pi) = u \leq r - d$), the entire round-$t$ block forms a coupled core $J_{t} = I_{t}$ ($f_{t} = 0$, $d_{t} = d_{h} \geq d$), and all slots after round $t$ are frozen.
  On $J_{t} = I_{t}$, \eqref{eq:app-dual-rk} simplifies to $\rk^{\star}_{t}(S) = \min\{|S|,\, |I_{t}| - d_{h}\}$, so $\rk^{\star}_{t}(S) / |S|$ minimizes at $S = I_{t}$ with value $(|I_{t}| - d_{h}) / |I_{t}|$, yielding $\check{b}_{t}(\pi) = |I_{t}| - d_{h} \geq b$.
  Consequently $d_{\mathrm{eff}} = d$, $\lambda^{\star} = d / b$ (attained with equality whenever $u = r - d$ and $|I_{t}| = d + b$), $b_{\mathrm{eff}} = b$, $G_{\lambda}(\mathrm{MDS}_{n, r}; \varnothing, T) = \max\{r - \lambda b, r - d\} \log q$ (establishing \eqref{eq:thm2-mds-extremal}), and via \eqref{eq:app-gibbs-dual} the exact piecewise MDS power sum switching at $\alpha_{\star} = \frac{d}{d + b}$ is
  \begin{equation}
    F_{\alpha}(\varnothing, T)
    = q^{\max\left\{ (1 - \alpha) r - \alpha b,\ (1 - \alpha) (r - d) \right\}}.
    \label{eq:app-mds-f-alpha}
  \end{equation}

  At $b > 0$, $L = 1$, $p = 1$, $\Gamma_{0} = q^{r - d}$ yields \eqref{eq:thm2-mds}, with codeword-level equality achieved by clamping the $d$ round-$t$ basis symbols to zero along $\pi_{B}$.
  Finally, when $(p = 1, \Delta = 0)$ under $b > 0$, \eqref{eq:thm2-mds} requires $\log L \geq C_{+} \geq d \log q$, while setting $\ell_{t} = q^{d}$ and $\ell_{s} = 1$ for $s \neq t$ by drawing $Z_{t} \sim \Unif(\mathbb{F}^{d}_{q})$ at round $t$ along $\pi_{B}$ to fix the $d$ basis coordinates and deterministic $b$ parity coordinates achieves $(p = 1, \Delta = 0)$ with $C_{+} = d \log q$ and $L = q^{d}$.
\end{proof}

\subsection{Proof of Theorem~\ref{thm:capacity}(ii): Finite-Error Support and R\'enyi Contraction}
\label{app:thm2-part3}

This subsection formalizes the unique coupled closure-cut condition, proves the finite-error effective-support contraction and $\cDV@m$ bound of Theorem~\ref{thm:capacity}(ii), and establishes the R\'enyi effective-support bound at critical order $\alpha_{\star}$.

Suppose an $L = 1$ complete policy tree satisfies that every positive-probability valid root-to-leaf path passes through a unique non-degenerate coupled closure block ($|F_{h}| \geq 2$, $d_{\min}(F_{h}) \geq 2$, each valid block assignment having at most one valid suffix completion), with at most $M_{\mathrm{pre}}$ prefixes reaching this cut (covering every $[n, r]_{q}$ MDS code with $b \geq 1$, where $M_{\mathrm{pre}} = q^{r - d}$).
For any $\eta \in (0, 1)$, define the $\eta$-mass valid support cardinality and order-$\alpha$ R\'enyi effective support by
\begin{equation*}
  S_{\eta}(P^{+})
  \coloneqq \min\bigl\{ |A| : A \subseteq E,\ P^{+}(A) \geq \eta \bigr\},
  \qquad
  N_{\alpha}(P^{+})
  \coloneqq \exp\bigl( H_{\alpha}(P^{+}) \bigr).
\end{equation*}
We prove \eqref{eq:thm2-cdv-bound} together with the support-threshold and R\'enyi bounds (at critical order $\alpha_{\star} \coloneqq \frac{d}{d + b}$ on $[n, r]_{q}$ MDS with $b > 0$):
\begin{gather}
  \sup_{A \subseteq E : |A| \leq M_{\mathrm{pre}}} P^{+}(A)
  \geq 2 - \frac{1}{p},
  \qquad
  p \geq \frac{1}{2 - \eta}
  \implies S_{\eta}(P^{+}) \leq M_{\mathrm{pre}},
  \label{eq:thm2-finite-support} \\
  \cDV@m(P^{+})
  \leq \inf_{\alpha \in (0, 1)} m^{\alpha} p^{-\alpha} L^{1 - \alpha} F_{\alpha}(\varnothing, T),
  \qquad
  N_{\alpha_{\star}}(P^{+})
  \leq L \, q^{r - d} p^{-d / b}.
  \label{eq:thm2-renyi-mds}
\end{gather}

\begin{proof}[Proof of Theorem~\ref{thm:capacity}(ii)]
  For an $L = 1$ complete tree satisfying the unique closure-cut hypothesis, let $h$ index the at most $M_{\mathrm{pre}}$ positive-probability valid prefixes reaching their unique coupled closure block $I_{h}$, and set
  \begin{equation*}
    \begin{aligned}
      q_{h}
      &\coloneqq R(h),
      \qquad
      b_{h, x}
      \coloneqq R(X_{I_{h}} = x \mid h),
      \qquad
      a_{h, x}
      \leq b_{h, x}, \\
      f_{h}
      &\coloneqq \sum_{x \in F_{h}} b_{h, x} = 1 - \delta_{h},
      \qquad
      r_{h}
      \coloneqq \sum_{x \in F_{h}} a_{h, x} \leq f_{h},
    \end{aligned}
  \end{equation*}
  where $a_{h, x}$ denotes valid completion mass, so $p = \sum_{h} q_{h} r_{h} > \frac{1}{2}$.
  Choosing $x^{\star}_{h} \in \arg\max_{x \in F_{h}} b_{h, x}$ at each cut prefix $h$, if $f_{h} > \frac{1}{2}$ ($\delta_{h} < \frac{1}{2}$) then Theorem~\ref{thm:single-step} and $\Phi_{|I_{h}|}(\delta_{h}) \leq (1 - \delta_{h}) - \sqrt{1 - 2 \delta_{h}} \leq \delta_{h}$ yield $\sum_{x \in F_{h} \setminus \{x^{\star}_{h}\}} b_{h, x} \leq 1 - f_{h}$, while if $f_{h} \leq \frac{1}{2}$ the trivial bound $\sum_{x \in F_{h} \setminus \{x^{\star}_{h}\}} b_{h, x} \leq f_{h} \leq 1 - f_{h}$ holds.
  Hence every prefix $h$ obeys
  \begin{equation}
    r_{h} - \max_{x \in F_{h}} a_{h, x}
    \leq r_{h} - a_{h, x^{\star}_{h}}
    = \sum_{x \in F_{h} \setminus \{x^{\star}_{h}\}} a_{h, x}
    \leq \sum_{x \in F_{h} \setminus \{x^{\star}_{h}\}} b_{h, x}
    \leq 1 - f_{h}
    \leq 1 - r_{h}.
    \label{eq:app-cut-rh}
  \end{equation}

  Collecting the unique valid full sequence attaining $\max_{x \in F_{h}} a_{h, x}$ at each prefix $h$ into $A \subseteq E$ ($|A| \leq M_{\mathrm{pre}}$) and averaging \eqref{eq:app-cut-rh} over $q_{h}$ gives
  \begin{equation}
    p - R(A)
    \leq \sum_{h} q_{h} (1 - r_{h})
    \leq 1 - p.
    \label{eq:app-cut-global}
  \end{equation}

  Dividing \eqref{eq:app-cut-global} by $p > 0$ yields $P^{+}(A) \geq 2 - \frac{1}{p}$, establishing \eqref{eq:thm2-finite-support}.
  Setting $s \coloneqq P^{+}(A) \geq \nu \coloneqq 2 - \frac{1}{p} \in (0, 1]$, applying Jensen's inequality to $u \mapsto 1 - (1 - u)^{m}$ across $g(A)$ ($|g(A)| \leq M_{\mathrm{pre}}$) and $1 - (1 - u)^{m} \leq m u$ outside $g(A)$ gives
  \begin{equation}
    \cDV@m(P^{+})
    \leq \psi(s)
    \coloneqq M_{\mathrm{pre}} \left[ 1 - \left( 1 - \frac{s}{M_{\mathrm{pre}}} \right)^{m} \right] + m (1 - s),
    \qquad
    \psi'(s)
    = m \left[ \left( 1 - \frac{s}{M_{\mathrm{pre}}} \right)^{m - 1} - 1 \right] \leq 0,
    \label{eq:app-cdv-psi}
  \end{equation}
  for all $s \in [0, 1]$.
  Evaluating \eqref{eq:app-cdv-psi} at the left endpoint $s = \nu$ proves \eqref{eq:thm2-cdv-bound}.
  For general $p \in (0, 1]$ and $L \geq 1$, combining $1 - (1 - r_{y} / p)^{m} \leq (m r_{y} / p)^{\alpha}$ with Corollary~\ref{cor:app-canonical-reduction}(2) gives the R\'enyi $\cDV@m$ bound in \eqref{eq:thm2-renyi-mds}.
  At critical order $\alpha_{\star} = \frac{d}{d + b}$ on $[n, r]_{q}$ MDS ($b > 0$), substituting \eqref{eq:app-mds-f-alpha} into Lemma~\ref{lem:app-ledger-renyi}(2) yields
  \begin{equation}
    p^{\alpha_{\star}} \exp\left( (1 - \alpha_{\star}) H_{\alpha_{\star}}(P^{+}) \right)
    \leq L^{1 - \alpha_{\star}} q^{(1 - \alpha_{\star}) (r - d)},
    \label{eq:app-mds-renyi-sub}
  \end{equation}
  and taking $(1 - \alpha_{\star})$-th roots of \eqref{eq:app-mds-renyi-sub} using $\frac{\alpha_{\star}}{1 - \alpha_{\star}} = \frac{d}{b}$ completes \eqref{eq:thm2-renyi-mds}.
\end{proof}

\subsection{Proof of Corollary~\ref{cor:reversal}}
\label{app:cor-reversal}

We translate the single-problem capacity and support bounds into dataset-level dominance and reversal criteria across tight-parallel and slow decoding regimes.

\begin{proof}[Proof of Corollary~\ref{cor:reversal}]
  For~(i), $\bar{p}^{(0)}_{i} = 1 \geq p^{(0)}_{i}(w)$ holds trivially outside coupled linear-code tasks with $d_{\mathrm{eff}, i} > 0$ and $p^{(0)}_{i}(w) > 0$.
  On each such task under $R^{(0)} \in \mathcal{P}_{\mathrm{par}}$ ($C_{+, i} = 0$, or replacing $\Delta^{(0)}_{i}$ by $\Delta^{(0)}_{i} + C_{+, i}$ in general), $\log q - \Delta^{(0)}_{i} / d_{\mathrm{eff}, i} \leq 0$ again gives $\bar{p}^{(0)}_{i} = 1 \geq p^{(0)}_{i}(w)$, while for $\log q - \Delta^{(0)}_{i} / d_{\mathrm{eff}, i} > 0$ rearranging \eqref{eq:thm2-linear} yields $\log(1 / p^{(0)}_{i}(w)) \geq b_{\mathrm{eff}, i} [\log q - \Delta^{(0)}_{i} / d_{\mathrm{eff}, i}]_{+}$, establishing $p^{(0)}_{i}(w) \leq \bar{p}^{(0)}_{i}$ in \eqref{eq:cor-parent-cap}.
  Averaging the per-problem sandwich inequalities $\Pass_{i}@k \leq \DV_{i}@k \leq k p_{i}$ and $p_{i} \leq \Pass_{i}@k \leq \DV_{i}@k$ across $I \sim \Unif\{1, \ldots, Q\}$ yields
  \begin{equation}
    \Pass@k(R^{(0)}; w)
    \leq \DV@k(R^{(0)}; w)
    \leq k \, \mathbb{E}_{I}\left[ \bar{p}^{(0)}_{I} \right]
    < \mathbb{E}_{I}\left[ p^{(1)}_{I}(w) \right]
    \leq \Pass@k(R^{(1)}; w)
    \leq \DV@k(R^{(1)}; w).
    \label{eq:app-cor-part1}
  \end{equation}

  For~(ii), at $w = 1$ (and identically under any collision-free slow budget with $b_{\mathrm{eff}, i} = 0$), as $k \to \infty$, $\DV@k(R^{(\ell)}; 1)$ converges upward to $\frac{1}{Q} \sum_{i : p^{(\ell)}_{i}(1) > 0} |\supp(u^{(\ell)}_{i})|$, while Cauchy--Schwarz (or Proposition~\ref{prop:app-c2-envelope} as $k \to \infty$) enforces $|\supp(u^{(0)}_{i})| \geq (C^{(0)}_{2, i})^{-1}$.
  Condition \eqref{eq:cor-dv-reversal} therefore ensures that $\lim_{k \to \infty} [\DV@k(R^{(1)}; 1) - \DV@k(R^{(0)}; 1)] < 0$, guaranteeing reversal for all $k \geq k^{\star}_{\DV}$.
  For the $\Pass@k$ reversal criterion, Proposition~\ref{prop:three-tier} guarantees $\Pass_{i}@k$ is non-decreasing in $p_{i}$ for every $k \geq 1$, while on a finite $Q$-problem benchmark,
  \begin{equation}
    \lim_{k \to \infty} \left( \Pass@k(R^{(1)}; 1) - \Pass@k(R^{(0)}; 1) \right)
    = \frac{1}{Q} \left( |\mathcal{G}_{0}| - |\mathcal{L}_{0}| \right)
    < 0
    \iff
    |\mathcal{L}_{0}| > |\mathcal{G}_{0}|,
    \label{eq:cor-pass-reversal}
  \end{equation}
  where a strictly negative limit guarantees a finite-budget $\Pass@k$ crossover.
\end{proof}

\section{Proofs of Proposition~\ref{prop:rl-kl} and Theorem~\ref{thm:dynamics}}
\label{app:thm3}

\subsection{Proof of Proposition~\ref{prop:rl-kl}}
\label{app:thm3-part1}

This subsection proves Proposition~\ref{prop:rl-kl} along the regularization spectrum $\beta_{\mathrm{KL}} > 0 \to \beta_{\mathrm{KL}} \downarrow 0 \to \beta_{\mathrm{KL}} = 0$.

\begin{proof}[Proof of Proposition~\ref{prop:rl-kl}]
  We organize the proof into three stages along the regularization spectrum.

  \paragraph{Stage 1 ($\beta_{\mathrm{KL}} > 0$: Serial Gibbs Invariance and Parallel KL Ball).}
  Fix $\beta_{\mathrm{KL}} > 0$ and a full-support base reference $R^{(0)} \in \mathcal{P}_{\mathrm{par}}$ with validity $p^{(0)} = R^{(0)}(E) \in (0, 1)$ on $E \subsetneq \mathcal{V}^{n}$.
  Define the exponentially tilted Gibbs distribution over $\mathcal{V}^{n}$ by
  \begin{equation}
    R^{\star}_{\beta}(x)
    \coloneqq \frac{1}{Z_{\beta}} R^{(0)}(x) \exp\left( \frac{\ind\{x \in E\}}{\beta_{\mathrm{KL}}} \right)
    \qquad
    \left( x \in \mathcal{V}^{n} \right),
    \label{eq:app-thm3-gibbs}
  \end{equation}
  where $Z_{\beta} \coloneqq (1 - p^{(0)}) + p^{(0)} \exp(1 / \beta_{\mathrm{KL}})$ is the normalizing constant.

  Solving \eqref{eq:app-thm3-gibbs} for $\ind\{x \in E\}$ and substituting into $J_{\beta}(R)$ gives, for every $R \in \Delta(\mathcal{V}^{n})$,
  \begin{equation}
    J_{\beta}(R)
    = \beta_{\mathrm{KL}} \log Z_{\beta} - \beta_{\mathrm{KL}} \KL\bigl( R \parallel R^{\star}_{\beta} \bigr).
    \label{eq:app-thm3-gibbs-kl}
  \end{equation}

  Because $\beta_{\mathrm{KL}} > 0$ and the KL divergence vanishes if and only if its two arguments agree, \eqref{eq:app-thm3-gibbs-kl} is uniquely maximized over $\Delta(\mathcal{V}^{n})$ by $R^{\star}_{\beta}$.
  Under unconstrained sequential decoding ($w = 1$, $T = n$), conditioning \eqref{eq:app-thm3-gibbs} on $E$ cancels the common multiplicative factor across all valid sequences, giving, for every $x \in E$ and $\beta_{\mathrm{KL}} > 0$,
  \begin{equation}
    R^{\star}_{\beta}(x \mid E)
    = \frac{Z^{-1}_{\beta} R^{(0)}(x) \exp(1 / \beta_{\mathrm{KL}})}{Z^{-1}_{\beta} p^{(0)} \exp(1 / \beta_{\mathrm{KL}})}
    = R^{(0)}(x \mid E).
    \label{eq:thm3-kl-serial}
  \end{equation}

  Over the constrained parallel class $\mathcal{P}_{\mathrm{par}}$, any maximizer $R_{\beta} \in \mathcal{P}_{\mathrm{par}}$ dominates the feasible reference $R^{(0)} \in \mathcal{P}_{\mathrm{par}}$ and satisfies $R_{\beta}(E) \leq 1$, which implies
  \begin{equation*}
    \begin{aligned}
      p^{(0)}
      &= J_{\beta}\bigl( R^{(0)} \bigr)
      \leq R_{\beta}(E) - \beta_{\mathrm{KL}} \KL\bigl( R_{\beta} \parallel R^{(0)} \bigr) \\
      &\leq 1 - \beta_{\mathrm{KL}} \KL\bigl( R_{\beta} \parallel R^{(0)} \bigr).
    \end{aligned}
  \end{equation*}

  Rearranging this inequality for $\beta_{\mathrm{KL}} > 0$ yields \eqref{eq:thm3-kl-ball}.

  \paragraph{Stage 2 ($\beta_{\mathrm{KL}} \downarrow 0$: Coupled-Block Variational Sandwich and Limit Cluster Bounds).}
  Now fix a coupled block $F \subseteq \mathcal{V}^{J}$ with $|J| \geq 2$, $|F| \geq 2$, and $d_{\min}(F) \geq 2$, together with a full-support product reference $\nu^{(0)} = \bigotimes_{j \in J} \nu^{(0)}_{j}$.
  Because $\nu^{(0)}$ has full support on the finite space $\mathcal{V}^{J}$, the divergence $\KL(\nu \parallel \nu^{(0)})$ is bounded and continuous on the compact product simplex $\bigotimes_{j \in J} \Delta(\mathcal{V})$.
  Hence $J_{\beta, F}$ attains its maximum for every $\beta_{\mathrm{KL}} \geq 0$ and converges uniformly to $J_{0, F}$ as $\beta_{\mathrm{KL}} \downarrow 0$.

  Choose any prior-dominant valid tuple $y^{\star} \in \arg\max_{x \in F} \nu^{(0)}(x)$ and, for each $\beta_{\mathrm{KL}} > 0$, any product maximizer $\nu_{\beta} \in \arg\max_{\nu \in \bigotimes_{j \in J} \Delta(\mathcal{V})} J_{\beta, F}(\nu)$.
  Comparing $\nu_{\beta}$ against the feasible product Dirac $\delta_{y^{\star}} = \bigotimes_{j \in J} \delta_{y^{\star}_{j}}$ and applying $\nu_{\beta}(F) \leq 1$ produces
  \begin{equation}
    \begin{aligned}
      1 - \beta_{\mathrm{KL}} \log \frac{1}{\nu^{(0)}(y^{\star})}
      &= J_{\beta, F}(\delta_{y^{\star}})
      \leq \nu_{\beta}(F) - \beta_{\mathrm{KL}} \KL\bigl( \nu_{\beta} \parallel \nu^{(0)} \bigr) \\
      &\leq 1 - \beta_{\mathrm{KL}} \KL\bigl( \nu_{\beta} \parallel \nu^{(0)} \bigr).
    \end{aligned}
    \label{eq:app-thm3-kl-sandwich}
  \end{equation}

  Applying $\KL(\nu_{\beta} \parallel \nu^{(0)}) \geq 0$ to the first inequality and canceling $1$ across the outer terms of \eqref{eq:app-thm3-kl-sandwich} yields
  \begin{equation}
    1 - \nu_{\beta}(F)
    \leq \beta_{\mathrm{KL}} \log \frac{1}{\nu^{(0)}(y^{\star})},
    \qquad
    \KL\bigl( \nu_{\beta} \parallel \nu^{(0)} \bigr)
    \leq \log \frac{1}{\nu^{(0)}(y^{\star})}.
    \label{eq:app-thm3-kl-cluster}
  \end{equation}

  By compactness of $\bigotimes_{j \in J} \Delta(\mathcal{V})$, the maximizer family $\{\nu_{\beta}\}_{\beta_{\mathrm{KL}} > 0}$ admits cluster points as $\beta_{\mathrm{KL}} \downarrow 0$.
  Passing to the limit along any convergent subsequence $\nu_{\beta_{k}} \to \nu_{0}$ with $\beta_{k} \downarrow 0$ in \eqref{eq:app-thm3-kl-cluster} and using continuity of $\KL(\cdot \parallel \nu^{(0)})$ gives
  \begin{equation}
    J_{0, F}(\nu_{0})
    = \nu_{0}(F)
    = 1,
    \qquad
    \KL\bigl( \nu_{0} \parallel \nu^{(0)} \bigr)
    \leq \log \frac{1}{\nu^{(0)}(y^{\star})}.
    \label{eq:app-thm3-limit-pair}
  \end{equation}

  \paragraph{Stage 3 ($\beta_{\mathrm{KL}} = 0$: Non-Concave Dirac Boundary and Prior-Dominant Selection).}
  By the first identity in \eqref{eq:app-thm3-limit-pair}, every cluster point $\nu_{0}$ globally maximizes the $\beta_{\mathrm{KL}} = 0$ boundary objective $J_{0, F}(\nu) = \nu(F)$ over product laws.
  Every $x^{\star} \in F$ induces a product Dirac $\delta_{x^{\star}}$ achieving $J_{0, F}(\delta_{x^{\star}}) = 1$.
  Conversely, any product law $\nu = \bigotimes_{j \in J} \nu_{j}$ satisfying $J_{0, F}(\nu) = 1$ obeys the support inclusion
  \begin{equation*}
    \prod_{j \in J} \supp(\nu_{j})
    \subseteq F.
  \end{equation*}

  If some coordinate $j \in J$ admitted distinct tokens $v, v' \in \supp(\nu_{j})$, then fixing any $z_{-j} \in \prod_{\ell \neq j} \supp(\nu_{\ell})$ would place two tuples at Hamming distance $1$ inside $F$, contradicting $d_{\min}(F) \geq 2$.
  Therefore $|\supp(\nu_{j})| = 1$ for every $j \in J$, so the global maximizers of $J_{0, F}$ over product laws are exclusively single-mode Diracs:
  \begin{equation}
    \arg\max_{\nu \in \bigotimes_{j \in J} \Delta(\mathcal{V})} J_{0, F}(\nu)
    = \bigl\{ \delta_{x^{\star}} : x^{\star} \in F \bigr\}.
    \label{eq:app-thm3-dirac-argmax}
  \end{equation}

  Combining \eqref{eq:app-thm3-limit-pair} with \eqref{eq:app-thm3-dirac-argmax} forces every cluster point $\nu_{0}$ to take the form $\nu_{0} = \delta_{x^{\star}}$ for some $x^{\star} \in F$.
  Evaluating the divergence bound in \eqref{eq:app-thm3-limit-pair} at $\delta_{x^{\star}}$ yields
  \begin{equation*}
    \log \frac{1}{\nu^{(0)}(x^{\star})}
    = \KL\bigl( \delta_{x^{\star}} \parallel \nu^{(0)} \bigr)
    \leq \log \frac{1}{\nu^{(0)}(y^{\star})}.
  \end{equation*}

  Hence $\nu^{(0)}(x^{\star}) \geq \nu^{(0)}(y^{\star})$, which confirms $x^{\star} \in \arg\max_{x \in F} \nu^{(0)}(x)$ for every cluster point $\nu_{0}$.

  Finally, to verify strict non-concavity of $J_{0, F}$ over product laws, pick distinct $x, y \in F$ differing at some coordinate $j_{1} \in J$, and define the equal-weight marginal mixture
  \begin{equation*}
    \bar{\nu}
    \coloneqq \bigotimes_{j \in J} \left( \frac{1}{2} \delta_{x_{j}} + \frac{1}{2} \delta_{y_{j}} \right).
  \end{equation*}

  Because $d_{\min}(F) \geq 2$, for every $z_{-j_{1}} \in \prod_{\ell \neq j_{1}} \{x_{\ell}, y_{\ell}\}$ at most one of $(x_{j_{1}}, z_{-j_{1}})$ and $(y_{j_{1}}, z_{-j_{1}})$ belongs to $F$.
  Averaging over $z_{-j_{1}}$ under the marginal law of $\bar{\nu}$ gives
  \begin{equation}
    J_{0, F}(\bar{\nu})
    \leq \frac{1}{2}
    < 1
    = \frac{1}{2} J_{0, F}(\delta_{x}) + \frac{1}{2} J_{0, F}(\delta_{y}).
    \label{eq:app-thm3-nonconcave}
  \end{equation}

  The strict inequality in \eqref{eq:app-thm3-nonconcave} establishes strict non-concavity of $J_{0, F}$ over product laws.
\end{proof}

\subsection{Unanchored Sequence Policy-Gradient Flow and Finite-Batch Drift}
\label{app:thm3-drift}

Whereas the serial Gibbs optimum \eqref{eq:thm3-kl-serial} preserves $R^{(0)}(\cdot \mid E)$ for every $\beta_{\mathrm{KL}} > 0$, removing the KL anchor ($\beta_{\mathrm{KL}} = 0$) drives both continuous policy-gradient flow and finite-batch advantage updates toward single-mode concentration even without block factorization.

For nonempty $E \subsetneq \mathcal{V}^{n}$, consider a tabular sequence-level softmax surrogate parameterized by logits $\theta \in \mathbb{R}^{|\mathcal{V}^{n}|}$, with validity, conditional valid weights, and sequence collision index given by
\begin{equation}
  \begin{aligned}
    \pi_{\theta}(x)
    &\coloneqq \frac{e^{\theta_{x}}}{\sum_{x' \in \mathcal{V}^{n}} e^{\theta_{x'}}},
    \qquad
    p_{\theta}
    \coloneqq \pi_{\theta}(E) \in (0, 1), \\
    u_{x}
    &\coloneqq \frac{\pi_{\theta}(x)}{p_{\theta}}
    \quad (x \in E),
    \qquad
    C^{\mathrm{seq}}_{2}
    \coloneqq \sum_{x \in E} u^{2}_{x}.
  \end{aligned}
  \label{eq:app-thm3-seq-defs}
\end{equation}

For finite-batch on-policy optimization with $G \geq 1$ i.i.d.\ rollouts $X^{(1)}, \ldots, X^{(G)} \sim \pi_{\theta}$, step size $\gamma > 0$, and rollout advantages $\hat{A}_{j}$, consider the score update
\begin{equation}
  \Delta \theta_{x}
  \coloneqq \frac{\gamma}{G} \sum_{j = 1}^{G} \hat{A}_{j} \left( \ind\left\{ X^{(j)} = x \right\} - \pi_{\theta}(x) \right),
  \qquad
  r_{j}
  \coloneqq \ind\left\{ X^{(j)} \in E \right\},
  \label{eq:app-thm3-grpo-def}
\end{equation}
where $x \in \mathcal{V}^{n}$ indexes sequence logits and $r_{j} \in \{0, 1\}$ denotes the binary reward of rollout $j$.

\begin{proposition}[Unanchored Sequence Policy-Gradient Concentration and Finite-Batch Drift]
  \label{prop:app-pg-drift}
  Under the sequence-softmax parameterization \eqref{eq:app-thm3-seq-defs} at $\beta_{\mathrm{KL}} = 0$, the following hold.
  \begin{enumerate}[label=(\roman*),leftmargin=1.8em,topsep=0.25ex,itemsep=0.25ex]
    \item Along the continuous gradient flow $\dot{\theta}(t) = \nabla_{\theta} \pi_{\theta(t)}(E)$, writing $p(t) = p_{\theta(t)}$ and denoting the time-indexed conditional law and collision index by $u(t)$ and $C^{\mathrm{seq}}_{2}(t)$, the collision index increases monotonically via
    \begin{equation}
      \dot{C}^{\mathrm{seq}}_{2}(t)
      = 2 p(t) \bigl( 1 - p(t) \bigr) \Var_{u(t)}\bigl[ u_{X}(t) \bigr]
      \geq 0.
      \label{eq:thm3-pg-flow}
    \end{equation}
    Moreover, letting $A^{\star} = \arg\max_{x \in E} u_{x}(0)$ be the initial modal set, the trajectory satisfies $\lim_{t \to \infty} u(t) = \Unif(A^{\star})$ (reducing to $\delta_{x^{\star}}$ whenever $A^{\star} = \{x^{\star}\}$ is unique).

    \item Under the finite-batch update \eqref{eq:app-thm3-grpo-def}, both critic-baseline updates ($\hat{A}_{j} = r_{j} - v_{0}$ with $v_{0} < 1$ and $G \geq 1$, covering baseline REINFORCE and unclipped on-policy PPO) and group-centered GRPO ($\hat{A}_{j} = r_{j} - \frac{1}{G} \sum_{\ell = 1}^{G} r_{\ell}$ with $G \geq 2$) obey the mode-proportional expected drift
    \begin{equation}
      \mathbb{E}\left[ \Delta \theta_{x} \mid \theta \right]
      = \gamma \, c_{G} \, p_{\theta} (1 - p_{\theta}) u_{x}
      \qquad
      (\forall x \in E),
      \label{eq:app-thm3-grpo-drift}
    \end{equation}
    where $c_{G} = 1$ for critic-baseline updates and $c_{G} = (G - 1) / G$ for GRPO.
    Furthermore, at any symmetric tie $u_{x_{1}} = u_{x_{2}}$ with distinct $x_{1}, x_{2} \in E$, both families satisfy $\Pr(\Delta \theta_{x_{1}} > \Delta \theta_{x_{2}} \mid \theta) > 0$.
  \end{enumerate}
\end{proposition}

\begin{proof}
  For part~(i), differentiating $\pi_{\theta}(E)$ directly with respect to each coordinate logit gives
  \begin{equation}
    \nabla_{\theta_{x}} \pi_{\theta}(E)
    = \begin{cases}
      \pi_{\theta}(x) (1 - p_{\theta}) = p_{\theta} (1 - p_{\theta}) u_{x}, & x \in E, \\
      -\pi_{\theta}(x) p_{\theta}, & x \notin E.
    \end{cases}
    \label{eq:app-thm3-grad}
  \end{equation}

  Along the flow $\dot{\theta}(t) = \nabla_{\theta} \pi_{\theta(t)}(E)$, substituting \eqref{eq:app-thm3-grad} into the time derivatives of $\log(u_{x}(t) / u_{x'}(t))$ and $u_{x}(t)$ for $x, x' \in E$ yields
  \begin{equation}
    \begin{aligned}
      \frac{\diff}{\diff t} \log \frac{u_{x}(t)}{u_{x'}(t)}
      &= p(t) \bigl( 1 - p(t) \bigr) \bigl( u_{x}(t) - u_{x'}(t) \bigr), \\
      \dot{u}_{x}(t)
      &= p(t) \bigl( 1 - p(t) \bigr) u_{x}(t) \bigl( u_{x}(t) - C^{\mathrm{seq}}_{2}(t) \bigr).
    \end{aligned}
    \label{eq:app-thm3-udot}
  \end{equation}

  Differentiating $C^{\mathrm{seq}}_{2}(t) = \sum_{x \in E} u^{2}_{x}(t)$ and inserting the second identity in \eqref{eq:app-thm3-udot} directly yields \eqref{eq:thm3-pg-flow}:
  \begin{equation*}
    \begin{aligned}
      \dot{C}^{\mathrm{seq}}_{2}(t)
      &= 2 p(t) \bigl( 1 - p(t) \bigr) \left( \sum_{x \in E} u^{3}_{x}(t) - \bigl( C^{\mathrm{seq}}_{2}(t) \bigr)^{2} \right) \\
      &= 2 p(t) \bigl( 1 - p(t) \bigr) \Var_{u(t)}\bigl[ u_{X}(t) \bigr]
      \geq 0.
    \end{aligned}
  \end{equation*}

  To establish asymptotic convergence onto $A^{\star}$, evaluate $\dot{p}(t) = \| \nabla_{\theta} \pi_{\theta(t)}(E) \|^{2}_{2}$ using \eqref{eq:app-thm3-grad} together with $\sum_{x \in E} \pi^{2}_{\theta}(x) \leq p^{2}_{\theta}$ and $\sum_{y \notin E} \pi^{2}_{\theta}(y) \leq (1 - p_{\theta})^{2}$:
  \begin{equation}
    \begin{aligned}
      0
      < \dot{p}(t)
      &= \sum_{x \in E} \pi^{2}_{\theta(t)}(x) \bigl( 1 - p(t) \bigr)^{2} + \sum_{y \notin E} \pi^{2}_{\theta(t)}(y) p^{2}(t) \\
      &\leq 2 p^{2}(t) \bigl( 1 - p(t) \bigr)^{2}.
    \end{aligned}
    \label{eq:app-thm3-pdot}
  \end{equation}

  From \eqref{eq:app-thm3-pdot}, $p(t) \geq p(0) > 0$ and $\frac{\diff}{\diff t}[(1 - p(t))^{-1}] \leq 2 p^{2}(t) \leq 2$ for all $t \geq 0$.
  Integrating over $[0, t]$ yields
  \begin{equation}
    \begin{aligned}
      1 - p(t)
      &\geq \frac{1}{(1 - p(0))^{-1} + 2 t}, \\
      \int_{0}^{\infty} p(t) \bigl( 1 - p(t) \bigr) \, \diff t
      &= +\infty.
    \end{aligned}
    \label{eq:app-thm3-divergent-int}
  \end{equation}

  By uniqueness of solutions to the log-ratio equation in \eqref{eq:app-thm3-udot}, the ordering of $\{u_{z}(t)\}_{z \in E}$ is preserved for all $t \geq 0$, so every $x \in A^{\star}$ remains a maximizer with $u_{x}(t) = u_{z}(t)$ for all $z \in A^{\star}$ and $u_{x}(t) \geq 1 / |E|$.
  For any non-modal sequence $x' \in E \setminus A^{\star}$, the ratio $u_{x'}(t) / u_{x}(t)$ is non-increasing, which gives the uniform gap lower bound
  \begin{equation*}
    u_{x}(t) - u_{x'}(t)
    \geq \frac{1}{|E|} \left( 1 - \frac{u_{x'}(0)}{u_{x}(0)} \right)
    > 0.
  \end{equation*}

  Integrating the first equation of \eqref{eq:app-thm3-udot} against this positive gap and invoking the divergent integral in \eqref{eq:app-thm3-divergent-int} gives $u_{x'}(t) / u_{x}(t) \to 0$ for every $x' \in E \setminus A^{\star}$.
  Normalization over $E$ and equality on $A^{\star}$ force $\lim_{t \to \infty} u(t) = \Unif(A^{\star})$.

  For part~(ii), introduce the batch valid count and sequence multiplicity counts
  \begin{equation}
    M
    \coloneqq \sum_{j = 1}^{G} r_{j},
    \qquad
    N_{x}
    \coloneqq \sum_{j = 1}^{G} \ind\left\{ X^{(j)} = x \right\}
    \qquad
    \left( x \in E \right).
    \label{eq:app-thm3-counts}
  \end{equation}

  Under critic-baseline updates ($\hat{A}_{j} = r_{j} - v_{0}$ with $v_{0} < 1$ and $G \geq 1$, including unclipped on-policy PPO where the importance ratio equals $1$), the zero-mean identity $\mathbb{E}[\ind\{X^{(j)} = x\} - \pi_{\theta}(x) \mid \theta] = 0$ cancels $v_{0}$ in expectation, while $r_{j} \ind\{X^{(j)} = x\} = \ind\{X^{(j)} = x\}$ for $x \in E$.
  Evaluating the conditional expectation of \eqref{eq:app-thm3-grpo-def} for any $x \in E$ gives
  \begin{equation}
    \begin{aligned}
      \mathbb{E}\left[ \Delta \theta_{x} \mid \theta \right]
      &= \gamma \, \mathbb{E}\left[ r_{1} \bigl( \ind\{X^{(1)} = x\} - \pi_{\theta}(x) \bigr) \mid \theta \right] \\
      &= \gamma \, p_{\theta} (1 - p_{\theta}) u_{x},
    \end{aligned}
    \label{eq:app-thm3-ppo-drift}
  \end{equation}
  confirming \eqref{eq:app-thm3-grpo-drift} with $c_{G} = 1$.

  Under group-centered GRPO ($G \geq 2$ and $\hat{A}_{j} = r_{j} - M / G$), the centering identity $\sum_{j = 1}^{G} \hat{A}_{j} = 0$ eliminates the $-\pi_{\theta}(x) \sum_{j = 1}^{G} \hat{A}_{j}$ term identically inside \eqref{eq:app-thm3-grpo-def}.
  Using the counts in \eqref{eq:app-thm3-counts}, every $x \in E$ satisfies
  \begin{equation}
    \Delta \theta_{x}
    = \frac{\gamma}{G^{2}} N_{x} (G - M)
    = \frac{\gamma}{G^{2}} \sum_{j = 1}^{G} \sum_{\ell = 1}^{G} \ind\left\{ X^{(j)} = x \right\} (1 - r_{\ell}).
    \label{eq:app-thm3-grpo-expand}
  \end{equation}

  Every diagonal term $j = \ell$ in \eqref{eq:app-thm3-grpo-expand} vanishes because $X^{(j)} = x \in E$ forces $1 - r_{j} = 0$.
  Each of the $G (G - 1)$ independent off-diagonal pairs has expectation $\pi_{\theta}(x) (1 - p_{\theta}) = p_{\theta} (1 - p_{\theta}) u_{x}$, which yields \eqref{eq:app-thm3-grpo-drift} with $c_{G} = (G - 1) / G$.

  Finally, consider any symmetric tie $\pi_{\theta}(x_{1}) = \pi_{\theta}(x_{2})$ with distinct $x_{1}, x_{2} \in E$.
  Subtracting coordinates in \eqref{eq:app-thm3-grpo-def} cancels the common $-\pi_{\theta}(x) \sum_{j = 1}^{G} \hat{A}_{j}$ term in both families, yielding
  \begin{equation*}
    \Delta \theta_{x_{1}} - \Delta \theta_{x_{2}}
    = \begin{cases}
      \dfrac{\gamma (1 - v_{0})}{G} (N_{x_{1}} - N_{x_{2}}), & \text{critic baseline}, \\[1.0ex]
      \dfrac{\gamma (G - M)}{G^{2}} (N_{x_{1}} - N_{x_{2}}), & \text{GRPO}.
    \end{cases}
  \end{equation*}

  On the event $\{N_{x_{1}} = 1, M = 1\}$ (one draw of $x_{1}$ and $G - 1$ invalid draws, forcing $N_{x_{2}} = 0$), both differences are strictly positive because $1 - v_{0} > 0$ for critic-baseline updates and $G - M = G - 1 \geq 1$ for GRPO.
  Since $p_{\theta} \in (0, 1)$, this event occurs with strictly positive probability:
  \begin{equation*}
    \Pr\left( N_{x_{1}} = 1,\ M = 1 \mid \theta \right)
    = G \, p_{\theta} u_{x_{1}} (1 - p_{\theta})^{G - 1}
    > 0.
  \end{equation*}

  Hence $\Pr(\Delta \theta_{x_{1}} > \Delta \theta_{x_{2}} \mid \theta) > 0$ in both families.
\end{proof}

\subsection{Proof of Theorem~\ref{thm:dynamics}}
\label{app:thm3-part3}

This subsection decouples the token-wise self-distillation objective coordinate-wise, deriving the zero-penalty collision floor, strict finite-penalty sharpening, and the large-penalty marginal-mode Dirac limit.

\begin{proof}[Proof of Theorem~\ref{thm:dynamics}]
  Because $\nu = \bigotimes_{j \in J} \nu_{j}$ factorizes across coordinates, the token-wise self-distillation objective \eqref{eq:sec23-block-objs} separates into independent per-slot problems:
  \begin{gather}
    \mathcal{L}_{\mathrm{tok}}(\nu; P_{\mathrm{t}})
    = \frac{1}{|J|} \sum_{j \in J} \ell_{j}(\nu_{j}),
    \qquad
    \ell_{j}(\nu_{j})
    \coloneqq H(P_{j}, \nu_{j}) + \beta_{H} H(\nu_{j}),
    \label{eq:thm3-cfd-loss} \\
    P_{j}
    \coloneqq P_{\mathrm{t}, j},
    \qquad
    M_{j}
    \coloneqq \arg\max_{v \in \mathcal{V}} P_{j}(v),
    \nonumber
  \end{gather}
  where $\mathcal{M}_{\mathrm{t}} = \prod_{j \in J} M_{j}$.

  At $\beta_{H} = 0$, cross-entropy minimization in \eqref{eq:thm3-cfd-loss} yields $\nu^{\star}_{j} = P_{j}$ for every $j \in J$.
  Because $|\supp(P_{\mathrm{t}})| \geq 2$, $\supp(P_{\mathrm{t}}) \subseteq F$, and $d_{\min}(F) \geq 2$, at least two slots $j \in J$ have non-degenerate marginals with $H_{\infty}(P_{j}) > 0$.
  Applying the one-dimensional fiber bound \eqref{eq:app-thm1-step1} to $F$ under $\nu^{\star}$ gives $\nu^{\star}(F) \leq \max_{v \in \mathcal{V}} P_{j}(v)$ for every $j \in J$, and taking negative logarithms yields \eqref{eq:thm3-cfd-floor-main}:
  \begin{equation}
    \log \frac{1}{\nu^{\star}(F)}
    \geq \max_{j \in J} \left( -\log \max_{v \in \mathcal{V}} P_{\mathrm{t}, j}(v) \right)
    = \max_{j \in J} H_{\infty}(P_{\mathrm{t}, j})
    > 0.
    \label{eq:thm3-cfd-floor}
  \end{equation}

  Now consider $\beta_{H} > 0$, fix any slot $j \in J$, and let $\nu^{\star}_{j} \in \arg\min_{\nu_{j} \in \Delta(\mathcal{V})} \ell_{j}(\nu_{j})$.
  Comparing $\ell_{j}(\nu^{\star}_{j}) \leq \ell_{j}(P_{j}) = (1 + \beta_{H}) H(P_{j})$ and substituting $H(P_{j}, \nu^{\star}_{j}) = H(P_{j}) + \KL(P_{j} \parallel \nu^{\star}_{j})$ yields
  \begin{equation}
    \KL(P_{j} \parallel \nu^{\star}_{j})
    \leq \beta_{H} \bigl( H(P_{j}) - H(\nu^{\star}_{j}) \bigr).
    \label{eq:thm3-cfd-ent}
  \end{equation}

  Finiteness of $H(P_{j}, \nu^{\star}_{j})$ enforces $\supp(P_{j}) \subseteq \supp(\nu^{\star}_{j})$.
  Conversely, merging the entire mass $b = \nu^{\star}_{j}(v') > 0$ of any $v' \notin \supp(P_{j})$ into some $v_{\star} \in \supp(P_{j})$ with mass $a = \nu^{\star}_{j}(v_{\star}) > 0$ strictly lowers $-P_{j}(v_{\star}) \log \nu_{j}(v_{\star})$ and strictly lowers $H(\nu_{j})$ by strict subadditivity,
  \begin{equation*}
    -(a + b) \log(a + b)
    < -a \log a - b \log b,
  \end{equation*}
  establishing $\supp(\nu^{\star}_{j}) = \supp(P_{j})$.

  To establish the zero-entropy limit as $\beta_{H} \to \infty$, choose $v_{\max} \in M_{j}$ and define, for $\beta_{H} > 1$, the smoothed Dirac mixture
  \begin{equation*}
    \tilde{\nu}_{\beta}
    \coloneqq \left( 1 - \beta^{-1}_{H} \right) \delta_{v_{\max}} + \beta^{-1}_{H} \Unif\bigl( \supp(P_{j}) \bigr).
  \end{equation*}

  Optimality $\ell_{j}(\nu^{\star}_{j}) \leq \ell_{j}(\tilde{\nu}_{\beta})$ together with $H(P_{j}, \nu^{\star}_{j}) \geq H(P_{j})$ implies
  \begin{equation}
    \begin{aligned}
      0
      \leq H(\nu^{\star}_{j})
      &\leq \frac{H(P_{j}, \tilde{\nu}_{\beta}) - H(P_{j})}{\beta_{H}} + H(\tilde{\nu}_{\beta}) \\
      &= \mathcal{O}\left( \frac{\log \beta_{H}}{\beta_{H}} \right)
      \to 0,
    \end{aligned}
    \label{eq:app-thm3-ent-limit}
  \end{equation}
  proving the slotwise entropy limit in \eqref{eq:thm3-cfd-cluster}.

  Next, assume $P_{j}$ is non-uniform on its support, and pick $v_{1}, v_{2} \in \supp(P_{j})$ with $P_{j}(v_{1}) > P_{j}(v_{2}) > 0$.
  At $\nu_{j} = P_{j}$, the directional derivative along $e_{v_{1}} - e_{v_{2}}$ equals
  \begin{equation}
    \left. \frac{\diff}{\diff \varepsilon} \ell_{j}\bigl( P_{j} + \varepsilon (e_{v_{1}} - e_{v_{2}}) \bigr) \right|_{\varepsilon = 0}
    = -\beta_{H} \log \frac{P_{j}(v_{1})}{P_{j}(v_{2})}
    < 0.
    \label{eq:app-thm3-dir-deriv}
  \end{equation}

  The negative derivative in \eqref{eq:app-thm3-dir-deriv} forces $\nu^{\star}_{j} \neq P_{j}$, so $\KL(P_{j} \parallel \nu^{\star}_{j}) > 0$, and \eqref{eq:thm3-cfd-ent} yields $H(\nu^{\star}_{j}) < H(P_{j})$.
  Exchanging the coordinates of $\nu^{\star}_{j}$ on $v_{1}$ and $v_{2}$ defines $\nu^{\mathrm{swap}}_{j}$ with $H(\nu^{\mathrm{swap}}_{j}) = H(\nu^{\star}_{j})$ and loss difference
  \begin{equation*}
    \ell_{j}\bigl( \nu^{\mathrm{swap}}_{j} \bigr) - \ell_{j}(\nu^{\star}_{j})
    = \bigl( P_{j}(v_{1}) - P_{j}(v_{2}) \bigr) \log \frac{\nu^{\star}_{j}(v_{1})}{\nu^{\star}_{j}(v_{2})}.
  \end{equation*}

  Optimality $\ell_{j}(\nu^{\star}_{j}) \leq \ell_{j}(\nu^{\mathrm{swap}}_{j})$ and $P_{j}(v_{1}) > P_{j}(v_{2})$ enforce $\nu^{\star}_{j}(v_{1}) \geq \nu^{\star}_{j}(v_{2}) > 0$.
  In the relative interior $\ri(\Delta(\supp(P_{j})))$, first-order stationarity requires a Lagrange multiplier $\mu \in \mathbb{R}$ satisfying
  \begin{equation}
    -\frac{P_{j}(v)}{\nu^{\star}_{j}(v)} - \beta_{H} \bigl( \log \nu^{\star}_{j}(v) + 1 \bigr)
    = \mu
    \qquad
    \bigl( \forall v \in \supp(P_{j}) \bigr).
    \label{eq:app-thm3-kkt}
  \end{equation}

  In \eqref{eq:app-thm3-kkt}, equality $\nu^{\star}_{j}(v_{1}) = \nu^{\star}_{j}(v_{2})$ would contradict $P_{j}(v_{1}) > P_{j}(v_{2})$, so $\nu^{\star}_{j}(v_{1}) > \nu^{\star}_{j}(v_{2})$.
  Subtracting \eqref{eq:app-thm3-kkt} at $v_{1}$ and $v_{2}$ establishes \eqref{eq:thm3-cfd-amp}:
  \begin{equation}
    \frac{P_{j}(v_{1})}{\nu^{\star}_{j}(v_{1})} - \frac{P_{j}(v_{2})}{\nu^{\star}_{j}(v_{2})}
    = \beta_{H} \log \frac{\nu^{\star}_{j}(v_{2})}{\nu^{\star}_{j}(v_{1})}
    < 0
    \implies
    \frac{\nu^{\star}_{j}(v_{1})}{\nu^{\star}_{j}(v_{2})}
    > \frac{P_{j}(v_{1})}{P_{j}(v_{2})}.
    \label{eq:app-thm3-kkt-ratio}
  \end{equation}

  Finally, for any cluster point $\bar{\nu} = \bigotimes_{j \in J} \bar{\nu}_{j}$ of $\arg\min_{\nu} \mathcal{L}_{\mathrm{tok}}(\nu; P_{\mathrm{t}})$ as $\beta_{H} \to \infty$, continuity of $H$ and \eqref{eq:app-thm3-ent-limit} enforce $H(\bar{\nu}_{j}) = 0$, so $\bar{\nu}_{j} = \delta_{v^{\star}_{j}}$ for some $v^{\star}_{j} \in \supp(P_{j})$.
  Whenever $M_{j} = \supp(P_{j})$, $v^{\star}_{j} \in M_{j}$ holds immediately, whereas for $M_{j} \subsetneq \supp(P_{j})$, every $v \in \supp(P_{j}) \setminus M_{j}$ and $v_{\max} \in M_{j}$ obey $\nu^{\star}_{j}(v_{\max}) > \nu^{\star}_{j}(v)$ and hence $\nu^{\star}_{j}(v) < \frac{1}{2}$ for all $\beta_{H} > 0$, forcing $v^{\star}_{j} \in M_{j}$ and $\bar{\nu} = \delta_{x^{\star}}$ with $x^{\star} \in \mathcal{M}_{\mathrm{t}}$ in \eqref{eq:thm3-cfd-cluster}.
\end{proof}

\section{Proof of Proposition~\ref{prop:escape}}
\label{app:prop3}

\subsection{Proof of Proposition~\ref{prop:escape}(i)}
\label{app:prop3-part1}

This subsection establishes the minimal latent coordination threshold of Proposition~\ref{prop:escape}(i) on general valid sets and $[n, r]_{q}$ linear codes.

\begin{proof}[Proof of Proposition~\ref{prop:escape}(i)]
  We organize the proof into three stages: establishing a multiplicative zero-error support recursion, deriving general latent-resource lower bounds, and constructing an attaining coset-basis policy on linear codes.

  \paragraph{Stage 1 (Multiplicative support recursion).}
  For any complete $T$-round strategy with per-round latent bounds $\ell_{1}, \ldots, \ell_{T} \in \mathbb{Z}_{+}$ and any positive-probability history $h$ entering round $s \in \{1, \ldots, T + 1\}$, define the suffix latent budget and active latent support:
  \begin{equation*}
    L_{s}
    \coloneqq \prod_{s' = s}^{T} \ell_{s'},
    \qquad
    \mathcal{Z}_{s}(h)
    \coloneqq \supp R(Z_{s} \mid H_{s} = h),
  \end{equation*}
  with the empty-product convention $L_{T + 1} \coloneqq 1$, so that $L_{1} = L$ and $|\mathcal{Z}_{s}(h)| \leq \ell_{s}$ for every $s \leq T$.
  Under zero-error validity ($p = 1$), we prove by backward induction on remaining rounds $t' \in \{0, \ldots, T\}$ with $s = T - t' + 1$ that every positive-probability history $h$ satisfies
  \begin{equation}
    \left| \supp R(X \in \cdot \mid H_{s} = h) \right|
    \leq L_{s} \, \Gamma\bigl( \bar{x}(h),\ t' \bigr).
    \label{eq:app-prop3-supp-ind}
  \end{equation}

  At the boundary $U(\bar{x}(h)) = \varnothing$ or $t' = 0$, the remaining sequence is fixed to $\bar{x}(h)$, so zero-error validity and $L_{s} \geq 1$ give
  \begin{equation*}
    \left| \supp R(X \in \cdot \mid H_{s} = h) \right|
    = \ind\bigl\{ \bar{x}(h) \in E \bigr\}
    = \Gamma\bigl( \bar{x}(h),\ t' \bigr)
    \leq L_{s} \, \Gamma\bigl( \bar{x}(h),\ t' \bigr).
  \end{equation*}

  Now assume $t' \geq 1$ and $U(\bar{x}(h)) \neq \varnothing$, and suppose \eqref{eq:app-prop3-supp-ind} holds at $t' - 1$.
  For each active latent draw $z \in \mathcal{Z}_{s}(h)$, the completeness rule selects a deterministic block $I(z) \coloneqq \phi_{s}(h, z) \in \mathcal{I}(\bar{x}(h), t')$.
  Conditional factorization and zero-error validity restrict the round-$s$ block support to a valid Cartesian rectangle:
  \begin{equation}
    \supp R_{s}\bigl( X_{I(z)} \in \cdot \mid H_{s} = h,\ Z_{s} = z \bigr)
    = \prod_{j \in I(z)} A^{(z)}_{j}
    \subseteq F\bigl( \bar{x}(h),\ I(z) \bigr).
    \label{eq:app-prop3-rect-step}
  \end{equation}

  Writing $h'(z, x_{I(z)}) \coloneqq (h, z, I(z), x_{I(z)})$ for the successor history, taking a union bound over $z \in \mathcal{Z}_{s}(h)$ and $x_{I(z)} \in \prod_{j \in I(z)} A^{(z)}_{j}$, applying the inductive hypothesis \eqref{eq:app-prop3-supp-ind} at $(s + 1, t' - 1)$, and invoking the rectangle-tree recursion \eqref{eq:gamma-dp} together with \eqref{eq:app-prop3-rect-step} yield
  \begin{align}
    \left| \supp R(X \in \cdot \mid H_{s} = h) \right|
    &\leq \sum_{z \in \mathcal{Z}_{s}(h)} \sum_{x_{I(z)} \in \prod_{j \in I(z)} A^{(z)}_{j}}
      \left| \supp R\bigl( X \in \cdot \mid H_{s + 1} = h'(z, x_{I(z)}) \bigr) \right| \nonumber \\
    &\leq \sum_{z \in \mathcal{Z}_{s}(h)} L_{s + 1}
      \sum_{x_{I(z)} \in \prod_{j \in I(z)} A^{(z)}_{j}}
      \Gamma\bigl( \bar{x}(h) \cup (I(z), x_{I(z)}),\ t' - 1 \bigr) \nonumber \\
    &\leq |\mathcal{Z}_{s}(h)| \, L_{s + 1} \, \Gamma\bigl( \bar{x}(h),\ t' \bigr)
    \leq L_{s} \, \Gamma\bigl( \bar{x}(h),\ t' \bigr).
    \label{eq:app-prop3-supp-chain}
  \end{align}

  Evaluating \eqref{eq:app-prop3-supp-ind} via \eqref{eq:app-prop3-supp-chain} at $(s, t', h) = (1, T, \varnothing)$ yields $|\supp R| \leq L \, \Gamma_{0}$.
  In particular, across $\mathcal{P}_{\mathrm{par}}$ ($L = 1$), any positive sampling temperature $\tau > 0$ preserves per-slot support and keeps $L = 1$, so $|\supp R| \leq \Gamma_{0} < |E|$ whenever $\Gamma_{0} < |E|$, ruling out $(p = 1, \Delta = 0)$.

  \paragraph{Stage 2 (General latent-resource lower bounds).}
  Now suppose a strategy achieves $(p = 1, \Delta = 0)$, so that $P^{+} = R = \Unif(E)$, $|\supp R| = |E|$, and $H_{+}(X) = \log |E|$.
  Under the causal randomized action-table decomposition \eqref{eq:app-thm2-action-marginal}--\eqref{eq:app-thm2-action-table}, every realized table $\xi$ induces a deterministic-schedule $L = 1$ policy $(\phi_{\xi}, P_{\xi})$ (since $p = 1$ yields $P^{+} = R$, preserving conditional slot factorization of $R_{s}$) satisfying $P_{\xi}(E) = 1$, hence $|\supp P_{\xi}| \leq \Gamma_{0}$ and $H(P_{\xi}) \leq \log \Gamma_{0}$.
  Combining the entropy identity with the support bound from Stage~1 yields
  \begin{equation}
    \log |E| - C_{+}
    = H_{+}(X) - C_{+}
    = \mathbb{E}_{\xi}\left[ H(P_{\xi}) \right]
    \leq \log \Gamma_{0},
    \qquad
    |E|
    = |\supp R|
    \leq L \, \Gamma_{0}.
    \label{eq:app-prop3-ent-gap}
  \end{equation}

  Rearranging \eqref{eq:app-prop3-ent-gap} and using integrality of $L$ gives the general necessity bounds
  \begin{equation}
    C_{+} \geq \log \frac{|E|}{\Gamma_{0}},
    \qquad
    L \geq \left\lceil \frac{|E|}{\Gamma_{0}} \right\rceil.
    \label{eq:prop3-latent-nec}
  \end{equation}

  \paragraph{Stage 3 (Exact minimum on linear codes).}
  On any $[n, r]_{q}$ linear code ($1 \leq r \leq n$) with $d_{\mathrm{eff}} > 0$, substituting $|E| = q^{r}$ and $\Gamma_{0} = q^{r - d_{\mathrm{eff}}}$ from Theorem~\ref{thm:capacity}(i) into \eqref{eq:prop3-latent-nec} yields
  \begin{equation}
    C_{+}
    \geq \log \frac{q^{r}}{q^{r - d_{\mathrm{eff}}}}
    = d_{\mathrm{eff}} \log q,
    \qquad
    L
    \geq \frac{q^{r}}{q^{r - d_{\mathrm{eff}}}}
    = q^{d_{\mathrm{eff}}}.
    \label{eq:app-prop3-linear-lb}
  \end{equation}

  To construct an attaining policy, pick an optimal path $\pi^{\star} = (I^{\star}_{1}, \ldots, I^{\star}_{T}) \in \Pi$ achieving $d_{\mathrm{eff}}$ in the contracted matroid partition \eqref{eq:matroid-partition}--\eqref{eq:matroid-rank-sum}, set $O^{\star}_{s} \coloneqq \bigsqcup_{s' < s} I^{\star}_{s'}$, and choose a basis $B_{s} \subseteq J_{s}(\pi^{\star})$ of the contracted core $\mathcal{M}_{\mid O^{\star}_{s}}|_{J_{s}(\pi^{\star})}$ at each round $s$.
  The rank counts and non-basis closure slots $D_{s}$ satisfy
  \begin{equation}
    \sum_{s = 1}^{T} f_{s}(\pi^{\star})
    = r - d_{\mathrm{eff}},
    \qquad
    \sum_{s = 1}^{T} |B_{s}|
    = \sum_{s = 1}^{T} d_{s}(\pi^{\star})
    = d_{\mathrm{eff}},
    \qquad
    D_{s}
    \coloneqq I^{0}_{s}(\pi^{\star}) \sqcup \bigl( J_{s}(\pi^{\star}) \setminus B_{s} \bigr).
    \label{eq:app-prop3-path-split}
  \end{equation}

  Because $I^{\mathrm{f}}_{s}(\pi^{\star})$ consists of coloops of $\mathcal{M}_{\mid O^{\star}_{s}}|_{I^{\star}_{s}}$, the set $B_{s} \sqcup I^{\mathrm{f}}_{s}(\pi^{\star})$ forms a basis of $\mathcal{M}_{\mid O^{\star}_{s}}|_{I^{\star}_{s}}$ and $\rk_{\mid O^{\star}_{s}}(B_{s} \sqcup D_{s}) = |B_{s}|$.
  Hence each coordinate $j \in D_{s}$ is determined on $E$ by a unique affine map $\psi_{s, j}(X_{O^{\star}_{s}}, X_{B_{s}})$ independent of $X_{I^{\mathrm{f}}_{s}(\pi^{\star})}$, and the disjoint union
  \begin{equation}
    B^{\star}
    \coloneqq B_{\mathrm{lat}} \sqcup B_{\mathrm{free}},
    \qquad
    B_{\mathrm{lat}}
    \coloneqq \bigsqcup_{s = 1}^{T} B_{s},
    \qquad
    B_{\mathrm{free}}
    \coloneqq \bigsqcup_{s = 1}^{T} I^{\mathrm{f}}_{s}(\pi^{\star}),
    \label{eq:app-prop3-basis-union}
  \end{equation}
  has cardinality $|B^{\star}| = d_{\mathrm{eff}} + (r - d_{\mathrm{eff}}) = r$ by \eqref{eq:app-prop3-path-split}, defining a linear bijection $\Psi \colon \mathbb{F}^{B^{\star}}_{q} \xrightarrow{\sim} E$.

  Set latent budgets $(\ell_{1}, \ell_{2}, \ldots, \ell_{T}) = (q^{d_{\mathrm{eff}}}, 1, \ldots, 1)$, so $L = q^{d_{\mathrm{eff}}}$.
  Before round~$1$, draw $Z_{1} = (Z_{1, j})_{j \in B_{\mathrm{lat}}} \sim \Unif(\mathbb{F}^{B_{\mathrm{lat}}}_{q})$ (which remains observable in $H_{s}$ for all $s \geq 2$) and set $Z_{s} \equiv \bot$ for $s \geq 2$.
  At each round $s \in \{1, \ldots, T\}$, commit $I^{\star}_{s}$ using the factorized slot kernels
  \begin{equation}
    R_{s, j}(x_{j} \mid H_{s}, Z_{s})
    \coloneqq
    \begin{cases}
      \ind\bigl\{ x_{j} = Z_{1, j} \bigr\}, & j \in B_{s}, \\[0.35ex]
      q^{-1} \, \ind\bigl\{ x_{j} \in \mathbb{F}_{q} \bigr\}, & j \in I^{\mathrm{f}}_{s}(\pi^{\star}), \\[0.35ex]
      \ind\bigl\{ x_{j} = \psi_{s, j}(X_{O^{\star}_{s}}, Z_{1}|_{B_{s}}) \bigr\}, & j \in D_{s}.
    \end{cases}
    \label{eq:app-prop3-coset-kernel}
  \end{equation}

  Multiplying \eqref{eq:app-prop3-coset-kernel} across rounds sets $X_{B_{\mathrm{lat}}} = Z_{1}$, draws $X_{B_{\mathrm{free}}} \sim \Unif(\mathbb{F}^{B_{\mathrm{free}}}_{q})$ independently, and reconstructs $X = \Psi(X_{B_{\mathrm{lat}}}, X_{B_{\mathrm{free}}}) \in E$ deterministically via the bijection \eqref{eq:app-prop3-basis-union}.
  Consequently, the induced sequence law $R$ and cumulative coordination capacity $C_{+}$ satisfy
  \begin{equation}
    \begin{gathered}
      R(X = x)
      = q^{-d_{\mathrm{eff}}} \, q^{-(r - d_{\mathrm{eff}})} \, \ind\{x \in E\}
      = q^{-r} \, \ind\{x \in E\}, \\
      C_{+}
      = I_{+}(X; Z_{1} \mid H_{1}) + \sum_{s = 2}^{T} I_{+}(X; \bot \mid H_{s})
      = H_{+}(Z_{1}) - H_{+}(Z_{1} \mid X_{B_{\mathrm{lat}}})
      = d_{\mathrm{eff}} \log q,
    \end{gathered}
    \label{eq:app-prop3-coset-eval}
  \end{equation}
  yielding $(p = 1, \Delta = 0)$ with $C_{+} = d_{\mathrm{eff}} \log q$ and $L = q^{d_{\mathrm{eff}}}$.
  Combining \eqref{eq:app-prop3-linear-lb} and \eqref{eq:app-prop3-coset-eval} proves \eqref{eq:prop3-latent-linear}.
\end{proof}

\subsection{Proof of Proposition~\ref{prop:escape}(ii)}
\label{app:prop3-part2}

This subsection formalizes the branching-closure partition condition and proves the boundary-aware scheduling results of Proposition~\ref{prop:escape}(ii).

A partition $\{1, \ldots, n\} = S_{\mathrm{br}} \sqcup S_{\mathrm{cl}}$ with $r_{\mathrm{br}} \coloneqq |S_{\mathrm{br}}| \geq 2$ and $S_{\mathrm{cl}} \neq \varnothing$ satisfies the branching-closure property on $E \subseteq \mathcal{V}^{n}$ when two conditions hold:
\begin{enumerate}[label=\textup{(\alph*)},leftmargin=1.9em,itemsep=0.25ex,topsep=0.3ex]
  \item There exists a deterministic closure map $g_{\mathrm{cl}} \colon \pr_{S_{\mathrm{br}}}(E) \to \mathcal{V}^{S_{\mathrm{cl}}}$ such that every valid sequence decomposes uniquely as
  \begin{equation}
    E
    = \bigl\{ x \in \mathcal{V}^{n} : x_{S_{\mathrm{br}}} \in \pr_{S_{\mathrm{br}}}(E),\ x_{S_{\mathrm{cl}}} = g_{\mathrm{cl}}(x_{S_{\mathrm{br}}}) \bigr\}.
    \label{eq:prop3-closure-map}
  \end{equation}

  \item For every valid partial assignment $\bar{x}$ on a proper branching subset $O \subsetneq S_{\mathrm{br}}$ and every multi-token block $I \subseteq U(\bar{x})$ with $|I| \geq 2$ and $I \cap (S_{\mathrm{br}} \setminus O) \neq \varnothing$, the largest contained rectangle obeys
  \begin{equation}
    \Rect\bigl( F(\bar{x}, I) \bigr)
    \coloneqq \max\left\{ \prod_{j \in I} |A_{j}| : \prod_{j \in I} A_{j} \subseteq F(\bar{x}, I) \right\}
    < \left| F(\bar{x}, I) \right|.
    \label{eq:prop3-rect-gap}
  \end{equation}
\end{enumerate}

\begin{proof}[Proof of Proposition~\ref{prop:escape}(ii)]
  We organize the proof into three stages: establishing the MDS round-budget equivalence, proving zero-error full-coverage attainability of \texttt{SE-PT}, and deriving the strict support drop and round-count lower bound.

  \paragraph{Stage 1 (MDS round-budget equivalence).}
  On an $[n, r]_{q}$ MDS code with step budget $(T, w)$ and $t = \lceil r / w \rceil$, recall $b = [n - r - (T - t) w]_{+}$ and Theorem~\ref{thm:capacity}(i) ($\Gamma_{0} = q^{r - d_{\mathrm{eff}}}$, with $d_{\mathrm{eff}} = 0 \iff b = 0$).
  Applying integrality of $T - t$ gives the equivalence chain
  \begin{equation}
    \begin{aligned}
      \exists\, R \in \mathcal{P}_{\mathrm{par}} : (p = 1,\ \Delta = 0)
      &\iff \Gamma_{0} = q^{r}
      \iff b = 0 \\
      &\iff (T - t) w \geq n - r
      \iff T \geq \left\lceil \frac{r}{w} \right\rceil + \left\lceil \frac{n - r}{w} \right\rceil.
    \end{aligned}
    \label{eq:app-prop3-mds-iff}
  \end{equation}

  In \eqref{eq:app-prop3-mds-iff}, the final equivalence holds because $(T - t) \in \mathbb{Z}$ satisfies $(T - t) w \geq n - r$ if and only if $T - t \geq \lceil (n - r) / w \rceil$, completing the MDS claim.

  \paragraph{Stage 2 (Attainability of \texttt{SE-PT}).}
  Fix a branching-closure partition $(S_{\mathrm{br}}, S_{\mathrm{cl}})$ obeying \eqref{eq:prop3-closure-map}--\eqref{eq:prop3-rect-gap}.
  Enumerate $S_{\mathrm{br}} = \{j_{1}, \ldots, j_{r_{\mathrm{br}}}\}$, set $T_{\mathrm{cl}} \coloneqq \lceil |S_{\mathrm{cl}}| / w \rceil$ and $T \coloneqq r_{\mathrm{br}} + T_{\mathrm{cl}}$, and partition $S_{\mathrm{cl}} = \bigsqcup_{m = 1}^{T_{\mathrm{cl}}} C_{m}$ into disjoint closure blocks satisfying $1 \leq |C_{m}| \leq w$.
  Define the $L = 1$ \texttt{SE-PT} policy over $P^{\star} \coloneqq \Unif(E)$ by choosing block $I_{s} = \{j_{s}\}$ for $1 \leq s \leq r_{\mathrm{br}}$ and $I_{r_{\mathrm{br}} + m} = C_{m}$ for $1 \leq m \leq T_{\mathrm{cl}}$, with round kernels
  \begin{equation}
    R_{s}(X_{I_{s}} = x_{I_{s}} \mid H_{s})
    \coloneqq
    \begin{cases}
      P^{\star}\bigl( X_{j_{s}} = x_{j_{s}} \mid X_{j_{1}}, \ldots, X_{j_{s - 1}} \bigr), & 1 \leq s \leq r_{\mathrm{br}}, \\[0.35ex]
      \bigotimes_{j \in C_{m}} \ind\bigl\{ x_{j} = [g_{\mathrm{cl}}(X_{S_{\mathrm{br}}})]_{j} \bigr\}, & s = r_{\mathrm{br}} + m,\ 1 \leq m \leq T_{\mathrm{cl}}.
    \end{cases}
    \label{eq:app-prop3-sept-kernel}
  \end{equation}

  In \eqref{eq:app-prop3-sept-kernel}, rounds $1, \ldots, r_{\mathrm{br}}$ commit single slots (trivially factorized, hence $L = 1$), and rounds $r_{\mathrm{br}} + 1, \ldots, T$ commit deterministic Dirac products once $X_{S_{\mathrm{br}}} \in \pr_{S_{\mathrm{br}}}(E)$ is revealed.
  Applying the chain rule and \eqref{eq:prop3-closure-map} yields
  \begin{equation}
    R(X = x)
    = \left( \prod_{s = 1}^{r_{\mathrm{br}}} P^{\star}\bigl( X_{j_{s}} = x_{j_{s}} \mid X_{j_{1}}, \ldots, X_{j_{s - 1}} \bigr) \right)
      \ind\bigl\{ x_{S_{\mathrm{cl}}} = g_{\mathrm{cl}}(x_{S_{\mathrm{br}}}) \bigr\}
    = P^{\star}(X = x)
    = \frac{\ind\{x \in E\}}{|E|},
    \label{eq:app-prop3-sept-law}
  \end{equation}
  confirming that \texttt{SE-PT} attains $(p = 1, \Delta = 0)$ in $T = r_{\mathrm{br}} + \lceil |S_{\mathrm{cl}}| / w \rceil$ rounds within $\mathcal{P}_{\mathrm{par}}$.

  \paragraph{Stage 3 (Strict support loss and round minimality).}
  Fix any $L = 1$ complete schedule $\phi \in \Phi$ and any reachable valid partial assignment $\bar{x}$ on $O \coloneqq \dom(\bar{x})$ with remaining rounds $t' \geq 1$ and selected block $I = \phi_{T - t' + 1}(\bar{x}) \subseteq U(\bar{x})$.
  Because the valid continuations $E(\bar{x})$ partition across block projections $F(\bar{x}, I)$, backward induction on \eqref{eq:gamma-dp} yields
  \begin{equation}
    \Gamma_{\phi}(\bar{x}, t')
    = \max_{\prod_{j \in I} A_{j} \subseteq F(\bar{x}, I)}
      \sum_{x_{I} \in \prod_{j \in I} A_{j}} \Gamma_{\phi}\bigl( \bar{x} \cup (I, x_{I}),\ t' - 1 \bigr)
    \leq \sum_{x_{I} \in F(\bar{x}, I)} \left| E\bigl( \bar{x} \cup (I, x_{I}) \bigr) \right|
    = |E(\bar{x})|,
    \label{eq:app-prop3-gamma-ub}
  \end{equation}
  with the base case $\Gamma_{\phi}(\bar{x}, t') = \ind\{\bar{x} \in E\} = |E(\bar{x})|$ at $U(\bar{x}) = \varnothing$.

  Now suppose $\phi$ reaches a valid partial assignment $\bar{x}$ on a proper subset $O_{s} \subsetneq S_{\mathrm{br}}$ at round $s$ ($t' = T - s + 1$) and selects a multi-token block $I_{s} = \phi_{s}(\bar{x})$ satisfying $|I_{s}| \geq 2$ and $I_{s} \cap (S_{\mathrm{br}} \setminus O_{s}) \neq \varnothing$.
  Every continuation $x_{I_{s}} \in F(\bar{x}, I_{s})$ satisfies $|E(\bar{x} \cup (I_{s}, x_{I_{s}}))| \geq 1$, so for any contained rectangle $\prod_{j \in I_{s}} A_{j} \subseteq F(\bar{x}, I_{s})$, applying \eqref{eq:app-prop3-gamma-ub} to the omitted valid continuations and invoking \eqref{eq:prop3-rect-gap} give
  \begin{align}
    \Gamma_{\phi}(\bar{x}, T - s + 1)
    &\leq \max_{\prod_{j \in I_{s}} A_{j} \subseteq F(\bar{x}, I_{s})}
      \left( |E(\bar{x})| - \sum_{x_{I_{s}} \in F(\bar{x}, I_{s}) \setminus \prod_{j \in I_{s}} A_{j}} \left| E\bigl( \bar{x} \cup (I_{s}, x_{I_{s}}) \bigr) \right| \right) \nonumber \\
    &\leq |E(\bar{x})| - \Bigl( \bigl| F(\bar{x}, I_{s}) \bigr| - \Rect\bigl( F(\bar{x}, I_{s}) \bigr) \Bigr)
    < |E(\bar{x})|.
    \label{eq:app-prop3-strict-drop}
  \end{align}

  Propagating \eqref{eq:app-prop3-strict-drop} backward along the positive-probability path to $\bar{x}$ via \eqref{eq:app-prop3-gamma-ub} yields $\Gamma_{\phi}(\varnothing, T) < |E|$, which excludes $(p = 1, \Delta = 0)$ by Stage~1 of Proposition~\ref{prop:escape}(i).
  In particular, under \texttt{PE-ST} with $w \geq 2$ and $r_{\mathrm{br}} \geq 2$, round~$1$ starts at $O_{1} = \varnothing \subsetneq S_{\mathrm{br}}$ and commits $|I_{1}| = \min\{w, r_{\mathrm{br}}\} \geq 2$ slots inside $S_{\mathrm{br}}$, so \eqref{eq:app-prop3-strict-drop} enforces $\Gamma_{\mathrm{PE\text{-}ST}}(\varnothing, T) < |E|$.

  Finally, consider any prefix-before-suffix schedule $\phi \in \Phi$ attaining $(p = 1, \Delta = 0)$ (equivalently $\Gamma_{\phi}(\varnothing, T) = |E|$), which reveals $S_{\mathrm{br}}$ across $T_{\mathrm{br}}(\phi)$ rounds before revealing $S_{\mathrm{cl}}$ across $T_{\mathrm{cl}}(\phi)$ rounds.
  By \eqref{eq:app-prop3-strict-drop}, every branching round must commit $|I_{s}| = 1$ token, while each closure round commits at most $w$ tokens, giving
  \begin{equation}
    T_{\mathrm{br}}(\phi)
    = r_{\mathrm{br}},
    \qquad
    T_{\mathrm{cl}}(\phi)
    \geq \left\lceil \frac{|S_{\mathrm{cl}}|}{w} \right\rceil,
    \qquad
    T
    = T_{\mathrm{br}}(\phi) + T_{\mathrm{cl}}(\phi)
    \geq r_{\mathrm{br}} + \left\lceil \frac{|S_{\mathrm{cl}}|}{w} \right\rceil.
    \label{eq:app-prop3-round-lb}
  \end{equation}

  Comparing \eqref{eq:app-prop3-sept-law} and \eqref{eq:app-prop3-round-lb} establishes that \texttt{SE-PT} achieves the minimal round count \eqref{eq:prop3-sept-rounds} among all prefix-before-suffix schedules in $\mathcal{P}_{\mathrm{par}}$.
\end{proof}

\section{Experimental Protocol and Supplementary Empirical Results}
\label{app:empirical}

\subsection{Canonicalization Hierarchy, Rarefaction Sensitivity, and Estimator Checks}
\label{app:exp-protocol}

All passing rollouts are evaluated in isolated execution sandboxes under resource limits and mapped through four nested canonicalization levels.
On code synthesis, \texttt{raw} deduplicates strings directly, \texttt{clean\_ast} parses abstract syntax trees after stripping comments and formatting, \texttt{alpha\_ast} (our primary metric) further $\alpha$-renames local variables, arguments, and helper identifiers, and \texttt{algo\_skeleton} collapses literals and operator variants into control-flow skeletons.
On mathematical reasoning, strict delimiter extraction (\texttt{\#\#\#\#} or \texttt{\textbackslash boxed}) precedes normalized equation-trace matching (\texttt{clean\_ast} and variable-renamed \texttt{alpha\_ast}) and sorted right-hand-side milestone sets (\texttt{algo\_skeleton}), with zero fallback to undelimited trailing numbers.
Three estimator diagnostics verify stability before paired comparisons: $\cDV@4$ remains invariant when expanding sampling prefixes from $8$ to $32$ or $128$ draws, split-half mode reproducibility rises from $44.7\%$--$68.7\%$ on code parents to $87.6\%$--$93.7\%$ on GRPO children (with $100\%$ empirical satisfaction of the Jensen lower bound in Proposition~\ref{prop:app-c2-envelope} across $13$ sequential and EB-Sampler arms), and the upstream broken test \texttt{humanevalplus\_0032} yields symmetric zero hits across all $104$ HumanEval+ arms.

Table~\ref{tab:app_canonicalization} shows why structural canonicalization and rarefaction are both necessary.
By counting whitespace and variable-renaming noise across larger hit pools, \texttt{raw} deduplication inflates unconditional $\DV@32$ by $+7\%$ to $+123\%$ on most post-trained pairs, masking severe solution collapse.
Every structural level reverses this artifact and confirms contraction across all $14$ Traj-Wise ($\beta_{\mathrm{KL}} \downarrow 0$) and Token-Wise ($\beta_{H} > 0$) pairs while leaving Traj-Wise ($\beta_{\mathrm{KL}} > 0$) LLaDA-1.5 near zero, while Table~\ref{tab:app_rarefaction_m} shows that paired common-set $\Delta \cDV@m$ preserves identical signs, within-family ordering, and simultaneous significance across $m \in \{2, 4, 8, 16\}$.

\begin{table}[t]
  \caption{Four-level semantic canonicalization across all $18$ parent--child pairs ($w = 1$ LTR, $N = 32$, $\tau = 1.0$). Columns report unconditional $\DV@32$ ($R^{(0)} \to R^{(1)}$) and paired common-set $\Delta \cDV@m$ with task count $(n)$ ($m = 4$ on code, $m = 16$ on math).}
  \label{tab:app_canonicalization}
  \centering
  \scriptsize
  \setlength{\tabcolsep}{2.2pt}
  \renewcommand{\arraystretch}{1.04}
  \begin{tabular*}{\textwidth}{@{\extracolsep{\fill}}clccccccccc@{}}
    \toprule
    & & & \multicolumn{4}{c}{Unconditional $\DV@32$ ($R^{(0)} \to R^{(1)}$)} & \multicolumn{4}{c}{Paired common-set $\Delta \cDV@m$} \\
    \cmidrule(lr){4-7} \cmidrule(l){8-11}
    Bench. & Child Checkpoint & $m$ ($n$) & \texttt{raw} & \texttt{clean\_ast} & \texttt{alpha\_ast} & \texttt{algo\_skel.} & \texttt{raw} & \texttt{clean\_ast} & \texttt{alpha\_ast} & \texttt{algo\_skel.} \\
    \midrule
    \multirow{5}{*}{\textbf{HE+}} & LLaDA-1.5 & 4 (71) & 5.63$\to$6.25 & 4.16$\to$4.62 & 3.18$\to$3.40 & 2.03$\to$2.03 & $+0.03$ & $-0.01$ & $-0.04$ & $-0.08$ \\
    & LLaDA-dParallel & 4 (68) & 5.63$\to$5.48 & 4.16$\to$3.99 & 3.18$\to$2.92 & 2.03$\to$1.86 & $-0.47$ & $-0.51$ & $-0.58$ & $-0.39$ \\
    & LLaDA-JustGRPO-Code & 4 (66) & 5.63$\to$6.05 & 4.16$\to$3.54 & 3.18$\to$2.24 & 2.03$\to$1.32 & $-0.92$ & $-1.15$ & $-1.18$ & $-0.84$ \\
    & DiffuCoder-7B-cpGRPO & 4 (105) & 8.76$\to$19.52 & 7.18$\to$5.25 & 6.01$\to$3.37 & 3.91$\to$1.96 & $+0.05$ & $-1.31$ & $-1.47$ & $-1.26$ \\
    & Dream-dParallel & 4 (98) & 8.02$\to$10.12 & 6.76$\to$7.83 & 5.49$\to$6.21 & 3.62$\to$3.79 & $-0.24$ & $-0.41$ & $-0.48$ & $-0.43$ \\
    \midrule
    \multirow{5}{*}{\textbf{MBPP+}} & LLaDA-1.5 & 4 (222) & 10.14$\to$10.92 & 6.38$\to$6.52 & 3.97$\to$4.12 & 2.45$\to$2.54 & $+0.00$ & $-0.09$ & $-0.07$ & $-0.02$ \\
    & LLaDA-dParallel & 4 (221) & 10.14$\to$8.90 & 6.38$\to$4.95 & 3.97$\to$2.90 & 2.45$\to$1.83 & $-0.48$ & $-0.63$ & $-0.58$ & $-0.38$ \\
    & LLaDA-JustGRPO-Code & 4 (207) & 10.14$\to$5.60 & 6.38$\to$3.64 & 3.97$\to$1.97 & 2.45$\to$1.18 & $-1.33$ & $-1.14$ & $-0.98$ & $-0.70$ \\
    & DiffuCoder-7B-cpGRPO & 4 (259) & 12.69$\to$20.48 & 9.91$\to$5.35 & 6.01$\to$2.35 & 3.52$\to$1.46 & $+0.03$ & $-1.20$ & $-1.30$ & $-0.87$ \\
    & Dream-dParallel & 4 (258) & 9.52$\to$8.88 & 8.27$\to$7.63 & 5.07$\to$4.64 & 3.32$\to$2.88 & $-0.55$ & $-0.56$ & $-0.49$ & $-0.39$ \\
    \midrule
    \multirow{4}{*}{\textbf{GSM8K}} & LLaDA-1.5 & 16 (802) & 16.65$\to$18.89 & 12.62$\to$13.94 & 12.58$\to$13.89 & 6.54$\to$7.22 & $+0.01$ & $-0.25$ & $-0.25$ & $-0.04$ \\
    & LLaDA-dParallel & 16 (809) & 16.65$\to$19.75 & 12.62$\to$8.76 & 12.58$\to$8.71 & 6.54$\to$3.70 & $-1.59$ & $-5.45$ & $-5.45$ & $-3.22$ \\
    & LLaDA-JustGRPO-GSM8K & 16 (821) & 16.65$\to$25.50 & 12.62$\to$8.58 & 12.58$\to$8.47 & 6.54$\to$3.22 & $-1.11$ & $-7.05$ & $-7.06$ & $-4.06$ \\
    & Dream-dParallel & 16 (162) & 9.71$\to$13.84 & 8.21$\to$8.45 & 8.20$\to$8.42 & 4.51$\to$3.91 & $-0.77$ & $-4.00$ & $-4.03$ & $-2.12$ \\
    \midrule
    \multirow{4}{*}{\textbf{MATH-500}} & LLaDA-1.5 & 16 (126) & 8.47$\to$9.39 & 7.33$\to$7.89 & 7.32$\to$7.87 & 5.27$\to$5.62 & $+0.00$ & $-0.36$ & $-0.36$ & $-0.44$ \\
    & LLaDA-dParallel & 16 (124) & 8.47$\to$10.75 & 7.33$\to$6.01 & 7.32$\to$5.98 & 5.27$\to$3.85 & $-0.18$ & $-5.21$ & $-5.26$ & $-4.49$ \\
    & LLaDA-JustGRPO-Math & 16 (124) & 8.47$\to$13.47 & 7.33$\to$8.12 & 7.32$\to$8.08 & 5.27$\to$5.31 & $-0.02$ & $-4.66$ & $-4.67$ & $-3.92$ \\
    & Dream-dParallel & 16 (113) & 8.04$\to$11.40 & 7.39$\to$8.95 & 7.39$\to$8.92 & 5.88$\to$5.78 & $-0.01$ & $-2.21$ & $-2.25$ & $-3.37$ \\
    \bottomrule
  \end{tabular*}
\end{table}

\begin{table}[t]
  \caption{Rarefaction depth sensitivity of paired common-set $\Delta \cDV@m$ ($w = 1$ LTR, $N = 32$, $\tau = 1.0$, \texttt{alpha\_ast}) across $m \in \{2, 4, 8, 16\}$ and all $18$ curated parent--child pairs, with common eligible task count $(n)$.}
  \label{tab:app_rarefaction_m}
  \centering
  \scriptsize
  \setlength{\tabcolsep}{2.6pt}
  \renewcommand{\arraystretch}{1.04}
  \begin{tabular*}{\textwidth}{@{\extracolsep{\fill}}clcccccccc@{}}
    \toprule
    & & \multicolumn{2}{c}{$m = 2$} & \multicolumn{2}{c}{$m = 4$} & \multicolumn{2}{c}{$m = 8$} & \multicolumn{2}{c}{$m = 16$} \\
    \cmidrule(lr){3-4} \cmidrule(lr){5-6} \cmidrule(lr){7-8} \cmidrule(l){9-10}
    Bench. & Child Checkpoint & $\Delta \cDV@2$ & ($n$) & $\Delta \cDV@4$ & ($n$) & $\Delta \cDV@8$ & ($n$) & $\Delta \cDV@16$ & ($n$) \\
    \midrule
    \multirow{5}{*}{\textbf{HE+}} & LLaDA-1.5 & $+0.00$ & (83) & $-0.04$ & (71) & $-0.11$ & (54) & $-0.23$ & (32) \\
    & LLaDA-dParallel & $-0.14$ & (85) & $-0.58$ & (68) & $-1.09$ & (53) & $-2.07$ & (32) \\
    & LLaDA-JustGRPO-Code & $-0.36$ & (80) & $-1.18$ & (66) & $-2.35$ & (52) & $-3.67$ & (32) \\
    & DiffuCoder-7B-cpGRPO & $-0.43$ & (119) & $-1.47$ & (105) & $-3.48$ & (79) & $-6.09$ & (38) \\
    & Dream-dParallel & $-0.12$ & (119) & $-0.48$ & (98) & $-1.34$ & (71) & $-2.90$ & (37) \\
    \midrule
    \multirow{5}{*}{\textbf{MBPP+}} & LLaDA-1.5 & $-0.04$ & (248) & $-0.07$ & (222) & $-0.14$ & (193) & $-0.22$ & (128) \\
    & LLaDA-dParallel & $-0.19$ & (240) & $-0.58$ & (221) & $-1.22$ & (187) & $-2.13$ & (128) \\
    & LLaDA-JustGRPO-Code & $-0.35$ & (225) & $-0.98$ & (207) & $-2.06$ & (182) & $-3.15$ & (124) \\
    & DiffuCoder-7B-cpGRPO & $-0.44$ & (273) & $-1.30$ & (259) & $-2.77$ & (233) & $-4.64$ & (176) \\
    & Dream-dParallel & $-0.15$ & (284) & $-0.49$ & (258) & $-1.21$ & (224) & $-2.26$ & (134) \\
    \midrule
    \multirow{4}{*}{\textbf{GSM8K}} & LLaDA-1.5 & $-0.01$ & (1248) & $-0.03$ & (1205) & $-0.10$ & (1090) & $-0.25$ & (802) \\
    & LLaDA-dParallel & $-0.21$ & (1231) & $-0.80$ & (1180) & $-2.27$ & (1079) & $-5.45$ & (809) \\
    & LLaDA-JustGRPO-GSM8K & $-0.30$ & (1241) & $-1.10$ & (1198) & $-3.01$ & (1095) & $-7.06$ & (821) \\
    & Dream-dParallel & $-0.12$ & (1218) & $-0.50$ & (1132) & $-1.59$ & (863) & $-4.03$ & (162) \\
    \midrule
    \multirow{4}{*}{\textbf{MATH-500}} & LLaDA-1.5 & $+0.00$ & (283) & $-0.03$ & (233) & $-0.16$ & (183) & $-0.36$ & (126) \\
    & LLaDA-dParallel & $-0.13$ & (277) & $-0.57$ & (225) & $-1.95$ & (182) & $-5.26$ & (124) \\
    & LLaDA-JustGRPO-Math & $-0.08$ & (278) & $-0.46$ & (230) & $-1.67$ & (182) & $-4.67$ & (124) \\
    & Dream-dParallel & $-0.04$ & (311) & $-0.19$ & (266) & $-0.66$ & (202) & $-2.25$ & (113) \\
    \bottomrule
  \end{tabular*}
\end{table}

\clearpage

\subsection{Supplementary Cross-Decoding Reversal and Collision Diagnostics}
\label{app:exp1-supp}

Matched-NFE adaptive EB-Sampler evaluation on HumanEval+ confirms that coverage reversal does not depend on static left-to-right scheduling.
In Table~\ref{tab:app_eb_n128}(a), bisecting each child's entropy threshold $\gamma^{\star}_{\mathrm{EB}}$ on a $32$-prompt subset to match its parent's $\gamma_{\mathrm{EB}} = 0.35$ step budget exposes significant $\Pass@32$ reversal on LLaDA-JustGRPO-Code ($p = 0.021$) alongside halved common $\cDV@4$, whereas the Traj-Wise ($\beta_{\mathrm{KL}} > 0$) negative control LLaDA-1.5 ($\gamma^{\star}_{\mathrm{EB}} = 0.178$) matches step budget ($100.6$ vs.\ $102.4$ NFE) with no significant $\Pass@32$ loss (Holm $p = 1.000$) and retains $95.1\%$ of parent common $\cDV@4$ ($2.74 \to 2.60$, Holm simultaneous $p = 0.196$).
DiffuCoder-7B-cpGRPO cannot reach its parent's $118.25$-NFE target even at $\gamma^{\star}_{\mathrm{EB}} = 10^{-6}$ because entropy collapse shortens sequences before \texttt{EOS}, while Dream-dParallel improves $\Pass@32$ only by repairing its parent's $45.6\%$ syntax error rate while still compressing common $\cDV@4$.

Expanding sequential HumanEval+ sampling to $N = 128$ across all five parent--child pairs in Table~\ref{tab:app_eb_n128}(b) traces how early mode-sharpening leads erode as repeated draws average out parent noise.
Both LLaDA-JustGRPO-Code and Traj-Wise ($\beta_{\mathrm{KL}} > 0$) LLaDA-1.5 drop significantly below LLaDA-8B-Instruct in the simultaneous $95\%$ band at $k = 128$, DiffuCoder-7B-cpGRPO and LLaDA-dParallel turn negative at large $k$, and all five children contract common $\cDV@64$ under both \texttt{alpha\_ast} and \texttt{algo\_skeleton}.

Table~\ref{tab:app_dose_discordant} completes the microscopic collision diagnostics across all eight code checkpoints.
In Panel~(a), syntax errors climb monotonically with reveal width $w \in \{1, 2, 4, 8\}$ tracking round-$1$ entropy $H_{0}$ ($\rho = 0.810$ at $w = 4$), leaving only low-entropy GRPO checkpoints with $w = 8$ $\Pass@1$ above $0.05$.
Across all $22$ fixed-width curated pairs at $\tau \leq 1.0$, $85.0\%$--$100.0\%$ of child $w = 4$ task unlocks already sit inside the parent's $w = 1$ solved set.
In Panel~(b), discordant sequential outcomes mirror each other across all $10$ curated code pairs ($w = 1$): children fail on parent-only tasks via syntactically valid assertion deadlocks ($58.3\%$--$86.2\%$, and $61.3\%$--$86.2\%$ across the eight pruning Traj-Wise ($\beta_{\mathrm{KL}} \downarrow 0$) and Token-Wise ($\beta_{H} > 0$) children), whereas parents fail on child-only tasks largely via high-entropy syntax crashes ($18.8\%$--$53.5\%$).

\begin{table}[t]
  \caption{Adaptive matched-NFE EB-Sampler evaluation ($N = 32$) and sequential $N = 128$ scaling trajectories on HumanEval+ ($\tau = 1.0$, \texttt{alpha\_ast}). Panel~(a) reports children calibrated to parent $\gamma_{\mathrm{EB}} = 0.35$ budgets with Holm-adjusted McNemar $p$-values and paired common-set $\cDV@4$, and Panel~(b) reports child-minus-parent $\Delta \Pass@k$, exact McNemar $p$-values at $k = 128$, and common-set $\cDV@64$ across all five pairs.}
  \label{tab:app_eb_n128}
  \centering
  \scriptsize
  \setlength{\tabcolsep}{2.4pt}
  \renewcommand{\arraystretch}{1.04}
  \begin{tabular*}{\textwidth}{@{\extracolsep{\fill}}lccccccccc@{}}
    \toprule
    \multicolumn{10}{@{}l}{\textit{(a) Matched-NFE adaptive EB-Sampler evaluation on HumanEval+ ($N = 32$, paired vs.\ parent $\gamma_{\mathrm{EB}} = 0.35$)}} \\
    \midrule
    Checkpoint & $\gamma_{\mathrm{EB}}$ & P@$1$ & P@$32$ & DV@$32$ & cDV@$4$ ($n$) & Syn.\ (\%) & NFE & Holm $p$ & Paired cDV@$4$ ($n$) \\
    \midrule
    LLaDA-8B-Instruct & $0.35$ & 0.167 & 0.646 & 2.19 & 2.75 (61) & 38.6 & 102.4 & --- & --- \\
    LLaDA-1.5 & $0.178$ & 0.226 & 0.622 & 2.87 & 2.70 (74) & 22.8 & 100.6 & 1.000 & 2.74$\to$2.60 (60) \\
    LLaDA-dParallel & $7.46 \times 10^{-3}$ & 0.311 & 0.604 & 2.51 & 2.23 (76) & 4.8 & 96.2 & 0.420 & 2.75$\to$2.11 (57) \\
    LLaDA-JustGRPO-Code & $2.48 \times 10^{-6}$ & 0.431 & 0.555 & 1.24 & 1.45 (81) & 0.5 & 88.7 & 0.021 & 2.72$\to$1.33 (56) \\
    \addlinespace[0.15ex]
    DiffuCoder-7B-Instruct & $0.35$ & 0.212 & 0.799 & 4.07 & 3.25 (97) & 43.5 & 101.1 & --- & --- \\
    DiffuCoder-7B-cpGRPO & $1.00 \times 10^{-6}$ & 0.614 & 0.738 & 1.71 & 1.41 (111) & 3.2 & 74.9 & 0.174 & 3.23$\to$1.36 (85) \\
    \addlinespace[0.15ex]
    Dream-7B-Instruct & $0.35$ & 0.206 & 0.738 & 4.01 & 3.28 (96) & 45.6 & 120.9 & --- & --- \\
    Dream-dParallel ($\gamma^{\star}_{\mathrm{EB}}$) & $1.26 \times 10^{-4}$ & 0.436 & 0.823 & 5.15 & 2.75 (116) & 9.5 & 137.6 & 0.005 & 3.31$\to$2.62 (92) \\
    Dream-dParallel (ref.) & $5.00 \times 10^{-4}$ & 0.446 & 0.835 & 5.35 & 2.79 (120) & 9.6 & 124.9 & --- & --- \\
    Dream-dParallel (fixed) & $0.35$ & 0.306 & 0.829 & 4.04 & 2.83 (102) & 27.6 & 51.2 & --- & --- \\
    \bottomrule
  \end{tabular*}

  \vspace{0.8ex}

  \begin{tabular*}{\textwidth}{@{\extracolsep{\fill}}lccccccccc@{}}
    \toprule
    \multicolumn{10}{@{}l}{\textit{(b) Sequential $N = 128$ scaling curves across five HumanEval+ parent--child pairs ($w = 1$ LTR, $\Delta$ = child minus parent)}} \\
    \midrule
    Child Checkpoint & $\Delta$P@$1$ & $\Delta$P@$8$ & $\Delta$P@$32$ & $\Delta$P@$128$ & P@$128$ & McN.\ $p$ & DV@$128$ & cDV@$64$ (\texttt{alpha}) & cDV@$64$ (\texttt{skel.}, $n$) \\
    \midrule
    LLaDA-JustGRPO-Code & $+0.195$ & $+0.061$ & $-0.027$ & $-0.104$ & 0.762$\to$0.659 & $9.11 \times 10^{-4}$ & 9.10$\to$4.31 & 14.38$\to$2.87 & 6.13$\to$2.02 (34) \\
    DiffuCoder-7B-cpGRPO & $+0.337$ & $+0.036$ & $-0.032$ & $-0.049$ & 0.890$\to$0.841 & 0.077 & 19.04$\to$5.94 & 23.79$\to$3.33 & 11.36$\to$2.09 (39) \\
    LLaDA-dParallel & $+0.076$ & $+0.036$ & $+0.004$ & $-0.030$ & 0.762$\to$0.732 & 0.302 & 9.10$\to$7.64 & 14.38$\to$7.98 & 6.13$\to$3.95 (34) \\
    LLaDA-1.5 & $+0.021$ & $+0.014$ & $-0.004$ & $-0.043$ & 0.762$\to$0.720 & 0.016 & 9.10$\to$9.12 & 14.38$\to$12.92 & 6.13$\to$5.97 (34) \\
    Dream-dParallel & $+0.158$ & $+0.084$ & $+0.039$ & $+0.030$ & 0.854$\to$0.884 & 0.062 & 16.85$\to$17.35 & 23.05$\to$13.04 & 10.49$\to$6.32 (36) \\
    \bottomrule
  \end{tabular*}
\end{table}

\begin{table}[t]
  \caption{Full parallel reveal-width dose matrix ($w \in \{1, 2, 4, 8\}$) on HumanEval+ and discordant sequential failure shares across all $10$ curated code pairs ($N = 32$, $\tau = 1.0$, \texttt{alpha\_ast}). Panel~(a) covers all eight code checkpoints under LTR decoding, and Panel~(b) partitions tasks into \texttt{both / P-only / C-only / neither} at $w = 1$ with child assertion/syntax shares on \texttt{P-only} and parent syntax/assertion shares on \texttt{C-only}.}
  \label{tab:app_dose_discordant}
  \centering
  \scriptsize
  \setlength{\tabcolsep}{2.8pt}
  \renewcommand{\arraystretch}{0.96}
  \begin{tabular*}{\textwidth}{@{\extracolsep{\fill}}lcccccccc@{}}
    \toprule
    \multicolumn{9}{@{}l}{\textit{(a) Complete $8 \times 4$ reveal-width dose matrix on HumanEval+ ($N = 32$, LTR, \texttt{alpha\_ast})}} \\
    \midrule
    Checkpoint & $w$ & P@$1$ & P@$32$ & DV@$32$ & cDV@$4$ ($n$) & Syn.\ (\%) & NFE & $H_{0}$ \\
    \midrule
    \multirow{4}{*}{LLaDA-8B-Instruct} & $1$ & 0.228 & 0.659 & 3.18 & 2.96 (74) & 18.2 & 249.3 & 3.04 \\
     & $2$ & 0.038 & 0.244 & 0.45 & 1.80 (20) & 91.3 & 106.8 & 3.04 \\
     & $4$ & 0.002 & 0.030 & 0.03 & 1.00 (1) & 98.2 & 43.0 & 3.04 \\
     & $8$ & 0.000 & 0.000 & 0.00 & --- & 98.5 & 18.2 & 3.04 \\
    \addlinespace[0.75ex]
    \multirow{4}{*}{LLaDA-1.5} & $1$ & 0.249 & 0.634 & 3.40 & 2.94 (77) & 14.6 & 251.3 & 2.82 \\
     & $2$ & 0.050 & 0.323 & 0.60 & 1.82 (23) & 88.1 & 113.7 & 2.82 \\
     & $4$ & 0.006 & 0.061 & 0.06 & 1.00 (4) & 97.3 & 47.4 & 2.82 \\
     & $8$ & 0.000 & 0.006 & 0.01 & --- & 98.4 & 20.9 & 2.82 \\
    \addlinespace[0.75ex]
    \multirow{4}{*}{LLaDA-dParallel} & $1$ & 0.303 & 0.646 & 2.92 & 2.50 (82) & 5.0 & 208.7 & 2.43 \\
     & $2$ & 0.118 & 0.457 & 1.11 & 2.07 (46) & 70.9 & 85.0 & 2.43 \\
     & $4$ & 0.029 & 0.189 & 0.24 & 1.29 (15) & 93.8 & 31.0 & 2.43 \\
     & $8$ & 0.004 & 0.067 & 0.07 & 1.50 (2) & 98.8 & 10.2 & 2.43 \\
    \addlinespace[0.75ex]
    \multirow{4}{*}{LLaDA-JustGRPO-Code} & $1$ & 0.424 & 0.610 & 2.24 & 2.02 (89) & 0.4 & 160.8 & 0.23 \\
     & $2$ & 0.309 & 0.579 & 2.04 & 2.11 (82) & 24.8 & 80.7 & 0.23 \\
     & $4$ & 0.157 & 0.439 & 0.90 & 1.77 (49) & 60.2 & 41.2 & 0.23 \\
     & $8$ & 0.085 & 0.250 & 0.29 & 1.05 (20) & 83.6 & 23.2 & 0.23 \\
    \midrule
    \multirow{4}{*}{DiffuCoder-7B-Instruct} & $1$ & 0.297 & 0.835 & 6.01 & 3.45 (114) & 26.7 & 238.5 & 2.50 \\
     & $2$ & 0.042 & 0.427 & 0.77 & 2.15 (18) & 90.2 & 162.7 & 2.50 \\
     & $4$ & 0.002 & 0.043 & 0.04 & --- & 98.4 & 92.8 & 2.50 \\
     & $8$ & 0.001 & 0.012 & 0.01 & --- & 99.4 & 47.3 & 2.50 \\
    \addlinespace[0.75ex]
    \multirow{4}{*}{DiffuCoder-7B-cpGRPO} & $1$ & 0.630 & 0.811 & 3.37 & 2.03 (118) & 1.3 & 108.7 & 0.02 \\
     & $2$ & 0.316 & 0.738 & 2.35 & 2.06 (107) & 44.5 & 43.7 & 0.02 \\
     & $4$ & 0.131 & 0.555 & 0.92 & 1.48 (54) & 71.5 & 18.0 & 0.02 \\
     & $8$ & 0.059 & 0.287 & 0.37 & 1.27 (24) & 85.0 & 8.6 & 0.02 \\
    \midrule
    \multirow{4}{*}{Dream-7B-Instruct} & $1$ & 0.268 & 0.811 & 5.49 & 3.43 (101) & 33.4 & 183.7 & 4.42 \\
     & $2$ & 0.017 & 0.274 & 0.40 & 1.90 (6) & 95.8 & 81.3 & 4.42 \\
     & $4$ & 0.000 & 0.006 & 0.01 & --- & 99.7 & 33.7 & 4.42 \\
     & $8$ & 0.000 & 0.000 & 0.00 & --- & 99.9 & 14.3 & 4.42 \\
    \addlinespace[0.75ex]
    \multirow{4}{*}{Dream-dParallel} & $1$ & 0.423 & 0.841 & 6.21 & 3.07 (117) & 10.4 & 146.3 & 3.38 \\
     & $2$ & 0.101 & 0.659 & 1.77 & 2.68 (56) & 77.4 & 62.5 & 3.38 \\
     & $4$ & 0.007 & 0.152 & 0.18 & 1.50 (2) & 98.0 & 21.6 & 3.38 \\
     & $8$ & 0.000 & 0.012 & 0.01 & --- & 99.7 & 8.2 & 3.38 \\
    \bottomrule
  \end{tabular*}

  \vspace{0.8ex}

  \begin{tabular*}{\textwidth}{@{\extracolsep{\fill}}clccccc@{}}
    \toprule
    \multicolumn{7}{@{}l}{\textit{(b) Discordant sequential failure shares (\%) across all $10$ curated code pairs ($w = 1$ LTR, $N = 32$, $\tau = 1.0$)}} \\
    \midrule
    Bench. & Child Checkpoint & Both / P / C / None & P-only C Assert. & P-only C Syn. & C-only P Syn. & C-only P Assert. \\
    \midrule
    \multirow{5}{*}{\textbf{HE+}} & LLaDA-1.5 & 96 / 12 / 8 / 48 & 58.3 & 16.7 & 23.0 & 54.7 \\
    & LLaDA-dParallel & 100 / 8 / 6 / 50 & 73.8 & 6.2 & 33.3 & 44.3 \\
    & LLaDA-JustGRPO-Code & 91 / 17 / 9 / 47 & 80.3 & 0.7 & 18.8 & 54.5 \\
    & DiffuCoder-7B-cpGRPO & 125 / 12 / 8 / 19 & 86.2 & 1.6 & 44.9 & 37.9 \\
    & Dream-dParallel & 131 / 2 / 7 / 24 & 75.0 & 7.8 & 51.3 & 36.2 \\
    \midrule
    \multirow{5}{*}{\textbf{MBPP+}} & LLaDA-1.5 & 260 / 6 / 13 / 99 & 69.8 & 10.9 & 21.4 & 52.4 \\
    & LLaDA-dParallel & 251 / 15 / 11 / 101 & 77.5 & 0.8 & 19.6 & 58.5 \\
    & LLaDA-JustGRPO-Code & 233 / 33 / 16 / 96 & 75.4 & 0.2 & 23.2 & 50.6 \\
    & DiffuCoder-7B-cpGRPO & 283 / 37 / 6 / 52 & 70.8 & 2.9 & 30.2 & 49.0 \\
    & Dream-dParallel & 298 / 8 / 9 / 63 & 61.3 & 14.5 & 53.5 & 24.7 \\
    \bottomrule
  \end{tabular*}
\end{table}

\clearpage

\subsection{Controlled Post-Training Trajectories and Boundary-Aware Scheduling Controls}
\label{app:exp2-exp3-supp}

All six controlled branches in Section~\ref{sec:exp-dynamics} share the same LLaDA-8B-Instruct initialization, symmetrical $7$-projection LoRA adapters ($r = 128$, $\alpha = 64$, dropout $0.05$), AdamW optimization (learning rate $5 \times 10^{-5}$, gradient accumulation $4$, group size $16$, generation length $256$), and $100$ update steps on $19{,}374$ unit-tested \texttt{AceCode-Hard} prompts.
Three-stage decontamination removes function-name collisions, $13$-gram token overlaps, and \texttt{alpha\_ast} duplicates against HumanEval+ and MBPP+.
To instantiate a valid multimodal teacher $P_{\mathrm{t}}$ supported on $E$ (Theorem~\ref{thm:dynamics}), the offline Token-Wise branches harvest $512$ unit-tested sequential $t = 0$ completions (at most two per prompt from $8$ draws) once before training and run all $100$ updates without online rollouts or RL rewards.
Table~\ref{tab:app_exp2_full} reports every evaluated checkpoint on the uniform grid $t \in \{0, 25, 50, 75, 100\}$.
GRPO eliminates most sequential syntax errors by $t = 50$ while progressively pruning valid modes through $t = 100$.
Weak KL anchoring ($\beta_{\mathrm{KL}} = 0.04$) delays collapse through $t = 75$ ($\Pass@32 = 0.634$, $\DV@32 = 2.95$) before dropping by $t = 100$ ($0.549$, $2.15$).
Strong KL anchoring ($\beta_{\mathrm{KL}} = 0.40$) freezes parallel collisions throughout, while raising $\beta_{H} \in \{0, 0.2, 1.0\}$ drives a monotonic entropy-sharpening trade-off without online RL rewards.

Table~\ref{tab:app_exp3_supp} records the calibration and length controls supporting Section~\ref{sec:exp-escape}.
All boundary-aware evaluations use a uniform $32$-slot semi-autoregressive window across the six code checkpoints.
Under standard \texttt{low\_confidence} remasking on signature-prefilled canvases, \texttt{SE-PT} commits $S = 64$ serial slots before a $w = 4$ tail, and \texttt{PE-ST} commits $P = 64$ slots at $w = 4$, $S = 64$ slots serially, and the remaining tail at $w = 4$ to match canvas NFE ($64 + (n - 64) / 4 \in \{112, 176\}$).
In Panel~(a), \texttt{H-Gated} matches uniform $w = 2$ \texttt{neg\_entropy} active NFE within $-6.5\%$ to $+8.5\%$ on $11/12$ cells (with Dream-dParallel on HumanEval+ drifting $+38.1\%$ due to early-stop shift outside the $24$-prompt calibration set), beats $w = 2$ in all nine low-threshold cells ($\gamma^{\star} \leq 1.565$ nats), and reports realized NFE gaps against \texttt{Anti-H-Gated} under syntax-induced early-\texttt{EOS} shifts.
Together with Table~\ref{tab:app_eb_n128}(a), Panel~(b) shows that capping the threshold at $\gamma_{\mathrm{EB}} = 0.35$ restores validity across all three diffuse-base cells where forced budget compression pushed $\gamma^{\star} \geq 8.72$ nats (Dream-7B-Instruct on HumanEval+ and LLaDA-8B-Instruct and Dream-7B-Instruct on MBPP+).
In Panel~(c), conditioning signature-prefilled runs on long active bodies ($\text{actT} \geq 128$) confirms persistent \texttt{SE-PT} advantages across all three high-entropy base models, and doubling the prefix window to $S = P = 128$ retains $+4.7$ to $+5.0$ percentage point $\Pass@1$ gains while revealing an emerging $\Pass@32$ trade-off from longer serial commitment.

\begin{table}[ht]
  \caption{Complete controlled single-backbone trajectories across $t \in \{0, 25, 50, 75, 100\}$ for all six LLaDA-8B-Instruct branches on HumanEval+ ($N = 32$, $\tau = 1.0$, \texttt{alpha\_ast}, on-policy GRPO for Traj-Wise), reporting fixed-canvas parallel ($w = 4$, low-confidence) and sequential ($w = 1$, LTR) metrics with collision rate $C_{2}$ and round-$1$ entropy $H_{0}$.}
  \label{tab:app_exp2_full}
  \centering
  \scriptsize
  \setlength{\tabcolsep}{2.4pt}
  \renewcommand{\arraystretch}{1.02}
  \begin{tabular*}{\textwidth}{@{\extracolsep{\fill}}lcccccccccccc@{}}
    \toprule
    & & \multicolumn{3}{c}{Fast ($w = 4$, low-conf.)} & \hspace{0.9em} & \multicolumn{7}{c}{Sequential ($w = 1$, LTR)} \\
    \cmidrule(lr){3-5} \cmidrule(l){7-13}
    Granularity & $t$ & P@$1$ & P@$32$ & Syn.\ (\%) & & P@$1$ & P@$32$ & DV@$32$ & cDV@$4$ ($n$) & $C_{2}$ & Syn.\ (\%) & $H_{0}$ \\
    \midrule
    Base (shared init.) & $0$ & 0.112 & 0.476 & 59.1 & & 0.228 & 0.659 & 3.18 & 2.96 (74) & 0.250 & 18.2 & 3.04 \\
    \midrule
    \multirow{4}{*}{Traj-Wise ($\beta_{\mathrm{KL}} = 0$)} & $25$ & 0.103 & 0.470 & 59.8 & & 0.239 & 0.659 & 3.64 & 3.05 (77) & 0.198 & 13.7 & 1.92 \\
     & $50$ & 0.152 & 0.463 & 41.9 & & 0.318 & 0.628 & 3.16 & 2.58 (83) & 0.366 & 3.5 & 0.66 \\
     & $75$ & 0.220 & 0.445 & 27.1 & & 0.338 & 0.579 & 2.04 & 2.04 (71) & 0.523 & 1.1 & 0.29 \\
     & $100$ & 0.235 & 0.482 & 26.8 & & 0.375 & 0.598 & 2.57 & 2.19 (79) & 0.518 & 1.0 & 0.23 \\
    \addlinespace[0.85ex]
    \multirow{4}{*}{Traj-Wise ($\beta_{\mathrm{KL}} = 0.04$)} & $25$ & 0.095 & 0.451 & 61.8 & & 0.229 & 0.646 & 3.46 & 3.08 (77) & 0.199 & 15.8 & 2.50 \\
     & $50$ & 0.120 & 0.463 & 49.4 & & 0.307 & 0.640 & 3.39 & 2.71 (83) & 0.335 & 3.9 & 1.11 \\
     & $75$ & 0.138 & 0.433 & 40.3 & & 0.340 & 0.634 & 2.95 & 2.45 (80) & 0.409 & 1.9 & 0.79 \\
     & $100$ & 0.180 & 0.402 & 30.6 & & 0.330 & 0.549 & 2.15 & 2.10 (70) & 0.516 & 1.4 & 0.61 \\
    \addlinespace[0.85ex]
    \multirow{4}{*}{Traj-Wise ($\beta_{\mathrm{KL}} = 0.40$)} & $25$ & 0.107 & 0.463 & 60.4 & & 0.234 & 0.646 & 3.38 & 2.93 (77) & 0.246 & 16.0 & 3.01 \\
     & $50$ & 0.094 & 0.427 & 64.0 & & 0.219 & 0.634 & 3.29 & 3.05 (71) & 0.222 & 17.6 & 3.09 \\
     & $75$ & 0.098 & 0.439 & 62.4 & & 0.230 & 0.640 & 3.29 & 2.97 (80) & 0.254 & 15.8 & 3.00 \\
     & $100$ & 0.098 & 0.421 & 64.4 & & 0.224 & 0.628 & 3.28 & 2.96 (75) & 0.261 & 16.2 & 2.97 \\
    \midrule
    \multirow{4}{*}{Token-Wise ($\beta_{H} = 0$)} & $25$ & 0.102 & 0.463 & 61.5 & & 0.199 & 0.628 & 2.88 & 2.94 (67) & 0.212 & 25.8 & 3.30 \\
     & $50$ & 0.105 & 0.439 & 59.0 & & 0.194 & 0.604 & 2.77 & 2.92 (68) & 0.225 & 26.2 & 3.20 \\
     & $75$ & 0.103 & 0.409 & 60.1 & & 0.180 & 0.585 & 2.66 & 2.94 (65) & 0.220 & 30.7 & 3.25 \\
     & $100$ & 0.113 & 0.421 & 57.3 & & 0.191 & 0.604 & 2.75 & 2.94 (66) & 0.251 & 26.7 & 3.11 \\
    \addlinespace[0.85ex]
    \multirow{4}{*}{Token-Wise ($\beta_{H} = 0.2$)} & $25$ & 0.124 & 0.476 & 53.1 & & 0.252 & 0.689 & 3.40 & 2.89 (75) & 0.261 & 11.2 & 2.71 \\
     & $50$ & 0.132 & 0.463 & 49.9 & & 0.252 & 0.646 & 3.27 & 2.88 (74) & 0.260 & 10.7 & 2.66 \\
     & $75$ & 0.133 & 0.463 & 49.3 & & 0.247 & 0.634 & 3.23 & 2.89 (76) & 0.260 & 11.0 & 2.61 \\
     & $100$ & 0.133 & 0.457 & 47.9 & & 0.257 & 0.652 & 3.19 & 2.84 (77) & 0.279 & 10.7 & 2.52 \\
    \addlinespace[0.85ex]
    \multirow{4}{*}{Token-Wise ($\beta_{H} = 1.0$)} & $25$ & 0.171 & 0.494 & 39.8 & & 0.315 & 0.628 & 3.20 & 2.64 (81) & 0.365 & 3.6 & 1.79 \\
     & $50$ & 0.176 & 0.451 & 36.5 & & 0.310 & 0.659 & 3.21 & 2.60 (82) & 0.342 & 3.9 & 1.81 \\
     & $75$ & 0.179 & 0.451 & 33.3 & & 0.307 & 0.598 & 3.02 & 2.54 (81) & 0.379 & 3.7 & 1.70 \\
     & $100$ & 0.175 & 0.476 & 32.7 & & 0.304 & 0.640 & 3.00 & 2.52 (77) & 0.362 & 4.0 & 1.71 \\
    \bottomrule
  \end{tabular*}
\end{table}

\begin{table}[t]
  \caption{Calibration diagnostics, fixed-threshold EB-Sampler references, and length controls for boundary-aware scheduling ($N = 32$, $\tau = 1.0$, \texttt{alpha\_ast}). Panel~(a) lists calibrated thresholds $\gamma^{\star}$, active-NFE gaps, and paired differences versus uniform $w = 2$ \texttt{neg\_entropy}, Panel~(b) lists fixed-threshold $\gamma_{\mathrm{EB}} = 0.35$ metrics on MBPP+, and Panel~(c) lists long-body ($\text{actT} \geq 128$, $S = P = 64$) and extended-prefix ($S = P = 128$) \texttt{SE-PT} versus \texttt{PE-ST} controls on HumanEval+.}
  \label{tab:app_exp3_supp}
  \centering
  \scriptsize
  \setlength{\tabcolsep}{2.2pt}
  \renewcommand{\arraystretch}{1.0}
  \begin{tabular*}{\textwidth}{@{\extracolsep{\fill}}clccccccc@{}}
    \toprule
    \multicolumn{9}{@{}l}{\textit{(a) \texttt{H-Gated} calibration thresholds ($\gamma^{\star}$, nats), NFE gaps, and paired differences vs.\ uniform $w = 2$ \texttt{neg\_entropy}}} \\
    \midrule
    Bench. & Checkpoint & $\gamma^{\star}_{\mathrm{H}}$ & $\gamma^{\star}_{\mathrm{Anti}}$ & Gap vs.\ $w = 2$ & Gap vs.\ Anti & $\Delta$P@$1$ (pp) & $\Delta$P@$32$ (pp) & $\Delta$cDV@$4$ ($n$) \\
    \midrule
    \multirow{6}{*}{\textbf{HE+}} & LLaDA-8B-Instruct & 1.565 & 4.088 & $+8.5\%$ & 27.6\% & $+3.1$ & $+15.2$ & $-0.05$ (26) \\
    & LLaDA-JustGRPO-Code & $8.89 \times 10^{-5}$ & $8.89 \times 10^{-6}$ & $+3.0\%$ & 3.1\% & $+4.8$ & $-2.4$ & $-0.21$ (71) \\
    & DiffuCoder-7B-Instruct & 0.151 & 7.640 & $-6.5\%$ & 25.3\% & $+23.5$ & $+27.4$ & $+0.25$ (35) \\
    & DiffuCoder-7B-cpGRPO & $0.0067$ & $5.00 \times 10^{-4}$ & $+3.8\%$ & 17.1\% & $+17.9$ & $+5.5$ & $-0.08$ (96) \\
    & Dream-7B-Instruct & 18.985 & 9.110 & $+4.8\%$ & 11.9\% & $-2.6$ & $-38.4$ & --- \\
    & Dream-dParallel & 0.081 & 3.914 & $+38.1\%$ & 34.4\% & $+27.0$ & $+12.8$ & $-0.04$ (81) \\
    \midrule
    \multirow{6}{*}{\textbf{MBPP+}} & LLaDA-8B-Instruct & 8.724 & 4.655 & $-4.7\%$ & 1.9\% & $-7.6$ & $-34.4$ & $+0.08$ (6) \\
    & LLaDA-JustGRPO-Code & $8.89 \times 10^{-4}$ & $5.00 \times 10^{-5}$ & $+0.4\%$ & 6.4\% & $+4.8$ & $-1.6$ & $-0.15$ (191) \\
    & DiffuCoder-7B-Instruct & 0.050 & 5.657 & $-4.8\%$ & 11.1\% & $+31.3$ & $+16.4$ & $+0.13$ (143) \\
    & DiffuCoder-7B-cpGRPO & 0.050 & $0.0050$ & $-2.8\%$ & 5.7\% & $+13.0$ & $-0.5$ & $-0.09$ (255) \\
    & Dream-7B-Instruct & 19.472 & 9.828 & $-5.3\%$ & 5.4\% & $-5.2$ & $-46.8$ & --- \\
    & Dream-dParallel & 1.040 & 4.362 & $+0.6\%$ & 7.1\% & $+10.9$ & $+2.9$ & $-0.09$ (236) \\
    \bottomrule
  \end{tabular*}

  \vspace{0.7ex}

  \begin{tabular*}{\textwidth}{@{\extracolsep{\fill}}lccccccc@{}}
    \toprule
    \multicolumn{8}{@{}l}{\textit{(b) Bounded fixed-threshold EB-Sampler ($\gamma_{\mathrm{EB}} = 0.35$) reference on MBPP+}} \\
    \midrule
    Checkpoint & P@$1$ & P@$32$ & DV@$32$ & cDV@$4$ ($n$) & Syn.\ (\%) & NFE & Tok./NFE \\
    \midrule
    LLaDA-8B-Instruct & 0.247 & 0.680 & 2.80 & 2.49 (207) & 34.0 & 96.7 & 2.77 \\
    LLaDA-JustGRPO-Code & 0.327 & 0.606 & 1.75 & 1.78 (188) & 19.4 & 17.4 & 6.81 \\
    \addlinespace[0.25ex]
    DiffuCoder-7B-Instruct & 0.331 & 0.817 & 4.48 & 2.83 (260) & 33.6 & 69.7 & 2.31 \\
    DiffuCoder-7B-cpGRPO & 0.528 & 0.741 & 1.66 & 1.42 (251) & 13.9 & 14.5 & 3.97 \\
    \addlinespace[0.25ex]
    Dream-7B-Instruct & 0.288 & 0.786 & 4.05 & 2.85 (250) & 37.3 & 115.9 & 1.61 \\
    Dream-dParallel & 0.418 & 0.796 & 3.44 & 2.27 (267) & 21.2 & 49.3 & 2.73 \\
    \bottomrule
  \end{tabular*}

  \vspace{0.7ex}

  \begin{tabular*}{\textwidth}{@{\extracolsep{\fill}}clcccccc@{}}
    \toprule
    \multicolumn{8}{@{}l}{\textit{(c) Long-body active-budget slice ($\text{actT} \geq 128$, $S = P = 64$) and extended $S = P = 128$ ablation on HumanEval+}} \\
    \midrule
    Control Slice & Checkpoint & Draws (Prompts) & \texttt{SE-PT} & \texttt{PE-ST} & $\Delta$P@$1$ (pp) & $\Delta$P@$32$ / Prompt $\Delta$ & $\Delta$cDV@$4$ ($n$) \\
    \midrule
    \multirow{6}{*}{$S = P = 64$ ($\text{actT} \geq 128$)} & LLaDA-8B-Instruct & 3473 (151) & 0.221 & 0.078 & $+14.3$ & $+16.4$ & --- \\
    & LLaDA-JustGRPO-Code & 948 (51) & 0.155 & 0.130 & $+2.5$ & $+3.4$ & --- \\
    & DiffuCoder-7B-Instruct & 293 (30) & 0.078 & 0.027 & $+5.1$ & $+9.1$ & --- \\
    & DiffuCoder-7B-cpGRPO & 7 (1) & 0.000 & 0.000 & $+0.0$ & $+0.0$ & --- \\
    & Dream-7B-Instruct & 596 (75) & 0.200 & 0.059 & $+14.1$ & $+16.4$ & --- \\
    & Dream-dParallel & 235 (19) & 0.085 & 0.115 & $-3.0$ & $+3.3$ & --- \\
    \midrule
    \multirow{2}{*}{$S = P = 128$ (all draws)} & LLaDA-8B-Instruct & 5248 (164) & 0.236 & 0.187 & $+5.0$ & $-4.3$ & $-0.20$ (55) \\
    & DiffuCoder-7B-Instruct & 5248 (164) & 0.340 & 0.293 & $+4.7$ & $-8.5$ & $-0.20$ (73) \\
    \bottomrule
  \end{tabular*}
\end{table}

\clearpage
\section{Qualitative Case Studies}
\label{app:case-studies}

To make the mechanisms behind Theorems~\ref{thm:single-step}--\ref{thm:dynamics} and Propositions~\ref{prop:three-tier}--\ref{prop:escape} concrete, this appendix presents four verbatim rollout cases from our Section~\ref{sec:experiments} evaluations.
Repeated prompt docstrings in code completions are elided as \texttt{"""..."""} for readability while preserving all executable logic and mathematical steps verbatim.

\subsection{Code Synthesis: Intra-Task Skeleton Collapse and Task Extinction (\texorpdfstring{$\mathcal{L}_{0}$}{L0})}
\label{app:case-code}

We first inspect two HumanEval+ tasks under the $N = 128$ sequential scaling protocol of Section~\ref{sec:exp-reversal} (Table~\ref{tab:exp1_main} and Figure~\ref{fig:exp1_observational}(b)), separating intra-task mode collapse from complete task extinction $\mathcal{L}_{0}$ (Corollary~\ref{cor:reversal}).

\begin{casebox}[ndNavy]{Case 1(a): Intra-Task Algorithmic Collapse on HumanEval/48 (\texttt{is\_palindrome}, DiffuCoder-7B)}
  \centering
  \scriptsize
  \setlength{\tabcolsep}{3.5pt}
  \renewcommand{\arraystretch}{1.05}
  \begin{tabular*}{\linewidth}{@{\extracolsep{\fill}}lcccccc@{}}
    \toprule
    Checkpoint & Fast $w = 4$ (Syn.) & Serial $w = 1$ ($N = 128$) & \texttt{alpha\_ast} / Skel. & $\cDV@64$ (\texttt{alpha} / Skel.) & $H_{0}$ (nats) & Serial NFE \\
    \midrule
    DiffuCoder-7B-Instruct ($R^{(0)}$) & 0/32 (32/32) & 85/128 & 37 / 17 & 29.28 / 14.21 & 2.63 & 162.3 \\
    DiffuCoder-7B-cpGRPO ($R^{(1)}$) & 14/32 (17/32) & 128/128 & 1 / 1 & 1.00 / 1.00 & 0.00 & 65.1 \\
    \bottomrule
  \end{tabular*}
  \vspace{2pt}
  \raggedright

  \begin{subpanel}[ndNavy]{Base $R^{(0)}$ ($w = 1$, $4$ of $17$ distinct skeletons)}
    \begin{minipage}[t]{0.485\linewidth}\vspace{0pt}
\begin{lstlisting}[style=casecode]
# 1. Slice reversal (42/85 valid hits)
def is_palindrome(text: str):
    return text == text[::-1]

# 2. Two-pointer scan (3/85 valid hits)
def is_palindrome(text: str):
    """..."""
    i = 0
    j = len(text) - 1
    while i < j:
        if text[i] != text[j]:
            return False
        i += 1
        j -= 1
    return True
\end{lstlisting}
    \end{minipage}\hfill
    \begin{minipage}[t]{0.485\linewidth}\vspace{0pt}
\begin{lstlisting}[style=casecode]
# 3. Recursive reduction (2/85 valid hits)
def is_palindrome(text: str):
    """..."""
    if len(text) <= 1:
        return True
    if text[0] == text[-1]:
        return is_palindrome(text[1:-1])
    return False

# 4. Midpoint index loop
def is_palindrome(text: str):
    """..."""
    length = len(text)
    for i in range(length // 2):
        if text[i] != text[length - i - 1]:
            return False
    return True
\end{lstlisting}
    \end{minipage}
  \end{subpanel}
  \vspace{2pt}
  \begin{minipage}[t]{0.40\linewidth}\vspace{0pt}
    \begin{subpanel}[ndCoral]{cpGRPO $R^{(1)}$ ($w = 1$, $128/128$ in $1$ skeleton)}
\begin{lstlisting}[style=casecode]
# Sole surviving cluster (128/128 hits)
def is_palindrome(text):
    return text == text[::-1]

# check
\end{lstlisting}
    \end{subpanel}
  \end{minipage}\hfill
  \begin{minipage}[t]{0.57\linewidth}\vspace{3pt}
    {\scriptsize\textbf{Mechanism.} Under $w = 4$, the multimodal parent $R^{(0)}$ collides on every draw ($0/32$, $32/32$ syntax errors) because concurrent token reveals mix incompatible control-flow sketches. Pruning $16$ competing skeletons collapses $H_{0}$ to $0.00$, rescuing $w = 4$ validity ($14/32$) and boosting serial $\Pass@1$ to $100\%$, but leaves zero algorithmic fallback ($\cDV@64$: $29.28 \to 1.00$).\par}
  \end{minipage}
\end{casebox}

\vspace{2pt}

\begin{casebox}[ndCoral]{Case 1(b): Complete Task Extinction ($\mathcal{L}_{0}$) on HumanEval/54 (\texttt{same\_chars}, Two Model Families)}
  \centering
  \scriptsize
  \setlength{\tabcolsep}{3.5pt}
  \renewcommand{\arraystretch}{1.02}
  \begin{tabular*}{\linewidth}{@{\extracolsep{\fill}}lccccc@{}}
    \toprule
    Checkpoint ($w = 1$ LTR, $N = 128$) & Valid Hits & \texttt{alpha\_ast} / Skel. & Syn.\ Err. & Assert.\ Err. & $H_{0}$ (nats) \\
    \midrule
    DiffuCoder-7B-Instruct ($R^{(0)}$) & 30/128 & 11 / 10 & 35/128 & 54/128 & 3.21 \\
    DiffuCoder-7B-cpGRPO ($R^{(1)}$) & 0/128 & 0 / 0 & 0/128 & 128/128 & 0.00 \\
    \addlinespace[0.2ex]
    LLaDA-8B-Instruct ($R^{(0)}$) & 24/128 & 2 / 1 & 7/128 & 92/128 & 2.83 \\
    LLaDA-JustGRPO-Code ($R^{(1)}$) & 0/128 & 0 / 0 & 0/128 & 128/128 & 0.00 \\
    \bottomrule
  \end{tabular*}
  \vspace{3pt}
  \raggedright

  \begin{minipage}[t]{0.50\linewidth}\vspace{0pt}
    \begin{subpanel}[ndNavy]{Base DiffuCoder-7B-Instruct ($30/128$ valid, $3$ of $10$ skeletons)}
\begin{lstlisting}[style=casecode]
# 1. Direct set equality
def same_chars(s0, s1):
    return set(s0) == set(s1)

# 2. Sorted unique character lists
def same_chars(s0: str, s1: str):
    return sorted(set(s0)) == sorted(set(s1))

# 3. Bidirectional membership scan
def same_chars(s0: str, s1: str):
    for char in s0:
        if char not in s1:
            return False
    for char in s1:
        if char not in s0:
            return False
    return True
\end{lstlisting}
    \end{subpanel}
  \end{minipage}\hfill
  \begin{minipage}[t]{0.47\linewidth}\vspace{0pt}
    \begin{subpanel}[ndCoral]{RL Children ($0/128$ valid across both families)}
      {\scriptsize
      Both DiffuCoder-7B-cpGRPO and LLaDA-JustGRPO-Code drive round-$1$ entropy $H_{0}$ to $0.00$ and completely eliminate syntax crashes ($0/128$ syntax errors in each model).
      However, every single draw ($128/128$ in both families) fails with an assertion error, locking onto a syntactically clean but logically wrong candidate instead of retaining any of the parent's valid solutions.
      When such extinguished tasks outnumber newly gained tasks ($|\mathcal{L}_{0}| > |\mathcal{G}_{0}|$), post-trained RL children cross below their base parents in large-budget $\Pass@128$.\par}
    \end{subpanel}
  \end{minipage}
\end{casebox}

\clearpage
\subsection{Mathematical Reasoning: Proof-Strategy Extinction Masked by \texorpdfstring{$\Pass@32$}{Pass@32}}
\label{app:case-math}

Proposition~\ref{prop:three-tier} predicts that standard $\Pass@k$ ignores intra-task mode loss whenever a single dominant strategy survives.
Case~2 illustrates this blind spot on a combinatorics problem where $\Pass@32 = 1.00$ across all three checkpoints in Table~\ref{tab:exp1_main}(b).

\begin{casebox}[ndNavy]{Case 2: Combinatorial Proof-Strategy Collapse on MATH-500 \#229 (LLaDA-8B)}
  {\scriptsize\textbf{Problem summary.} Yann and Camille each order one dish from a $10$-item menu and refuse to order the same dish. Count the distinct meal pairs (ground truth: $90$).\par}
  \vspace{3pt}
  \centering
  \scriptsize
  \setlength{\tabcolsep}{1.6pt}
  \renewcommand{\arraystretch}{1.04}
  \begin{tabular*}{\linewidth}{@{\extracolsep{\fill}}lcccccc@{}}
    \toprule
    Checkpoint ($N = 32$, $\tau = 1.0$) & $w = 4$ & $w = 1$ ($\Pass@32$) & \texttt{alpha} / Skel. & $\cDV@16$ (\texttt{a}/\texttt{s}) & Strat.\ A (Comp.) & Strat.\ B (Direct) \\
    \midrule
    LLaDA-8B-Instruct ($R^{(0)}$) & 0/32 & 25/32 (1.00) & 15 / 6 & 10.20 / 4.88 & 17/25 (68\%) & 6/25 (24\%, +2 var.) \\
    LLaDA-dParallel (Token-Wise) & 1/32 & 30/32 (1.00) & 13 / 3 & 8.50 / 3.00 & 19/30 (63\%) & 10/30 (33\%, +1 var.) \\
    LLaDA-JustGRPO-Math (Traj-Wise) & 7/32 & 28/32 (1.00) & 4 / 2 & 3.12 / 2.00 & 28/28 (100\%) & 0/28 (0\%) \\
    \bottomrule
  \end{tabular*}
  \vspace{5pt}
  \raggedright

  \begin{minipage}[t]{0.485\linewidth}\vspace{0pt}
    \begin{subpanel}[ndNavy]{Base $R^{(0)}$, Strategy A: Complementary Counting (17/25)}
      {\scriptsize\raggedright
      1. There are 10 items on the menu, so Yann and Camille each have 10 choices.\par
      2. Since each orders one dish independently, the total number of ways they can order is:\par
      \vspace{1pt}
      \centering $10 \times 10 = 100$\par
      \vspace{1pt}
      \raggedright
      However, we need to exclude the cases where both choose the same dish. There are 10 such cases (one for each item on the menu).\par
      Therefore, the number of ways they can order such that they do not choose the same dish is:\par
      \vspace{1pt}
      \centering $100 - 10 = 90$\par
      \vspace{1pt}
      \raggedright
      So, the number of different combinations of meals that Yann and Camille can order, if they refuse to order the same dish, is: $\boxed{90}$.\par}
    \end{subpanel}
    \vspace{4pt}
    \begin{subpanel}[ndNavy]{Base $R^{(0)}$, Strategy B: Direct Multiplication (6/25 clean)}
      {\scriptsize\raggedright
      1. Yann has 10 ways to choose her dish, so Yann can order any of the 10 items from the menu.\par
      2. Since Yann's order is chosen, Camille has 9 remaining ways to choose her dish, as she must order a distinct item from Yann's choice. Hence, Camille has 9 options.\par
      To find the total number of different combinations of meals, we multiply the number of choice Yann has by the number of choices Camille has.\par
      \vspace{1pt}
      \centering $10\text{ (Yann's choices)} \times 9\text{ (Camille's choices)} = 90\text{ combinations}$\par
      \vspace{1pt}
      \raggedright
      So, the number of different combinations of meals Yann and Camille can order if they refuse to order the same dish is: $\boxed{90}$.\par}
    \end{subpanel}
  \end{minipage}\hfill
  \begin{minipage}[t]{0.485\linewidth}\vspace{0pt}
    \begin{subpanel}[ndCoral]{LLaDA-JustGRPO-Math ($w = 1$, 28/28 locked to Strategy A)}
      {\scriptsize\raggedright
      First, consider the total number of unrestricted ways:\par
      Each of Yann and Camille has 10 choices, so it totals:\par
      \vspace{1pt}
      \centering $10 \times 10 = 100$\par
      \vspace{1pt}
      \raggedright
      Next, we need to exclude the cases where both order the same dish. There are 10 such cases (one for each item on the menu).\par
      Thus, the number of valid combinations is:\par
      \vspace{1pt}
      \centering $100 - 10 = 90$\par
      \vspace{1pt}
      \raggedright
      Therefore, the number of different combinations of meals Yann and Camille can order if they refuse to order the same dish is: $\boxed{90}$.\par}
    \end{subpanel}
    \vspace{5pt}
    {\scriptsize\textbf{Why $\Pass@k$ misses the collapse.} All three checkpoints achieve $\Pass@32 = 1.00$ and LLaDA-JustGRPO-Math lifts single-shot accuracy ($\Pass@1$: $0.781 \to 0.875$) and parallel hits ($w = 4$: $0/32 \to 7/32$).
    Inspecting the valid derivations reveals that RL completely extinguishes Strategy~B ($6/25 \to 0/28$) and routes all $28/28$ valid draws through complementary counting ($10 \times 10 - 10$).
    Conditional rarefaction captures this loss directly, with $\cDV@16$ dropping by $69.4\%$ ($10.20 \to 3.12$) under equation-trace matching and by $59.1\%$ ($4.88 \to 2.00$) at the milestone-skeleton level.\par}
  \end{minipage}
\end{casebox}

\clearpage
\subsection{Controlled Objective Dynamics: Trajectory-Wise RL and Offline Token-Wise Distillation}
\label{app:case-dynamics}

Holding initialization and training data fixed on LLaDA-8B-Instruct (Section~\ref{sec:exp-dynamics} and Table~\ref{tab:exp2_dynamics}), Case~3 traces how five single-factor branches diverge on the same HumanEval+ prompt at $t = 100$, illustrating Proposition~\ref{prop:rl-kl} and Theorem~\ref{thm:dynamics}.

\begin{casebox}[ndPlum]{Case 3: Single-Backbone Objective Divergence on HumanEval/8 (\texttt{sum\_product}, LLaDA-8B LoRA, $t = 100$)}
  \centering
  \scriptsize
  \setlength{\tabcolsep}{2.8pt}
  \renewcommand{\arraystretch}{1.05}
  \begin{tabular*}{\linewidth}{@{\extracolsep{\fill}}lcccccc@{}}
    \toprule
    Branch ($N = 32$, $\tau = 1.0$) & Fast $w = 4$ (Syn.) & Serial $w = 1$ & \texttt{alpha} / Skel. & $\cDV@4$ & $H_{0}$ & Dominant Mode (Strategy Share) \\
    \midrule
    Base ($t = 0$, shared init.) & 5/32 (14) & 21/32 & 9 / 6 & 2.79 & 2.36 & \texttt{sum()} + loop (13/21, 62\%) \\
    Traj-Wise ($\beta_{\mathrm{KL}} = 0.40$) & 6/32 (17) & 26/32 & 8 / 6 & 2.55 & 2.41 & \texttt{sum()} + loop (19/26, 73\%) \\
    Token-Wise ($\beta_{H} = 0$, offline) & 4/32 (17) & 21/32 & 11 / 6 & 3.39 & 2.54 & Fused loop (13/21, 62\%) \\
    \addlinespace[0.25ex]
    Traj-Wise ($\beta_{\mathrm{KL}} = 0$) & 32/32 (0) & 32/32 & 1 / 1 & 1.00 & 0.00 & Fused loop (32/32, 100\%) \\
    Token-Wise ($\beta_{H} = 1.0$, offline) & 10/32 (13) & 26/32 & 4 / 4 & 1.60 & 1.38 & \texttt{sum()} + loop (23/26, 88\%) \\
    \bottomrule
  \end{tabular*}
  \vspace{4pt}
  \raggedright

  \begin{minipage}[t]{0.485\linewidth}\vspace{0pt}
    \begin{subpanel}[ndNavy]{Base / Traj-Wise ($\beta_{\mathrm{KL}} = 0.40$) / Token-Wise ($\beta_{H} = 0$): $6$ distinct skeletons maintained}
\begin{lstlisting}[style=casecode]
# 1. sum() + loop (Base 13/21, beta_KL=0.40 19/26)
def sum_product(numbers: List[int]) -> Tuple[int, int]:
    """..."""
    if not numbers:
        return (0, 1)
    total = sum(numbers)
    product = 1
    for number in numbers:
        product *= number
    return (total, product)

# 2. Fused loop (Base 7/21, beta_KL=0.40 6/26)
def sum_product(numbers: List[int]) -> Tuple[int, int]:
    """..."""
    if not numbers:
        return (0, 1)
    total = 0
    product = 1
    for num in numbers:
        total += num
        product *= num
    return (total, product)

# 3. Two-loop pass (beta_KL=0.40 s100, 1/26)
def sum_product(numbers: List[int]) -> Tuple[int, int]:
    """..."""
    total_product = 1
    for number in numbers:
        total_product *= number
    total_sum = 0
    for number in numbers:
        total_sum += number
    return (total_sum, total_product)
\end{lstlisting}
    \end{subpanel}
  \end{minipage}\hfill
  \begin{minipage}[t]{0.485\linewidth}\vspace{0pt}
    \begin{subpanel}[ndCoral]{Traj-Wise ($\beta_{\mathrm{KL}} = 0$): $32/32$ locked to fused loop ($H_{0} = 0.00$)}
\begin{lstlisting}[style=casecode]
# Sole cluster (32/32 serial, 32/32 at w=4)
def sum_product(numbers: List[int]) -> Tuple[int, int]:
    """..."""
    if not numbers:
        return (0, 1)
    total_sum = 0
    total_product = 1
    for number in numbers:
        total_sum += number
        total_product *= number
    return (total_sum, total_product)
\end{lstlisting}
    \end{subpanel}
    \vspace{4pt}
    \begin{subpanel}[ndPlum]{Offline Token-Wise ($\beta_{H} = 1.0$): amplified prior ($H_{0} = 1.38$)}
\begin{lstlisting}[style=casecode]
# Top alpha 22/26; sum()+loop 23/26
def sum_product(numbers: List[int]) -> Tuple[int, int]:
    """..."""
    if not numbers:
        return (0, 1)
    total_sum = sum(numbers)
    product = 1
    for num in numbers:
        product *= num
    return (total_sum, product)
\end{lstlisting}
    \end{subpanel}
    \vspace{4pt}
    {\scriptsize\textbf{Mechanism.} Strong KL anchoring ($\beta_{\mathrm{KL}} = 0.40$) and unpenalized Token-Wise ($\beta_{H} = 0$) each maintain $6$ distinct skeletons (including separate two-loop accumulation at $\beta_{\mathrm{KL}} = 0.40$) but stay trapped at $w = 4$ syntax collisions ($17/32$ errors).
    Unanchored Traj-Wise ($\beta_{\mathrm{KL}} = 0$) collapses $100\%$ of draws onto a single fused loop ($H_{0} = 0.00$, $w = 4$: $32/32$).
    Crucially, on the identical offline teacher pool, adding slot-entropy sharpening ($\beta_{H} = 1.0$) amplifies the teacher's prior majority strategy (\texttt{sum()} plus product loop: $62\% \to 88\%$ overall, $11/21 \to 22/26$ in the top \texttt{alpha\_ast} cluster) to double $w = 4$ validity ($5/32 \to 10/32$) while cutting $\cDV@4$ from $2.79$ to $1.60$.\par}
  \end{minipage}
\end{casebox}

\clearpage
\subsection{Training-Free Escape: Boundary-Aware Scheduling on Frozen Base Weights}
\label{app:case-escape}

Without touching any model weight, Case~4 compares matched-NFE boundary-aware decoding schedules against uniform and polarity-inverted controls on frozen DiffuCoder-7B-Instruct across Table~\ref{tab:exp3_escape} and Figure~\ref{fig:exp3_escape}(b)--(d) (Section~\ref{sec:exp-escape}), instantiating Proposition~\ref{prop:escape}(ii).

\begin{casebox}[ndTeal]{Case 4: Matched-NFE Escape Without Pruning on HumanEval/11 (\texttt{string\_xor}, Frozen DiffuCoder-7B-Instruct)}
  \centering
  \scriptsize
  \setlength{\tabcolsep}{3.0pt}
  \renewcommand{\arraystretch}{1.05}
  \begin{tabular*}{\linewidth}{@{\extracolsep{\fill}}lcccccc@{}}
    \toprule
    Decoding Schedule ($N = 32$, $\tau = 1.0$) & Valid Hits & Syn.\ Err. & \texttt{alpha\_ast} / Skel. & $\cDV@4$ & Mean NFE & Role \\
    \midrule
    Sequential ($w = 1$ LTR) & 21/32 & 8/32 & 16 / 12 & 3.81 & 208.1 & Collision-free reference \\
    Uniform $w = 2$ (\texttt{neg\_entropy}) & 1/32 & 31/32 & 1 / 1 & --- & 159.3 & Matched-NFE baseline \\
    \texttt{Anti-H-Gated} (inverted polarity) & 3/32 & 27/32 & 3 / 3 & --- & 140.5 & Placebo control \\
    \textbf{\texttt{H-Gated}} (online $w \in \{1, 4\}$) & \textbf{17/32} & \textbf{7/32} & \textbf{13 / 12} & \textbf{3.79} & 189.4 & Online escape \\
    \addlinespace[0.25ex]
    Prefilled \texttt{PE-ST} (parallel prefix) & 1/32 & 22/32 & 1 / 1 & --- & 176.0 & Inverted order control \\
    \textbf{Prefilled \texttt{SE-PT}} (serial prefix) & \textbf{27/32} & \textbf{2/32} & \textbf{6 / 6} & \textbf{2.11} & 176.0 & Static escape \\
    \bottomrule
  \end{tabular*}
  \vspace{4pt}
  \raggedright

  \begin{minipage}[t]{0.485\linewidth}\vspace{0pt}
    \begin{subpanel}[ndTeal]{Online \texttt{H-Gated} ($17/32$ valid, $12$ skeletons, $\cDV@4 = 3.79$)}
\begin{lstlisting}[style=casecode]
# 1. Generator comprehension XOR (3/17 valid)
def string_xor(a: str, b: str) -> str:
    result = ''.join(
        str(int(x) ^ int(y)) for x, y in zip(a, b)
    )
    return result

# 2. Indexed equality branch (2/17 valid)
def string_xor(a: str, b: str) -> str:
    result = ""
    for i in range(len(a)):
        if a[i] == b[i]:
            result += "0"
        else:
            result += "1"
    return result

# 3. zip() accumulator XOR (1/17 valid)
def string_xor(a: str, b: str) -> str:
    result = ""
    for bit1, bit2 in zip(a, b):
        result += str(int(bit1) ^ int(bit2))
    return result
\end{lstlisting}
    \end{subpanel}
    \vspace{4pt}
    {\scriptsize\textbf{Online contrast.} At comparable NFE, uniform $w = 2$ ($31/32$ syntax crashes) and \texttt{Anti-H-Gated} ($27/32$ syntax crashes) spend parallel steps inside uncertain branching blocks.
    By gating low-entropy candidate blocks and switching to serial commitment whenever block entropy exceeds $\gamma^{\star}$, \texttt{H-Gated} recovers $17/32$ valid solutions, matches the $12$-skeleton diversity of sequential decoding, and retains $99.5\%$ of sequential $\cDV@4$ ($3.79$ vs.\ $3.81$).\par}
  \end{minipage}\hfill
  \begin{minipage}[t]{0.485\linewidth}\vspace{0pt}
    \begin{subpanel}[ndPlum]{Static \texttt{SE-PT} ($27/32$ valid, $6$ skeletons, exact $176.0$ NFE)}
\begin{lstlisting}[style=casecode]
# 1. Indexed equality branch (19/27 valid)
def string_xor(a: str, b: str) -> str:
    result = ""
    for i in range(len(a)):
        if a[i] == b[i]:
            result += '0'
        else:
            result += '1'
    return result

# 2. Indexed bitwise XOR (3/27 valid)
def string_xor(a: str, b: str) -> str:
    result = ''
    for i in range(len(a)):
        result += str(int(a[i]) ^ int(b[i]))
    return result

# 3. Generator comprehension XOR (1/27 valid)
def string_xor(a: str, b: str) -> str:
    return ''.join(
        str(int(x) ^ int(y)) for x, y in zip(a, b)
    )

# 4. Ternary zip() loop (1/27 valid)
def string_xor(a: str, b: str) -> str:
    result = ''
    for x, y in zip(a, b):
        result += '1' if x != y else '0'
    return result
\end{lstlisting}
    \end{subpanel}
    \vspace{4pt}
    {\scriptsize\textbf{Static order contrast.} At exactly $176.0$ canvas NFE, parallelizing the early post-signature prefix (\texttt{PE-ST}) collides in $S_{\mathrm{br}}$ ($22/32$ syntax errors, $1/32$ valid).
    Spending the identical $w = 1$ steps upfront (\texttt{SE-PT}) lifts valid hits to $27/32$ with only $2/32$ syntax errors while keeping $6$ distinct skeletons intact.\par}
  \end{minipage}
\end{casebox}

\end{document}